\pdfoutput=1
\documentclass[10pt,twocolumn,letterpaper]{article}
\usepackage[T1]{fontenc}

\usepackage[pagenumbers]{cvpr}

\usepackage{bm}
\usepackage{multirow}
\usepackage{makecell}
\usepackage{array}
\usepackage{colortbl}
\usepackage{tikz}
\usetikzlibrary{arrows.meta,positioning,fit,calc,backgrounds,decorations.pathreplacing}
\usepackage{pifont}

\definecolor{latc}{HTML}{2A78D6}
\definecolor{dinoc}{HTML}{E0632A}
\definecolor{actc}{HTML}{1B9E6E}
\definecolor{inkc}{HTML}{52514E}
\definecolor{gridc}{HTML}{C9C7BF}

\newcommand{\ours}{\textsc{DualWM}\xspace}            %
\newcommand{\df}{Dino Forcing\xspace}

\newcommand{\fwm}{feature-space world model\xspace}
\newcommand{\fwms}{feature-space world models\xspace}
\newcommand{\Fwms}{Feature-space world models\xspace}

\newcommand{\x}{\mathbf{x}}
\newcommand{\z}{\mathbf{z}}
\newcommand{\hz}{\hat{\mathbf{z}}}
\newcommand{\hx}{\hat{\mathbf{x}}}
\newcommand{\cc}{\mathbf{c}}
\newcommand{\act}{\mathbf{a}}
\newcommand{\E}{\mathbb{E}}

\newcommand{\smax}{\sigma_{\max}}
\newcommand{\Dec}{\mathrm{Dec}}                       %
\newcommand{\Enc}{\mathrm{Enc}}
\newcommand{\phidino}{\phi}
\newcommand{\fb}{\mathbf{f}}                          %
\newcommand{\tz}{\tilde{\mathbf{z}}}                  %
\newcommand{\cpix}{\cc^{\mathrm{pix}}}               %
\newcommand{\cdino}{\cc^{\mathrm{dino}}}             %
\newcommand{\slo}{\sigma_{\mathrm{lo}}}
\newcommand{\shi}{\sigma_{\mathrm{hi}}}

\newcommand{\placeholderfig}[3]{\fbox{\parbox[c][#2][c]{#1}{\centering\color{gray}\sffamily\footnotesize #3}}}
\newcommand{\cmark}{\ding{51}}
\newcommand{\xmark}{\ding{55}}

\makeatletter
\renewcommand\paragraph{\@startsection{paragraph}{4}{\z@}{0.6ex \@plus .5ex \@minus .2ex}{-1em}{\normalfont\normalsize\bfseries}}
\makeatother

\definecolor{cvprblue}{rgb}{0.21,0.49,0.74}
\usepackage[pagebackref,breaklinks,colorlinks,allcolors=cvprblue]{hyperref}

\def\confName{CVPR}
\def\confYear{2027}

\title{DualWM: Feature-Space Planning and Video Generation from a Single Diffusion Network}

\author{Jai Bardhan \qquad Elizaveta Isianova \qquad Josef Sivic \qquad Vladimir Petrik\\
Czech Institute of Informatics, Robotics and Cybernetics\\
Czech Technical University in Prague\\[0.6em]
{\small\bfseries\url{https://jaibardhan.com/dualwm/}}
}

\begin{document}
\twocolumn[{%
\renewcommand\twocolumn[1][]{#1}%
\maketitle
\begin{center}
  \centering
  \includegraphics[width=\textwidth]{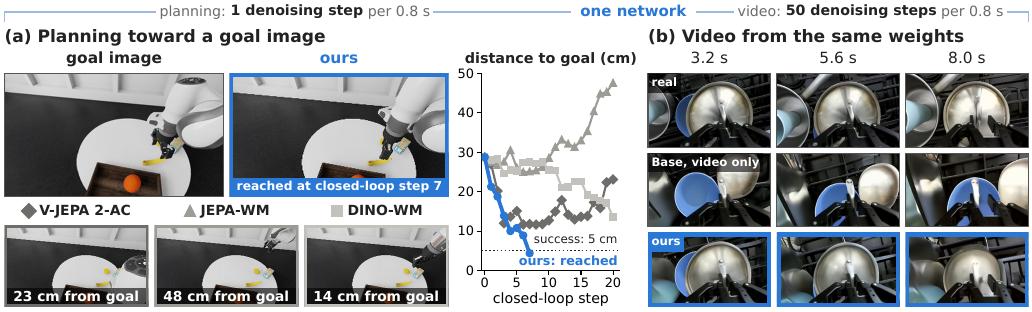}
    \vspace*{-6mm}
  \captionof{figure}{\textbf{One network acting as two world models.} Left: As a feature-space world model, \ours plans toward a goal image (top left) with a single denoising step per prediction without generating video:
  it reaches the goal pose in 7 closed-loop steps (plan, execute, replan).  Three feature-space world models (bottom left) end 14 to 48\,cm away from the goal after 20 steps (plot in the middle, all tests: \cref{tab:closed}). Right: As a video world model, \ours (bottom row) keeps the pot in front of the gripper over an 8\,s rollout, which the baseline model trained for video only (middle row) loses.}
  \label{fig:teaser}
\end{center}%
\vspace{2mm}%
}]

\begin{abstract}
Feature-space world models predict image features that a planner can compare with a goal image, but they do not generate video. Video diffusion world models generate video, but need tens of denoising steps per prediction, too many for a planner that compares thousands of candidates. We show that one network can be both a feature-space world model, for planning, and a video world model, for generation. First, we introduce \ours, a video diffusion world model that also predicts the features of a vision foundation model (DINOv2) in its first denoising step, from the past frames and the candidate actions alone. These features capture the content and layout of the scene rather than its exact appearance, so a planner can compare the prediction directly with the goal image after a single denoising step, without generating the video. Second, we show that \ours plans more accurately than three feature-space world models. On held-out DROID episodes, it reduces the error of the planned motion from 4.3 cm for the best of them to 2.6 cm, and it reaches the goal more often in closed loop, both in simulation and on a real robot. Third, we show that the network also generates better video than the same model trained for video alone, most clearly on the wrist camera, by feeding the predicted features back during generation.
\end{abstract}

\vspace{-5mm}
\section{Introduction}
\label{sec:intro}

A world model predicts how a scene changes in response to a robot's actions, and it serves two
uses~\cite{ctrlworld,irasim,worldgym,unisim}. The first is planning. A planner proposes many candidate action
sequences, predicts the outcome of each sequence, and executes the one whose outcome is closest to a goal image. The robot can
thus assess an action before executing it, and a new task needs only a new goal image, without a task-specific policy.
The second use is generating video, which is needed to evaluate and train policies and to let a person inspect a plan.

Current world models specialize in one of these two uses. \Fwms~\cite{dinowm,vjepa2,dinoworld,jepawms} predict
the features of a frozen image encoder such as DINOv2~\cite{dinov2}, and they plan by comparing them with the features
of a goal image. However, they do not generate video. Video diffusion world
models~\cite{ctrlworld,irasim,cosmos,unisim} generate video, but each prediction takes tens of denoising steps,
too many for a planner that compares thousands of candidate action sequences. Systems that need both therefore train two models, or
chain a feature predictor into a video generator~\cite{re2pix}.

In this work, we show that one network can be both (Fig.~\ref{fig:teaser}). Our key observation concerns the first denoising step of a video
diffusion model. This step starts from pure noise, so its output depends only on the past frames and the candidate
actions: it is already a prediction of what the actions will do. Such a single pass is known to give useful features
for policies~\cite{vpp,mind,fastwam,agra}. For the planner, this step is a single call of the network, and we refer to
it as the \emph{first denoising call}. We add a head to an action-conditioned video diffusion world
model~\cite{ctrlworld} that predicts, in this call, the features of a vision foundation model (DINOv2) for the future
frames. We call this prediction the \emph{DINO forecast} (\cref{fig:method}). DINO features capture the content and
layout of the scene rather than its exact appearance, so a planner can compare the forecast directly with the goal
image, without generating video. The same network still generates video. Following \df~\cite{dinoforcing},
it takes the head’s prediction back as an input during generation, which improves the video (\cref{tab:gen}).

Building such a network raises three technical challenges. First, a video UNet spreads its prediction over several resolutions, and most of a fixed camera’s view does not change. Our head therefore reads all decoder blocks and copies the features of static regions from the last frame. Second, a planner looks several seconds ahead, which would require generating the intermediate video frames. We instead train the network to continue its forecast from its own earlier forecasts without generating the intermediate video frames. Third, feeding the prediction back at every denoising step degrades long video rollouts. The prediction is coarse, so it helps while the layout of the scene is being formed, but it harms the fine details when they are drawn. We therefore feed the prediction back only during the middle denoising steps.

\paragraph{Contributions.} We make the following contributions.
\begin{enumerate}
  \item We introduce \ours, to our knowledge the first video diffusion world model that can also be used as a \fwm: it plans toward a goal image without generating video (\cref{sec:method}).
  \item We show that \ours plans more accurately than existing \fwms and reduces the error of
        the planned motion on held-out DROID episodes from 4.3\,cm to 2.6\,cm with one camera view, and to 1.5\,cm with
        three camera views. It also reaches the goal more often in closed loop, both in simulation and on a real robot
        (\cref{sec:exp:plan,sec:exp:closed}).
  \item We show that \ours also generates better video than the same model trained for video generation only, most clearly on the wrist camera, by feeding its predicted features back during generation (\cref{sec:exp:gen}).
  \item We ablate the key components of our approach.
\end{enumerate}
Code and models will be released.

\section{Related work}
\label{sec:related}

\paragraph{Generative world models for manipulation.} Action-conditioned video models such as UniSim~\cite{unisim},
IRASim~\cite{irasim}, Ctrl-World~\cite{ctrlworld} and Cosmos~\cite{cosmos} predict the visual consequences of a robot's
actions. They are used to evaluate policies~\cite{ctrlworld,worldgym}, to train them in imagination~\cite{prophet}, and
to plan by simulating candidate actions~\cite{finn2017foresight,ebert2018foresight,irasim,worldinworld,nwm}. However, each candidate future costs tens of
network calls unless the sampler is distilled, which limits how many candidates a planner can evaluate. Training on noisy or self-generated
context~\cite{diffusionforcing,selfforcing,persistworld} stabilizes long rollouts, which still generate every frame. In contrast, we
obtain from such a model a forecast that costs one network call per chunk and rolls out without frames.

\paragraph{Feature-space world models.} \Fwms predict how the features of a frozen image encoder evolve under the robot's
actions and plan by comparing them with a goal image's features. DINO-WM~\cite{dinowm} predicts frozen DINOv2 patch
features, and V-JEPA~2-AC~\cite{vjepa2} trains an action-conditioned predictor on DROID over a self-supervised video
encoder. Later work pretrains such predictors on large video corpora~\cite{dinoworld,dinoforesight}, uses several DROID
views~\cite{duetdino}, scales them~\cite{robojepa}, or makes them generative in feature
space~\cite{raenwm,reconsem}. However, most \fwms produce no images, so their predictions cannot be inspected or used by a
pixel policy. Earlier latent-dynamics models~\cite{planet,dreamer} plan or learn behaviors in a latent space that is
trained with a decoder, from which they reconstruct frames. Goal-conditioned inverse models~\cite{pathak2018zeroshot}
instead map the current and goal observations to actions directly.
VFMF~\cite{vfmf} decodes its forecast features into images
and other modalities, and Re2Pix~\cite{re2pix} adds a second network that generates video from forecast DINO
features. In contrast, our DINO forecast comes from a video diffusion world model, and the same network generates
the video.

\paragraph{Diffusion features as forecasts.} One high-noise pass of a video diffusion model encodes the coarse dynamics
of the future. VPP~\cite{vpp} builds a policy on such one-step features of Stable Video Diffusion (SVD)~\cite{svd}, and world-action models use a single
high-noise pass as a world encoder~\cite{mind,fastwam,agra}, in one case aligned to DINOv2~\cite{agra}. Unified
video-action models~\cite{uva,uwm} likewise skip video generation when they predict actions, and Cosmos
Policy~\cite{cosmospolicy} fine-tunes a video model to output actions, future states and values for planning. However, in these
methods the forecast is an implicit input to a policy or part of its output. In contrast, our head is trained to predict the future's DINO
features, so its forecast can be compared with a goal image, chained and fed back.

\paragraph{Representations inside diffusion models.} A pretrained image representation can improve a diffusion model.
REPA~\cite{repa}, VideoREPA~\cite{videorepa} and Geometry Forcing~\cite{geometryforcing} align diffusion features with a
pretrained encoder. ReDi~\cite{redi}, REG~\cite{reg} and RCG~\cite{rcg} generate a representation with or before the
pixels, and VideoJAM~\cite{videojam} generates a motion representation with the video and guides sampling with it.
DepthWorld~\cite{depthworld} predicts metric depth jointly with the multi-view video of a robot world model, which improves the video itself.
\df~\cite{dinoforcing}, the closest prior work, introduced predicting the representation of the clean image at every
denoising step and feeding this prediction back as input, a form of self-conditioning~\cite{selfcond}. However, these
methods use the representation to improve generation, and \df is evaluated on images. In contrast, we apply \df to an
action-conditioned video world model, plan with the forecast of its head, and restrict the feedback to a band of noise
levels, as in limited-interval guidance~\cite{guidanceinterval}.

\section{Method}
\label{sec:method}

\begin{figure*}[t]
  \centering
  \includegraphics[width=\textwidth]{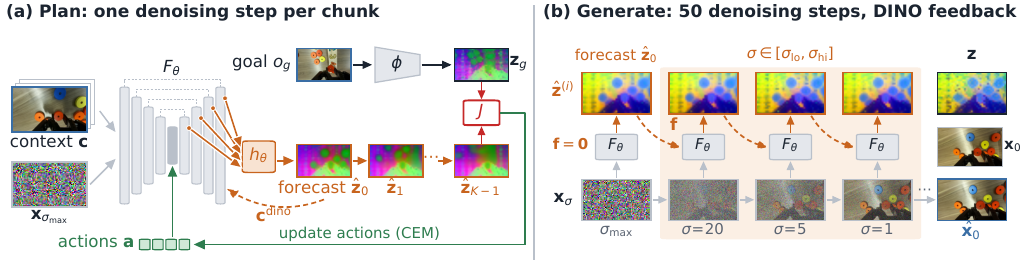}
  \vspace*{-8mm}
\caption{\textbf{One network plans with its DINO forecast and generates video.} (a)~Planning. From the context $\cc$
(the current observation $o_t$ and a short history), the candidate actions $\act$ and pure noise $\x_{\smax}$, the
DINO head $h_\theta$ returns the DINO forecast $\hz_0$ in the first denoising step. To plan $K$ chunks ahead, the
forecasts $\hz_0,\dots,\hz_{K-1}$ are chained without pixels, and the cost $J$
compares the last forecast $\hz_{K-1}$ with the DINOv2 features
$z_g$
of the goal image. The
cross-entropy method (CEM) then updates the actions. (b)~Video generation with the same weights. Each denoising step $i$
returns a DINO estimate $\hz^{(i)}$. In a band of noise levels (shaded), an average of these estimates, starting at
the forecast, is fed back to the network as the input $\fb$ of the next denoising step. $\x_0$, $\z$: the real frame
and its DINO features.}  %
  \label{fig:method}
\end{figure*}

Our goal is a single network that can both generate the future as video and be used for planning. Given the current observation $o_t$, a short history and a candidate action sequence $\act$, the network should generate the future frames. In addition, it should predict the future in a feature space in which a planner can compare the prediction with a goal image $o_g$, at a cost of one network call per chunk of the future. A video diffusion world model already meets the first requirement, but not the second. Its first denoising call does give a cheap prediction of the future, because this call starts from pure noise, and its output therefore depends only on the context and the actions. However, this output lies in the latent space of the autoencoder rather than in a feature space, and continuing it beyond the first chunk requires the frames of that chunk. We therefore need a second output of the same network that lies in a feature space, is cheap to compute, can be continued without frames, and does not make the network's video worse.

Our approach, illustrated in \cref{fig:method}, builds on the video world model described in \cref{sec:method:wm}. We first add to this model a head that predicts the DINOv2 features of the future frames (\cref{sec:method:df}). We then show that the output of this head in the first denoising call, which we call the DINO forecast, is a prediction of the future that a planner can use at the cost of one network call (\cref{sec:method:dial}). Next, we train the network to continue the forecast over several chunks without pixels (\cref{sec:method:autonomy}), and we use it to plan toward a goal image (\cref{sec:method:plan}). Finally, we describe how the head's estimate is fed back during video generation so that it improves the video (\cref{sec:method:coupling}).

\paragraph{Notation.} A \emph{window} consists of $T$ frames: the current frame and a \emph{chunk} of $T{-}1$ new frames. A rollout has chunks $k=0,\dots,K-1$ with actions $\act_k$. The views come from fixed \emph{exterior cameras} and a \emph{wrist camera} on the arm. Each view is encoded into a grid of \emph{cells}, one per latent position, and $\Omega$ is the set of cells of a frame. $\x_0$ are the clean latents, $\x_\sigma$ their noisy version and $\hx_0$ the denoiser's estimate.

\subsection{Background: the video world model}
\label{sec:method:wm}

We start from a model that already generates the future as video from the robot's actions, which is the first half of our goal. We build on Ctrl-World~\cite{ctrlworld}, a video world model built on SVD~\cite{svd}. The model generates a rollout chunk by chunk. For each chunk, it receives the context $\cc$, which consists of a few history frames and the current frame, together with the actions $\act$ of that chunk, and it generates the chunk's frames for all views. The last generated frame then becomes the current frame for the next chunk.

The model works on the latents of the frozen SVD autoencoder $\Enc$. The denoiser
$D_\theta(\x_\sigma;\sigma,\cc,\act)$ estimates the clean latents $\x_0$ from the noisy input
$\x_\sigma=\x_0+\sigma\epsilon$ at noise level $\sigma$, and it is trained with the EDM loss
$\mathcal L_{\text{EDM}}$~\cite{edm}, a weighted squared error of this estimate (\cref{eq:edm}). Video generation runs an
Euler sampler from pure noise at the maximum noise level $\smax$, with two network calls per step for classifier-free
guidance on the action. Additional details are in \cref{sec:supp:impl}.

However, this model is poorly suited to planning, in which thousands of candidate action sequences are scored by comparing the future each one leads to with a goal image. First, with a standard sampler, the model needs about a hundred network calls to generate one chunk of video for one candidate. Second, its latents are less useful for planning than semantic features~\cite{reconsem}. Planning therefore requires a second prediction of the future, one that lies in a semantic feature space and is much cheaper to compute.

\subsection{A DINO head for the video world model}
\label{sec:method:df}

The video world model of \cref{sec:method:wm} predicts the future only in the latent space of its autoencoder. A planner, in contrast, needs a prediction in a semantic feature space, and our goal is to obtain this prediction from the same network without making its video worse. Feature-space world models~\cite{dinowm,jepawms} show why such a space is useful for planning. They predict the future in the space of a frozen semantic encoder (such as DINOv2~\cite{dinov2}) in which the prediction can be compared with the features of a goal image.

\df~\cite{dinoforcing} shows that a diffusion network can learn such a prediction alongside its main output. In \df the network predicts the DINOv2 features of the clean image at every denoising step and takes this prediction back as an input. A head trained in this way would give our video world model the prediction in feature space that a planner needs, and its fed-back input would offer a way to improve the video as well (\cref{sec:method:coupling}). We therefore adapt such a head to our video world model and train it similarly to \df.
Specifically, the head $h_\theta$ predicts the DINO features $\z=\phidino(\Dec(\x_0))$ of the clean frames. Here, $\Dec$ is the SVD decoder, and $\phidino$ is a frozen \emph{target encoder} that gives one feature per cell.

One network call $F_\theta(\x_\sigma;\sigma,\cc,\fb,\act)$ then returns two outputs for all $T$ frames, the denoiser's estimate $\hx_0$ and the head's \emph{DINO estimate} $\hz$, which we write as $D_\theta$ and $h_\theta$. Here $\fb$ is the fed-back DINO input, which is given to the network as zero-initialized input channels per cell. Training runs two passes on the same noisy input (\cref{fig:train,sec:supp:impl}). The first pass, with $\fb=\mathbf 0$ and no gradient, gives the DINO estimate $\tz$, and the second pass takes $\fb=\tz$ for most samples and the real features $\z$ or zeros for the rest. The second pass is trained with
\begin{equation}
  \mathcal L = \mathcal L_{\text{EDM}} + \lambda\,\E_{u}\big[\kappa_u\big(1-\cos(\hz_u,\z_u)\big)-\log\kappa_u\big],
  \label{eq:df}
\end{equation}
where $\hz$ is the DINO estimate of the second pass, $\E_u$ averages over the cells $u\in\Omega$, $\lambda$ weighs the two losses, and $\kappa_u=1+e^{\ell_u}$ is a confidence that the head predicts from a logit $\ell_u$ per cell (\cref{sec:supp:conf}). Intuitively, the head learns to predict the clean future's DINO features at every noise level, it gives a low confidence to cells it cannot predict, and the network learns to use this prediction.

However, \df was developed for image generation with a transformer backbone. We propose two modifications that extend
it to a UNet-based video world model by exploiting its multi-resolution decoder and the temporal redundancy of video,
as described next.

\paragraph{Feature pyramid.} The first modification concerns the architecture. In a transformer, every layer has one token per image patch, and the head of \df takes the tokens of the last layer as input. In a UNet, by contrast, the decoder blocks operate at several resolutions and the prediction is formed across them, so it is not clear which features the head should take as input. We therefore let the head take a feature pyramid built from the outputs of all four decoder blocks, which predicts the future's DINO features more accurately than a head on a single block (\cref{tab:supp:components}).

\paragraph{Copy gate.} The second modification exploits the structure in the data, since most cells of the fixed exterior cameras do not change within a chunk. For such a cell, its DINO features in the most recent frame are a natural prediction. We therefore let the head choose, cell by cell, between copying these features and predicting new ones:
\begin{equation}
  \hz_u = m_u\,\|\mathbf y_u\|\,\frac{\z^{\text{hist}}_u}{\|\z^{\text{hist}}_u\|} + (1-m_u)\,\mathbf y_u,
  \label{eq:gate}
\end{equation}
where $\mathbf y_u$ is the head's own prediction at cell $u$, $\z^{\text{hist}}_u$ are the features of the most recent frame for which the model has DINO features (\cref{sec:method:autonomy}), and $m_u\in(0,1)$ is a gate value that the head predicts for each cell (\cref{sec:supp:gate}). Intuitively, the head copies the most recent features where the scene does not change ($m_u$ close to one) and predicts new features where the arm and the objects move ($m_u$ close to zero). The copied features are rescaled to the norm of $\mathbf y_u$, so the gate changes mainly the direction of the output, on which the losses depend.
On the wrist camera, whose view changes with every motion of the arm, we disable the gate by fixing $m_u=0$, so the head always uses its own prediction.

\subsection{The DINO forecast}
\label{sec:method:dial}

Generating video takes about a hundred network calls per chunk, which is too slow for a planner that evaluates thousands of candidate action sequences. Ideally, the planner would obtain its prediction of the future from a single call. The head of \cref{sec:method:df} makes this possible, because it gives a DINO estimate of the future in every denoising call, including the first.
The first call starts from pure noise at the maximum noise level $\smax$, and its fed-back input is zero.
Its outputs can therefore depend only on the context and the actions $(\cc,\act)$.
In this first call, the head therefore behaves as a \fwm, at the cost of one network call. We call the head's output in this call the \emph{DINO forecast}, and the denoiser's estimate in the same call the \emph{one-step latents}. The planner compares the forecast with the DINO features of the goal image (\cref{sec:method:plan}), and video generation uses it as the initial value of the fed-back input (\cref{sec:method:coupling}). The forecast is cheaper than decoding the one-step latents and applying the target encoder, and it is also closer to the real future's DINO features (\cref{tab:supp:read,fig:sigma}). Using the head's estimate after further denoising steps instead does not improve planning (\cref{tab:steps}).

\subsection{Forecasting several chunks without pixels}
\label{sec:method:autonomy}

The DINO forecast predicts one chunk of the future from the real context. A planner, however, often has to look several chunks ahead, and after the first chunk no real frames exist to serve as context. A head added to a video model cannot continue its forecast without these frames (\cref{tab:supp:readout_full}), because in training the frames of the previous chunk are always part of the context.
Feature-space world models avoid this problem by predicting each chunk from the predicted features of the previous chunks. Our network could do the same if its input included the DINO features of the history frames, and if it had learned in training to forecast when the pixels are missing.

We therefore split the context into $\cc=(\cpix,\cdino)$, the pixel context $\cpix$ and the \emph{DINO history} $\cdino$, which in training gives each history frame its real DINO features as input channels. For a fraction of the training samples, \emph{pixel-context dropout} sets $\cpix$ to zero, so that the model learns to forecast and to generate from $\cdino$ alone. The network can then perform a \emph{DINO-space rollout}, which uses the real pixel context only for the first forecast $\hz_0$, generates no frame, and takes one call for each later chunk,
\begin{equation}
  \hz_{k} = h_\theta\big(\x_{\smax};\,\smax,\,\big(\mathbf 0,\cdino_k\big),\,\mathbf 0,\,\act_{k}\big),\quad k\ge1,
  \label{eq:latent_rollout}
\end{equation}
where $\hz_k$ is the DINO forecast of chunk $k$, and the pixel context and the fed-back input are zero. The DINO history $\cdino_k$ contains, for each history frame, the real features of a recorded frame or the DINO forecast of a predicted one.
Intuitively, after the first chunk the network forecasts from DINO features and the actions alone, as a \fwm does.

\subsection{Planning in DINO space}
\label{sec:method:plan}
With the DINO-space rollout, the network predicts the DINO features of the scene several chunks ahead for any candidate action sequence, at one call per chunk. Given the observation $o_t$ and a goal image $o_g$, we use this prediction to find the action sequence $\act=(\act_0,\dots,\act_{K-1})$ that brings the scene closest to the goal. As in feature-space world models, we compare the last forecast of the rollout with the DINO features of the goal image, cell by cell:
\begin{equation}
  J(\act) = \frac{1}{|\Omega|}\sum_{u\in\Omega} \big(1-\cos\big(\hz_{K-1}(\act)_u,\, \z_{g,u}\big)\big),
  \label{eq:cost}
\end{equation}
where $\hz_{K-1}(\act)$ is the DINO forecast of the last frame (\cref{eq:latent_rollout}) and $\z_g=\phidino(\Dec(\Enc(o_g)))$ are the DINO features of the goal image, passed through the autoencoder like the training target. Intuitively, the cost is low when the scene that the actions lead to resembles the goal image. We minimize $J$ with the cross-entropy method (CEM), which samples $M$ candidate waypoint and gripper sequences, keeps those with the lowest cost, refits its sampling distribution to them, and repeats this $R$ times.

\subsection{Video generation with DINO feedback}
\label{sec:method:coupling}

So far, the head's output has been used only for planning. During video generation, the network also takes the head's DINO estimate back as an input (\cref{sec:method:df}), which can help it generate the frames. The original sampler of \df feeds back the previous step's estimate at every step, so that the errors of each estimate are passed on to the next step, and in our world model this results in worse generation over long rollouts (\cref{sec:exp:gen}). We therefore feed the estimate back only in a band of noise levels, and we feed back a running average of recent estimates instead of the last one (\cref{tab:supp:gen_schedules,tab:samplers}). At sampler step $i$ with noise level $\sigma_i$,
\begin{equation}
  \begin{aligned}
  \fb^{(i)} &= \begin{cases} \bar\fb^{(i)} & \text{if } \sigma_i\in[\slo,\shi],\\ \mathbf 0 & \text{otherwise,}\end{cases}\\
  \bar\fb^{(i)} &= \bar\fb^{(i-1)} + w_{i-1}\big(\hz^{(i-1)}-\bar\fb^{(i-1)}\big),
  \end{aligned}
  \label{eq:feedback}
\end{equation}
where $\hz^{(i-1)}$ is the DINO estimate of the previous step, $[\slo,\shi]$ is the band of noise levels, the state $\bar\fb$ is initialized with the DINO forecast, and $w_{i}=1-\sigma_{i+1}/\sigma_{i}$ is the fraction of the noise level that Euler step $i$ removes. Intuitively, the state moves toward each new estimate at the rate at which the sample moves toward the denoiser's estimate, so it averages the last few estimates. We call this schedule \emph{damped band feedback} and use it by default (\cref{sec:supp:coupling}).

\section{Experiments}
\label{sec:exp}

We compare planning with the DINO forecast with three published \fwms, offline (\cref{sec:exp:plan}) and in closed loop, in simulation and on a real robot (\cref{sec:exp:closed}), and we compare the video of \ours with that of the same model trained for video alone (\cref{sec:exp:gen}). We then use networks built from the same model to separate what the video model and the training on the forecast contribute (\cref{sec:exp:abl}), and we evaluate our design choices (\cref{sec:supp:gate,sec:supp:ablations,sec:supp:coupling}).

\paragraph{Data and models.}\label{sec:exp:setup}\label{sec:exp:impl} We train on the 72.3k training episodes of DROID~\cite{droid} at 5\,Hz. All DROID models start from one Ctrl-World model~\cite{ctrlworld} that we trained for 80k steps from SVD, and they train for 38k further steps with the same data, global batch and EMA (\cref{sec:method,sec:supp:impl}). \ours (exterior only) is trained separately on one exterior camera per sample. By default, video uses damped band feedback, and the planner uses the DINO forecast. All evaluations use held-out episodes and fixed window lists, all models are compared on the same windows and sampler noise, and \cref{sec:supp:impl} describes the intervals and tests.

\subsection{Offline goal reaching}
\label{sec:exp:plan}

\begin{table}[t]
  \centering
  \footnotesize
  \setlength{\tabcolsep}{2.4pt}
  \begin{tabular}{@{}lrrrr@{}}
    \toprule
    & \multicolumn{3}{c}{one chunk} & \multicolumn{1}{r}{multi-chunk} \\
    \cmidrule(lr){2-4}\cmidrule(lr){5-5}
    planner & \multicolumn{1}{r}{cloth} & \multicolumn{1}{r}{other tasks} & \multicolumn{1}{r}{lab} & \multicolumn{1}{r}{subtasks} \\
    \midrule
    no-motion baseline & 11.5\,{\scriptsize$\pm$1.0} & 12.7\,{\scriptsize$\pm$1.0} & 9.8 & 29.2\,{\scriptsize$\pm$3.9} \\
    \midrule
    \multicolumn{5}{@{}l}{\emph{one exterior camera}} \\
    DINO-WM & 6.1\,{\scriptsize$\pm$0.8} & 6.8\,{\scriptsize$\pm$0.6} & 4.2 & 40.0\,{\scriptsize$\pm$6.1} \\
    V-JEPA 2-AC, retrained & 5.9\,{\scriptsize$\pm$0.7} & 7.7\,{\scriptsize$\pm$1.0} & 4.4 & 29.2\,{\scriptsize$\pm$5.9} \\
    V-JEPA 2-AC, released & 15.0\,{\scriptsize$\pm$0.9} & 15.3\,{\scriptsize$\pm$1.2} & 12.5 & 59.3\,{\scriptsize$\pm$8.8} \\
    JEPA-WM & 4.3\,{\scriptsize$\pm$0.6} & 5.6\,{\scriptsize$\pm$0.8} & 3.6 & 26.7\,{\scriptsize$\pm$5.4} \\
    \textbf{Ours} (exterior only) & \textbf{2.6}\,{\scriptsize$\pm$0.4} & \textbf{3.7}\,{\scriptsize$\pm$0.5} & \textbf{2.9} & \textbf{11.1}\,{\scriptsize$\pm$2.2} \\
    \midrule
    \multicolumn{5}{@{}l}{\emph{three cameras}} \\
    \textbf{Ours} (three views) & \textbf{1.5}\,{\scriptsize$\pm$0.3} & \textbf{2.5}\,{\scriptsize$\pm$0.4} & -- & 12.3\,{\scriptsize$\pm$4.1} \\
    \bottomrule
  \end{tabular}
  \caption{\textbf{With one exterior camera, as the baselines, \ours recovers the demonstrated motion more closely than three published \fwms, most clearly over multi-chunk subtasks.} Action error $E$ (cm, $\downarrow$; $\pm$ standard error over episodes) of open-loop plans. Each baseline sees the exterior camera it was trained on, and Ours (exterior only) DROID's other exterior camera (\cref{tab:supp:camera}). V-JEPA 2-AC: retrained by JEPA-WMs, or the released weights. Lab: scored at the set's 30\,Hz rate, with paired differences in \cref{tab:supp:lab}. Bold: the best planner with one exterior camera, and the values of Ours (three views) that are at least as good. Ours: \ours. --: not run.}
  \label{tab:plan}
\end{table}

We first ask how planning with the DINO forecast compares with planning with published \fwms when each plan is executed open loop.

\paragraph{Protocol.} We follow the DROID protocol of JEPA-WMs~\cite{jepawms} on our own windows. Given the current frames and a goal frame, the planner optimizes end-effector \emph{action steps} of 0.27\,s with CEM ($M{=}300$, $R{=}15$), and the plan is executed open loop. Its \emph{action error} $E$ (cm, $\downarrow$) is the L1 distance, summed over $x$, $y$ and $z$, between the planned and the recorded net end-effector motion. The \emph{cloth set} has 110 windows of wiping, folding and moving cloth with the goal 0.8\,s ahead, so a plan has three action steps and spans one chunk. The \emph{other-tasks set} has 110 windows with the same timing from 55 episodes of other DROID tasks, sampled at random and mostly pick and place. JEPA-WMs' own \emph{lab set} has 64 windows that its authors recorded on a DROID robot, also with plans of one chunk. Only 18 of them have a wrist camera, so we plan on it with one exterior camera. The 27 whole \emph{subtasks} from RoboInter~\cite{robointer} (pick, place, transfer and push) take 6 to 18 action steps, or 1.6 to 4.8\,s, and therefore span two to six chunks. We call the first three sets \emph{one-chunk} and the subtasks \emph{multi-chunk}. All sets were fixed before planning (\cref{sec:supp:plan}).

\paragraph{Baselines.} The baselines are DINO-WM~\cite{dinowm}, JEPA-WM~\cite{jepawms} and V-JEPA~2-AC~\cite{vjepa2}, the three models that JEPA-WMs compares on DROID, which we run with the authors' code and DROID checkpoints and with the same CEM, episodes and GPUs as \ours. Each baseline receives one frame of the exterior camera it was trained on and relative end-effector actions, whereas \ours receives seven context frames and the absolute end-effector pose of each candidate and has a much larger backbone (\cref{sec:supp:plan}). The comparison is therefore one of systems, and \cref{sec:exp:abl} separates what the backbone and the training contribute. The \emph{no-motion baseline} keeps the arm still, so its error is the size of the recorded motion.

\paragraph{Results.} \Cref{tab:plan} shows that \ours recovers the demonstrated motion more closely than every baseline. With one exterior camera, as the baselines, it plans to 2.6\,cm on the cloth set, against 4.3\,cm for the best baseline, JEPA-WM, and with three views to 1.5\,cm. The lead is largest over whole subtasks, which span several chunks, with 11.1\,cm against 26.7\,cm or more. It holds on the other-tasks set (\cref{tab:supp:other}) and on JEPA-WMs' own lab set (\cref{tab:supp:lab}), for a second training run of \ours (\cref{sec:supp:impl}), and on the windows on which \ours and the baselines see the same camera (\cref{tab:supp:camera}).

\paragraph{Planning time.} On one GPU, the median plan takes 9\,s for DINO-WM, 49\,s for JEPA-WM, 97 and 98\,s for the two V-JEPA~2-AC models, and 71 and 213\,s for \ours (exterior only) and \ours (three views), and 140 to 420\,s in closed loop (\cref{sec:supp:plan}). With a smaller search, \ours (three views) is level with JEPA-WM at half its planning time (\cref{tab:budget}). Results on RT-1~\cite{rt1} and Bridge~\cite{bridge} are in \cref{sec:supp:other}.

\subsection{Closed-loop planning}
\label{sec:exp:closed}

\begin{table*}[t]
  \centering
  \footnotesize
  \setlength{\tabcolsep}{4pt}
  \begin{tabular}{@{}lccccccccc@{}}
    \toprule
    & \multicolumn{3}{c}{REALM} & \multicolumn{2}{c}{RoboLab} & \multicolumn{2}{c}{both simulators} & \multicolumn{2}{c}{real robot} \\
    \cmidrule(lr){2-4}\cmidrule(lr){5-6}\cmidrule(lr){7-8}\cmidrule(lr){9-10}
    planner & reach & closest (cm) & carry & reach & carry & reach & carry & subgoals & runs \\
    \midrule
    \multicolumn{10}{@{}l}{\emph{one exterior camera}} \\
    DINO-WM & 0/10 & 18.0 & 3/9 & 2/10 & 6/10 & 2/20 & 9/19 & 12/32 & 0/15 \\
    JEPA-WM & 0/10 & 24.9 & 1/9 & 2/10 & 1/10 & 2/20 & 2/19 & 20/38 & \textbf{1/15} \\
    V-JEPA 2-AC, retrained & 0/10 & 22.6 & 3/9 & 1/10 & 2/10 & 1/20 & 5/19 & 7/31 & 0/15 \\
    V-JEPA 2-AC, released & 0/10 & 25.2 & 2/9 & 3/10 & 3/10 & 3/20 & 5/19 & 2/21 & 0/15 \\
    \textbf{Ours} (exterior only) & \textbf{8/10} & \textbf{3.9} & \textbf{6/9} & \textbf{8/10} & \textbf{8/10} & \textbf{16/20} & \textbf{14/19} & \textbf{22/35} & \textbf{1/15} \\
    \midrule
    \multicolumn{10}{@{}l}{\emph{three cameras}} \\
    \textbf{Ours} (three views) & \textbf{9/10} & 4.3 & \textbf{9/9} & 7/10 & \textbf{8/10} & \textbf{16/20} & \textbf{17/19} & \textbf{24/36} & \textbf{4/15} \\
    \bottomrule
  \end{tabular}
  \caption{\textbf{In closed loop, \ours reaches the goal more often than the baselines in simulation, and with three
cameras it completes more runs on a real robot.} Entries of the form $a/b$ are successes out of attempts. \emph{Reach} and \emph{carry}
count the successful tests in each simulator. \emph{Closest} is the median closest approach of the flange to the goal
in the REALM reach tests (cm, lower is better).
On the real robot, \emph{subgoals} counts the attempted subgoals that end with a flange within 5\,cm of the subgoal pose, and
\emph{runs} counts the completed tasks (the five tasks and their subgoals are described in \cref{tab:supp:real_setup}).
 Each baseline sees the exterior
camera on the side it was trained on. Bold marks the best planner with one exterior camera, and the values of \ours
(three views) that are at least as good. Significance tests are in \cref{sec:supp:plan,sec:supp:real}.}
  \label{tab:closed}
\end{table*}

The offline protocol scores a plan against one recorded motion. We therefore also ask whether the lead holds in closed loop, where the robot executes each plan and replans from what it then observes.

\paragraph{Protocol.} The REALM~\cite{realm} and RoboLab~\cite{robolab} simulators reproduce the DROID platform, and we use two scenes in each. Each test starts from one stage of a scripted demonstration and gives the image of the next stage as the goal. The planner must \emph{reach} the pre-grasp pose (the flange, the arm's tool mount, within 5\,cm of its demonstrated position), \emph{carry} the object to its target (the held object within 5\,cm of its target position), checked after every closed-loop step. Every planner plans three action steps of 0.53\,s with the offline CEM, executes the first and replans; we call one such cycle a closed-loop step and allow at most 20. We report the successful tests and, in REALM, the closest approach of the flange to the goal pose (cm, $\downarrow$). On a real Franka arm with the DROID cameras, five tasks are given as sequences of image subgoals from a demonstration. There, we count the subgoals at which the flange ends within 5\,cm of the subgoal pose, and the runs whose last subgoal is judged a success (90 runs; \cref{sec:supp:real}).

\paragraph{Simulation.} \Cref{tab:closed} shows that over the four simulated scenes, \ours (three views) reaches the goal pose in 16 of 20 tests and carries the object in 17 of 19, against at most 3 and 9 for a baseline. It also comes far closer to the goal. In the REALM reach tests, its median closest approach is 4.3\,cm, against at least 18.0\,cm for the baselines, so the baselines miss the goal by a wide margin rather than narrowly (\cref{fig:teaser}a). With one exterior camera, as the baselines, \ours reaches the goal pose as often, in 16 of 20 tests. As offline, each baseline sees the exterior camera on the side it was trained on. With REALM's other exterior camera, they reach in at most 3 of 10 tests (\cref{tab:supp:robolab}).

\paragraph{Real robot.} On the real robot (\cref{tab:closed}, right), the flange of \ours ends within 5\,cm of the subgoal pose in 46 of 71 attempted subgoals over both camera settings, against at most 20 of 38 for a baseline, and \ours completes 5 of 30 runs, against 1 of 60 for the baselines together (\cref{tab:supp:real_pooled}). It does so with a search of 256 rollouts per plan, against 4{,}500 for the baselines. The towel fold is the exception, where \ours ends farther from the subgoals than the baselines (\cref{tab:supp:real_tasks}).

\subsection{Video generation}
\label{sec:exp:gen}

\begin{table*}[t]
  \centering
  \footnotesize
  \setlength{\tabcolsep}{4.2pt}
  \begin{tabular}{@{}lcccccccccc@{}}
    \toprule
    & \multicolumn{5}{c}{exterior cameras} & \multicolumn{5}{c}{wrist camera} \\
    \cmidrule(lr){2-6}\cmidrule(lr){7-11}
    model, feedback & PSNR$\uparrow$ & SSIM$\uparrow$ & LPIPS$\downarrow$ & FID$\downarrow$ & FVD$\downarrow$
    & PSNR$\uparrow$ & SSIM$\uparrow$ & LPIPS$\downarrow$ & FID$\downarrow$ & FVD$\downarrow$ \\
    \midrule
    Base & 22.38 & 0.829 & 0.082 & 9.1 & \textbf{22.9} & 17.14 & 0.590 & 0.314 & 28.8 & 94.9 \\
    \midrule
    \textbf{Ours}, no feedback & 22.32 & 0.826 & 0.083 & 9.3 & 24.4 & 16.96 & 0.584 & 0.315 & 30.1 & 96.7 \\
    \textbf{Ours}, at every step & 22.33 & 0.829 & 0.081 & 8.9 & 22.8 & 16.64 & 0.578 & 0.321 & 27.5 & 87.4 \\
    \textbf{Ours}, damped band & \textbf{22.48}\rlap{$^{\dagger}$} & \textbf{0.830}\rlap{$^{\dagger}$}
    & \textbf{0.080}\rlap{$^{\dagger}$} & \textbf{9.0} & 23.4
    & \textbf{17.18} & \textbf{0.592} & \textbf{0.307}\rlap{$^{\dagger}$} & \textbf{27.8}\rlap{$^{\dagger}$}
    & \textbf{83.3}\rlap{$^{\dagger}$} \\
    \midrule
    \textcolor{gray}{\textbf{Ours}, oracle features} & \textcolor{gray}{24.92} & \textcolor{gray}{0.871} & \textcolor{gray}{0.054} & \textcolor{gray}{7.4} & \textcolor{gray}{18.6} & \textcolor{gray}{23.17} & \textcolor{gray}{0.767} & \textcolor{gray}{0.141} & \textcolor{gray}{19.7} & \textcolor{gray}{57.7} \\
    \bottomrule
  \end{tabular}
  \caption{\textbf{\ours generates better video than Ctrl-World trained for video alone (Base), most clearly on the
  wrist camera, and feedback improves on no feedback in every column.} Ten-chunk rollouts (8\,s) of 256 windows, over all chunks (one chunk: \cref{tab:gen:onechunk};
  gripper: \cref{sec:suppl:gen}). Gray, oracle: the real future's DINO features fed back, which are not available at test time, so the row is an upper bound and not a method. Bold: the better of Base
  and damped band; $^{\dagger}$: significant (95\,\% episode bootstrap), never for Base.}
  \label{tab:gen}
\end{table*}

\begin{figure}[t]
  \centering
  \includegraphics[width=\linewidth]{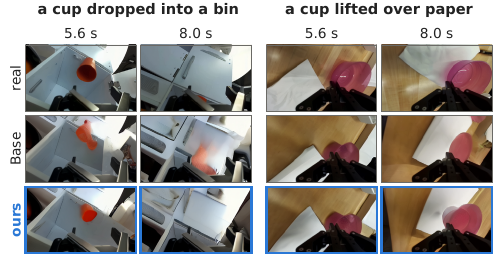}
  \caption{\textbf{On the wrist camera, \ours follows the real video where Base distorts objects over a long rollout.} Ten-chunk rollouts (8\,s) of Base and \ours from the same held-out windows and sampler noise, next to the real frames. Left: the dropped cup falls out of view in the real video and in that of \ours, while Base renders it as a translucent mesh and leaves a smeared trace in the bin. Right: by 8.0\,s, Base has flattened the cup into an oval, while \ours keeps its shape.}
  \label{fig:gen_qual}
  \vspace{-2mm}
\end{figure}

We now ask how the video of \ours compares with that of \emph{Base}, Ctrl-World trained for video alone with the same steps and data, and whether the network uses the forecast when it generates video.

\paragraph{Protocol.} We generate ten-chunk rollouts (8\,s) from 256 held-out windows. We compare them with the autoencoded real frames by PSNR (dB, $\uparrow$), SSIM~\cite{ssim} ($\uparrow$) and LPIPS~\cite{lpips} ($\downarrow$), and as distributions by FID~\cite{fid} ($\downarrow$) and FVD~\cite{fvd} ($\downarrow$).

\paragraph{Comparison with Base.} \ours generates better video than Base (\cref{tab:gen}). It is ahead in nine of the ten columns, most clearly on the wrist camera, where the view changes most. \Cref{fig:teaser,fig:gen_qual} show windows in which Base loses or deforms an object in front of the gripper, while \ours keeps it. The lead replicates on a held-out draw of 256 further windows, significantly on the wrist camera in PSNR, SSIM, LPIPS and FID, while the exterior cameras are level or slightly ahead (\cref{tab:supp:heldout}). In wrist LPIPS, the lead is also larger than the difference between two training runs of Base (\cref{sec:suppl:gen}). At sampling time, both models cost the same per step (\cref{sec:supp:impl}).

\paragraph{Effect of the feedback.} With the same weights and sampler noise, damped band feedback improves every column of \cref{tab:gen} over no feedback, also on the held-out draw (\cref{tab:supp:heldout}). Without feedback, \ours is slightly behind Base in PSNR, so the feedback is what puts its video ahead. Feedback at every step, as in the original sampler of \df, instead lowers the PSNR of the wrist camera below that of no feedback.

\subsection{Controls on the same model}
\label{sec:exp:abl}

\begin{table}[t]
  \centering
  \footnotesize

  \begin{tabular}{@{}lrrrr@{}}
    \toprule
    & \multicolumn{2}{c}{offline, $E$ (cm)} & \multicolumn{2}{c}{REALM} \\
    \cmidrule(lr){2-3}\cmidrule(lr){4-5}
    network & \multicolumn{1}{r}{0.8\,s} & \multicolumn{1}{r}{subtasks} & \multicolumn{1}{r}{reach} & \multicolumn{1}{r}{carry} \\
    \midrule
    \multicolumn{5}{@{}l}{\emph{trained for video alone}} \\
    \quad Base, one-step latents & 2.2 & 20.8 & -- & 3/9 \\
    \quad Base + DINO head & \textbf{1.5} & \textbf{9.6} & 4/10 & 7/9 \\
    \addlinespace
    \multicolumn{5}{@{}l}{\emph{trained for the forecast alone}} \\
    \quad predictor only & 2.3 & 11.5 & \textbf{9/10} & \textbf{9/9} \\
    \addlinespace
    \multicolumn{5}{@{}l}{\emph{trained for video and the forecast}} \\
    \quad \textbf{Ours} & \textbf{1.5} & 12.3 & \textbf{9/10} & \textbf{9/9} \\
    \bottomrule
  \end{tabular}
  \caption{\textbf{Over subtasks, a DINO head is needed; in closed loop, training the network on the forecast makes the planner more precise.} All networks are built from the same model and see three views (the predictor-only model has no copy gate). Past the first chunk, Base and Base + DINO head continue on their one-step latents, and the others in DINO space. The REALM columns give the successful closed-loop tests. Base's one-step latents were evaluated in closed loop on carry only. Bold marks the best values. More results, including RoboLab, are in \cref{tab:supp:readout_full} and \cref{sec:supp:plan}.}
  \vspace{-2mm}
  \label{tab:abl_readout}
\end{table}

\ours differs from the baselines in its backbone, its inputs and its training, and it is trained for two objectives at once. To see where its planning comes from, we compare it with three networks built from the same model, each of which answers one question (\cref{tab:abl_readout}). First, does a network trained only for video already support the planner? Base (\cref{sec:exp:gen}) plans by comparing its one-step latents with the latents of the goal image. Second, is a DINO head on the frozen video model enough, or must the network itself be trained on the forecast? \emph{Base + DINO head} trains the DINO head of \ours on Base's frozen features. Third, does training for video cost the planner anything? The \emph{predictor-only} model has the architecture, inputs and data of \ours, but it is trained for the forecast alone.

One chunk ahead, every network plans well, so the networks differ only when a plan spans several chunks, where the one-step latents of Base fail and a DINO head is needed. A head on the frozen video model is then as accurate as \ours offline, but in closed loop it reaches the goal far less often (6 against 16 of 20 tests over REALM and RoboLab, \cref{sec:supp:plan}; Fisher's exact test, $p=0.004$).
The predictor-only model, in turn, reaches and carries as often as \ours, and it plans slightly worse one chunk ahead, so training for video as well costs the planner nothing. \ours thus matches or exceeds a specialist for each task: its video is better than Base's (\cref{sec:exp:gen}), and it reaches and carries as often as the predictor-only model. %

\paragraph{Design choices.}\label{sec:exp:design} We also ablate different design choices, and we report these ablations in \cref{sec:supp:gate,sec:supp:ablations,sec:supp:coupling}.

\paragraph{Limitations.}\label{sec:exp:limits}
Like the planners of prior work~\cite{dinowm,vjepa2,jepawms}, ours needs a goal image of the same scene, and most of our tests are passed by bringing the arm to the pose that this image shows.

\section{Conclusion}
\label{sec:conclusion}

We have shown that one video diffusion network can be both a \fwm and a video world model. \ours predicts the DINO
features of the future in its first denoising step and continues this forecast for several seconds without generating
the video frames. With this forecast, it plans toward goal images more accurately than three published \fwms, and it reaches its
goals more often in closed loop, both in simulation and on a real robot. With the predicted features fed back during
generation, the same network also generates better video than the same model trained for video alone. Our ablations (controls)
show that training the whole network on the forecast, and not only a head on a frozen video model, is key to precise
closed-loop planning. This work opens up planners that search many futures in feature space and generate only the chosen
future as video.

\section*{LLM Usage Statement}
We used Anthropic's Claude models, through the Claude Code agent in this work. \emph{Code:} they wrote and debugged most of the code for training, evaluation, the planning servers used in simulation and on the real robot, the data analysis and the figures, under the authors' direction. \emph{Experiments:} they launched and monitored cluster jobs and compiled the reported numbers from the experiment logs. \emph{Research:} they took part in discussions of the method and the experimental design, and searched and summarized related work; the research questions, the method and the design decisions were made by the authors. \emph{Writing:} they drafted and edited text in all sections, checked the references against their sources. The authors reviewed all text, code and results, and take full responsibility for the content of this paper.
\section*{Acknowledgements}
This work was supported by the European Union's Horizon Europe projects ERC FRONTIER (No.~101097822), ELIAS (No.~9101120237), ELLIOT (No.~101214398), \v{C}VUT Starting grant ``DREAM-ACT'' (Project ID CVUTStG-26-089), and CTU Future Fund (Project ID: CVUT-BrF-26-22825M). This work was also supported by the EU's Horizon Europe Programme under the Grant agreement No.~10113667 (CLARA Project), and was co-funded by the EU from the Operational Programme Jan Amos Komensk\'{y} (OP JAK) (project ``Center for Artificial Intelligence and Quantum Computing in System Brain Research'', reg.\ no.~CZ.02.01.01/00/23~029/0008437). Compute resources and infrastructure were supported by the Ministry of Education, Youth and Sports of the Czech Republic through the eINFRA CZ (ID:90254).
{
    \small
    \bibliographystyle{ieeenat_fullname}
    \bibliography{main}

@inproceedings{ctrlworld,
  title     = {{Ctrl-World}: A Controllable Generative World Model for Robot Manipulation},
  author    = {Guo, Yanjiang and Shi, Lucy Xiaoyang and Chen, Jianyu and Finn, Chelsea},
  booktitle = {International Conference on Learning Representations (ICLR)},
  year      = {2026}
}

@inproceedings{irasim,
  title     = {{IRASim}: A Fine-Grained World Model for Robot Manipulation},
  author    = {Zhu, Fangqi and Wu, Hongtao and Guo, Song and Liu, Yuxiao and Cheang, Chilam and Kong, Tao},
  booktitle = {IEEE/CVF International Conference on Computer Vision (ICCV)},
  pages     = {9834--9844},
  year      = {2025}
}

@inproceedings{unisim,
  title     = {Learning Interactive Real-World Simulators},
  author    = {Yang, Sherry and Du, Yilun and Ghasemipour, Kamyar and Tompson, Jonathan and Kaelbling, Leslie and Schuurmans, Dale and Abbeel, Pieter},
  booktitle = {International Conference on Learning Representations (ICLR)},
  year      = {2024}
}

@article{cosmos,
  title   = {Cosmos World Foundation Model Platform for Physical {AI}},
  author  = {{NVIDIA} and Agarwal, Niket and others},
  journal = {arXiv preprint arXiv:2501.03575},
  year    = {2025}
}

@article{svd,
  title   = {Stable Video Diffusion: Scaling Latent Video Diffusion Models to Large Datasets},
  author  = {Blattmann, Andreas and Dockhorn, Tim and Kulal, Sumith and Mendelevitch, Daniel and Kilian, Maciej and Lorenz, Dominik and Levi, Yam and English, Zion and Voleti, Vikram and Letts, Adam and Jampani, Varun and Rombach, Robin},
  journal = {arXiv preprint arXiv:2311.15127},
  year    = {2023}
}

@inproceedings{droid,
  title     = {{DROID}: A Large-Scale In-The-Wild Robot Manipulation Dataset},
  author    = {Khazatsky, Alexander and Pertsch, Karl and Nair, Suraj and others},
  booktitle = {Robotics: Science and Systems (RSS)},
  year      = {2024}
}

@inproceedings{edm,
  title     = {Elucidating the Design Space of Diffusion-Based Generative Models},
  author    = {Karras, Tero and Aittala, Miika and Aila, Timo and Laine, Samuli},
  booktitle = {Advances in Neural Information Processing Systems (NeurIPS)},
  year      = {2022}
}

@inproceedings{dust3r,
  title     = {{DUSt3R}: Geometric {3D} Vision Made Easy},
  author    = {Wang, Shuzhe and Leroy, Vincent and Cabon, Yohann and Chidlovskii, Boris and Revaud, Jerome},
  booktitle = {IEEE/CVF Conference on Computer Vision and Pattern Recognition (CVPR)},
  year      = {2024}
}

@inproceedings{vggt,
  title     = {{VGGT}: Visual Geometry Grounded Transformer},
  author    = {Wang, Jianyuan and Chen, Minghao and Karaev, Nikita and Vedaldi, Andrea and Rupprecht, Christian and Novotny, David},
  booktitle = {IEEE/CVF Conference on Computer Vision and Pattern Recognition (CVPR)},
  year      = {2025}
}

@inproceedings{diffusionforcing,
  title     = {Diffusion Forcing: Next-token Prediction Meets Full-Sequence Diffusion},
  author    = {Chen, Boyuan and Mart{\'i} Mons{\'o}, Diego and Du, Yilun and Simchowitz, Max and Tedrake, Russ and Sitzmann, Vincent},
  booktitle = {Advances in Neural Information Processing Systems (NeurIPS)},
  year      = {2024}
}

@inproceedings{selfforcing,
  title     = {Self Forcing: Bridging the Train-Test Gap in Autoregressive Video Diffusion},
  author    = {Huang, Xun and Li, Zhengqi and He, Guande and Zhou, Mingyuan and Shechtman, Eli},
  booktitle = {Advances in Neural Information Processing Systems (NeurIPS)},
  year      = {2025}
}

@inproceedings{lpips,
  title     = {The Unreasonable Effectiveness of Deep Features as a Perceptual Metric},
  author    = {Zhang, Richard and Isola, Phillip and Efros, Alexei A. and Shechtman, Eli and Wang, Oliver},
  booktitle = {IEEE/CVF Conference on Computer Vision and Pattern Recognition (CVPR)},
  year      = {2018}
}

@article{dinov2,
  title   = {{DINOv2}: Learning Robust Visual Features without Supervision},
  author  = {Oquab, Maxime and others},
  journal = {Transactions on Machine Learning Research},
  year    = {2024}
}

@article{realm,
  title   = {{REALM}: A Real-to-Sim Validated Benchmark for Generalization in Robotic Manipulation},
  author  = {Sedlacek, Martin and others},
  journal = {IEEE Robotics and Automation Letters},
  year    = {2026}
}

@inproceedings{robolab,
  title     = {{RoboLab}: A High-Fidelity Simulation Benchmark for Analysis of Task Generalist Policies},
  author    = {Yang, Xuning and Dagli, Rishit and Zook, Alex and Hadfield, Hugo and Goyal, Ankit and Birchfield, Stan and Ramos, Fabio and Tremblay, Jonathan},
  booktitle = {Robotics: Science and Systems (RSS)},
  year      = {2026}
}

@inproceedings{robointer,
  title     = {{RoboInter}: A Holistic Intermediate Representation Suite Towards Robotic Manipulation},
  author    = {Li, Hao and Wang, Ziqin and Ding, Zi-han and Yang, Shuai and Chen, Yilun and Tian, Yang and Hu, Xiaolin and Wang, Tai and Lin, Dahua and Zhao, Feng and Liu, Si and Pang, Jiangmiao},
  booktitle = {International Conference on Learning Representations (ICLR)},
  year      = {2026}
}

@inproceedings{bridge,
  title     = {{BridgeData V2}: A Dataset for Robot Learning at Scale},
  author    = {Walke, Homer and others},
  booktitle = {Conference on Robot Learning (CoRL)},
  year      = {2023}
}

@inproceedings{rt1,
  title     = {{RT-1}: Robotics Transformer for Real-World Control at Scale},
  author    = {Brohan, Anthony and others},
  booktitle = {Robotics: Science and Systems (RSS)},
  year      = {2023}
}

@inproceedings{simplerenv,
  title     = {Evaluating Real-World Robot Manipulation Policies in Simulation},
  author    = {Li, Xuanlin and Hsu, Kyle and Gu, Jiayuan and Mees, Oier and Pertsch, Karl and Walke, Homer Rich and Fu, Chuyuan and Lunawat, Ishikaa and Sieh, Isabel and Kirmani, Sean and Levine, Sergey and Wu, Jiajun and Finn, Chelsea and Su, Hao and Vuong, Quan and Xiao, Ted},
  booktitle = {Conference on Robot Learning (CoRL)},
  year      = {2024}
}

@article{dists,
  title   = {Image Quality Assessment: Unifying Structure and Texture Similarity},
  author  = {Ding, Keyan and Ma, Kede and Wang, Shiqi and Simoncelli, Eero P.},
  journal = {IEEE Transactions on Pattern Analysis and Machine Intelligence},
  volume  = {44},
  number  = {5},
  pages   = {2567--2581},
  year    = {2022}
}

@article{dinoforcing,
  title   = {{Dino Forcing} Flow Models: Do not denoise what you can predict},
  author  = {Ghosh, Arijit and Degeorge, Lucas and Couairon, Paul and Efros, Alexei A. and Kalogeiton, Vicky and Picard, David},
  journal = {arXiv preprint arXiv:2610.11751},
  year    = {2026}
}

@inproceedings{re2pix,
  title     = {Representations Before Pixels: Semantics-Guided Hierarchical Video Prediction},
  author    = {Karypidis, Efstathios and Gidaris, Spyros and Komodakis, Nikos},
  booktitle = {European Conference on Computer Vision (ECCV)},
  year      = {2026}
}

@inproceedings{vpp,
  title     = {Video Prediction Policy: A Generalist Robot Policy with Predictive Visual Representations},
  author    = {Hu, Yucheng and Guo, Yanjiang and others},
  booktitle = {International Conference on Machine Learning (ICML)},
  year      = {2025}
}

@article{mind,
  title   = {{MinD}: Learning A Dual-System World Model for Real-Time Planning and Implicit Risk Analysis},
  author  = {Chi, Xiaowei and others},
  journal = {arXiv preprint arXiv:2506.18897},
  year    = {2025}
}

@inproceedings{fastwam,
  title     = {{Fast-WAM}: Do World Action Models Need Test-time Future Imagination?},
  author    = {Yuan, Tianyuan and Dong, Zibin and Liu, Yicheng and Zhao, Hang},
  booktitle = {Advances in Neural Information Processing Systems (NeurIPS)},
  year      = {2026}
}

@article{agra,
  title   = {Making Foresight Actionable: Repurposing Representation Alignment in World Action Models},
  author  = {Qiu, Lu and others},
  journal = {arXiv preprint arXiv:2606.12217},
  year    = {2026}
}

@inproceedings{guidanceinterval,
  title     = {Applying Guidance in a Limited Interval Improves Sample and Distribution Quality in Diffusion Models},
  author    = {Kynk{\"a}{\"a}nniemi, Tuomas and others},
  booktitle = {Advances in Neural Information Processing Systems (NeurIPS)},
  year      = {2024}
}

@article{prophet,
  title   = {Reinforcing Action Policies by Prophesying},
  author  = {Zhang, Jiahui and others},
  journal = {arXiv preprint arXiv:2511.20633},
  year    = {2025}
}

@article{duetdino,
  title   = {{DUET-DINO}: Simultaneous Cross-View World Modeling for Latent Planning in Robot Manipulation},
  author  = {Nilavadi, Nisarga and others},
  journal = {arXiv preprint arXiv:2609.10506},
  year    = {2026}
}

@article{robojepa,
  title   = {{RoboJEPA}: Scaling Robotic Latent World Models},
  author  = {Zholus, Artem and others},
  journal = {arXiv preprint arXiv:2610.10515},
  year    = {2026}
}

@inproceedings{raenwm,
  title     = {{RAE-NWM}: Navigation World Model in Dense Visual Representation Space},
  author    = {Zhang, Mingkun and others},
  booktitle = {European Conference on Computer Vision (ECCV)},
  year      = {2026}
}

@inproceedings{reconsem,
  title     = {Reconstruction or Semantics? {W}hat Makes a Latent Space Useful for Robotic World Models},
  author    = {Nilaksh and Jha, Saurav and Zholus, Artem and Chandar, Sarath},
  booktitle = {Advances in Neural Information Processing Systems (NeurIPS)},
  year      = {2026}
}

@inproceedings{videorepa,
  title     = {{VideoREPA}: Learning Physics for Video Generation through Relational Alignment with Foundation Models},
  author    = {Zhang, Xiangdong and others},
  booktitle = {Advances in Neural Information Processing Systems (NeurIPS)},
  year      = {2025}
}

@inproceedings{geometryforcing,
  title     = {Geometry Forcing: Marrying Video Diffusion and {3D} Representation for Consistent World Modeling},
  author    = {Wu, Haoyu and others},
  booktitle = {International Conference on Learning Representations (ICLR)},
  year      = {2026}
}

@inproceedings{videojam,
  title     = {{VideoJAM}: Joint Appearance-Motion Representations for Enhanced Motion Generation in Video Models},
  author    = {Chefer, Hila and others},
  booktitle = {International Conference on Machine Learning (ICML)},
  year      = {2025}
}

@inproceedings{kendall,
  title     = {What Uncertainties Do We Need in {Bayesian} Deep Learning for Computer Vision?},
  author    = {Kendall, Alex and Gal, Yarin},
  booktitle = {Advances in Neural Information Processing Systems (NIPS)},
  year      = {2017}
}

@inproceedings{dinowm,
  title     = {{DINO-WM}: World Models on Pre-trained Visual Features enable Zero-shot Planning},
  author    = {Zhou, Gaoyue and Pan, Hengkai and LeCun, Yann and Pinto, Lerrel},
  booktitle = {International Conference on Machine Learning (ICML)},
  year      = {2025}
}

@article{vjepa2,
  title   = {{V-JEPA 2}: Self-Supervised Video Models Enable Understanding, Prediction and Planning},
  author  = {Assran, Mido and others},
  journal = {arXiv preprint arXiv:2506.09985},
  year    = {2025}
}

@article{dinoworld,
  title   = {Back to the Features: {DINO} as a Foundation for Video World Models},
  author  = {Baldassarre, Federico and others},
  journal = {arXiv preprint arXiv:2507.19468},
  year    = {2025}
}

@inproceedings{repa,
  title     = {Representation Alignment for Generation: Training Diffusion Transformers Is Easier Than You Think},
  author    = {Yu, Sihyun and others},
  booktitle = {International Conference on Learning Representations (ICLR)},
  year      = {2025}
}

@inproceedings{redi,
  title     = {Boosting Generative Image Modeling via Joint Image-Feature Synthesis},
  author    = {Kouzelis, Theodoros and others},
  booktitle = {Advances in Neural Information Processing Systems (NeurIPS)},
  year      = {2025}
}

@inproceedings{rcg,
  title     = {Return of Unconditional Generation: A Self-supervised Representation Generation Method},
  author    = {Li, Tianhong and Katabi, Dina and He, Kaiming},
  booktitle = {Advances in Neural Information Processing Systems (NeurIPS)},
  year      = {2024}
}

@inproceedings{selfcond,
  title     = {Analog Bits: Generating Discrete Data using Diffusion Models with Self-Conditioning},
  author    = {Chen, Ting and Zhang, Ruixiang and Hinton, Geoffrey},
  booktitle = {International Conference on Learning Representations (ICLR)},
  year      = {2023}
}

@inproceedings{worldgym,
  title     = {{WorldGym}: World Model as An Environment for Policy Evaluation},
  author    = {Quevedo, Julian and others},
  booktitle = {International Conference on Learning Representations (ICLR)},
  year      = {2026}
}

@inproceedings{worldinworld,
  title     = {{World-in-World}: World Models in a Closed-Loop World},
  author    = {Zhang, Jiahan and others},
  booktitle = {International Conference on Learning Representations (ICLR)},
  year      = {2026}
}

@article{jepawms,
  title   = {What Drives Success in Physical Planning with Joint-Embedding Predictive World Models?},
  author  = {Terver, Basile and others},
  journal = {Transactions on Machine Learning Research},
  year    = {2026}
}

@article{dinov3,
  title   = {{DINOv3}},
  author  = {Sim{\'e}oni, Oriane and others},
  journal = {Transactions on Machine Learning Research},
  year    = {2026}
}

@inproceedings{nwm,
  title     = {Navigation World Models},
  author    = {Bar, Amir and Zhou, Gaoyue and Tran, Danny and Darrell, Trevor and LeCun, Yann},
  booktitle = {IEEE/CVF Conference on Computer Vision and Pattern Recognition (CVPR)},
  year      = {2025}
}

@inproceedings{dinoforesight,
  title     = {{DINO-Foresight}: Looking into the Future with {DINO}},
  author    = {Karypidis, Efstathios and Kakogeorgiou, Ioannis and Gidaris, Spyros and Komodakis, Nikos},
  booktitle = {Advances in Neural Information Processing Systems (NeurIPS)},
  year      = {2025}
}

@inproceedings{uva,
  title     = {Unified Video Action Model},
  author    = {Li, Shuang and Gao, Yihuai and Sadigh, Dorsa and Song, Shuran},
  booktitle = {Robotics: Science and Systems (RSS)},
  year      = {2025}
}

@inproceedings{uwm,
  title     = {Unified World Models: Coupling Video and Action Diffusion for Pretraining on Large Robotic Datasets},
  author    = {Zhu, Chuning and Yu, Raymond and Feng, Siyuan and Burchfiel, Benjamin and Shah, Paarth and Gupta, Abhishek},
  booktitle = {Robotics: Science and Systems (RSS)},
  year      = {2025}
}

@inproceedings{vfmf,
  title     = {{VFMF}: Dense Forecasting by Generating Vision Foundation Model Features},
  author    = {Boduljak, Gabrijel and Lan, Yushi and Rupprecht, Christian and Vedaldi, Andrea},
  booktitle = {International Conference on Machine Learning (ICML)},
  year      = {2026}
}

@inproceedings{cosmospolicy,
  title     = {{Cosmos Policy}: Fine-Tuning Video Models for Visuomotor Control and Planning},
  author    = {Kim, Moo Jin and Gao, Yihuai and Lin, Tsung-Yi and Lin, Yen-Chen and Ge, Yunhao and Lam, Grace and Liang, Percy and Song, Shuran and Liu, Ming-Yu and Finn, Chelsea and Gu, Jinwei},
  booktitle = {International Conference on Learning Representations (ICLR)},
  year      = {2026}
}

@inproceedings{reg,
  title     = {Representation Entanglement for Generation: Training Diffusion Transformers Is Much Easier Than You Think},
  author    = {Wu, Ge and Zhang, Shen and Shi, Ruijing and Gao, Shanghua and Chen, Zhenyuan and Wang, Lei and Chen, Zhaowei and Gao, Hongcheng and Tang, Yao and Yang, Jian and Cheng, Ming-Ming and Li, Xiang},
  booktitle = {Advances in Neural Information Processing Systems (NeurIPS)},
  year      = {2025}
}

@inproceedings{planet,
  title     = {Learning Latent Dynamics for Planning from Pixels},
  author    = {Hafner, Danijar and Lillicrap, Timothy and Fischer, Ian and Villegas, Ruben and Ha, David and Lee, Honglak and Davidson, James},
  booktitle = {International Conference on Machine Learning (ICML)},
  pages     = {2555--2565},
  year      = {2019}
}

@inproceedings{dreamer,
  title     = {Dream to Control: Learning Behaviors by Latent Imagination},
  author    = {Hafner, Danijar and Lillicrap, Timothy and Ba, Jimmy and Norouzi, Mohammad},
  booktitle = {International Conference on Learning Representations (ICLR)},
  year      = {2020}
}

@inproceedings{finn2017foresight,
  title     = {Deep Visual Foresight for Planning Robot Motion},
  author    = {Finn, Chelsea and Levine, Sergey},
  booktitle = {IEEE International Conference on Robotics and Automation (ICRA)},
  year      = {2017}
}

@article{ebert2018foresight,
  title     = {Visual Foresight: Model-Based Deep Reinforcement Learning for Vision-Based Robotic Control},
  author    = {Ebert, Frederik and Finn, Chelsea and Dasari, Sudeep and Xie, Annie and Lee, Alex and Levine, Sergey},
  journal   = {arXiv preprint arXiv:1812.00568},
  year      = {2018}
}

@inproceedings{pathak2018zeroshot,
  title     = {Zero-Shot Visual Imitation},
  author    = {Pathak, Deepak and Mahmoudieh, Parsa and Luo, Guanghao and Agrawal, Pulkit and Chen, Dian and Shentu, Yide and Shelhamer, Evan and Malik, Jitendra and Efros, Alexei A. and Darrell, Trevor},
  booktitle = {International Conference on Learning Representations (ICLR)},
  year      = {2018}
}

@article{ssim,
  title   = {Image Quality Assessment: From Error Visibility to Structural Similarity},
  author  = {Wang, Zhou and Bovik, Alan C. and Sheikh, Hamid R. and Simoncelli, Eero P.},
  journal = {IEEE Transactions on Image Processing},
  volume  = {13},
  number  = {4},
  pages   = {600--612},
  year    = {2004}
}

@inproceedings{fid,
  title     = {{GANs} Trained by a Two Time-Scale Update Rule Converge to a Local {N}ash Equilibrium},
  author    = {Heusel, Martin and Ramsauer, Hubert and Unterthiner, Thomas and Nessler, Bernhard and Hochreiter, Sepp},
  booktitle = {Advances in Neural Information Processing Systems (NeurIPS)},
  year      = {2017}
}

@article{fvd,
  title   = {Towards Accurate Generative Models of Video: A New Metric \& Challenges},
  author  = {Unterthiner, Thomas and van Steenkiste, Sjoerd and Kurach, Karol and Marinier, Rapha{\"e}l and Michalski, Marcin and Gelly, Sylvain},
  journal = {arXiv preprint arXiv:1812.01717},
  year    = {2018}
}

@inproceedings{depthworld,
  title     = {{DepthWorld}: {3D} World Model for Robot Manipulation},
  author    = {Bardhan, Jai and Sivic, Josef and Petrik, Vladimir},
  booktitle = {Conference on Robot Learning (CoRL)},
  year      = {2026}
}

@inproceedings{persistworld,
  title     = {Persistent Robot World Models: Stabilizing Multi-Step Rollouts via Reinforcement Learning},
  author    = {Bardhan, Jai and Drozdik, Patrik and Sivic, Josef and Petrik, Vladimir},
  booktitle = {European Conference on Computer Vision (ECCV)},
  year      = {2026}
}
}

 \clearpage
\setcounter{page}{1}
\maketitlesupplementary
\setcounter{section}{0}\renewcommand{\thesection}{\Alph{section}}\renewcommand{\theHsection}{supp.\Alph{section}}
\setcounter{table}{0}\renewcommand{\thetable}{S\arabic{table}}\renewcommand{\theHtable}{supp.\arabic{table}}
\setcounter{figure}{0}\renewcommand{\thefigure}{S\arabic{figure}}\renewcommand{\theHfigure}{supp.\arabic{figure}}
\setcounter{equation}{0}\renewcommand{\theequation}{S\arabic{equation}}\renewcommand{\theHequation}{supp.\arabic{equation}}

\providecommand{\fwms}{feature-space world models\xspace}

\makeatletter
\newif\if@supptoc
\renewcommand*\l@section[2]{\if@supptoc\let\numberline\supptoc@num\@dottedtocline{1}{0pt}{1.6em}{#1}{#2}\fi}
\def\supptoc@num#1\hskip#2.{\hb@xt@\@tempdima{#1.\hfil}}%
\makeatother
\setcounter{tocdepth}{1}
\begingroup\small
\tableofcontents
\endgroup
\addtocontents{toc}{\protect\@supptoctrue}

\section{Method figures}
\label{sec:supp:figs}

\begin{figure*}[t]
  \centering
  \includegraphics[width=\textwidth]{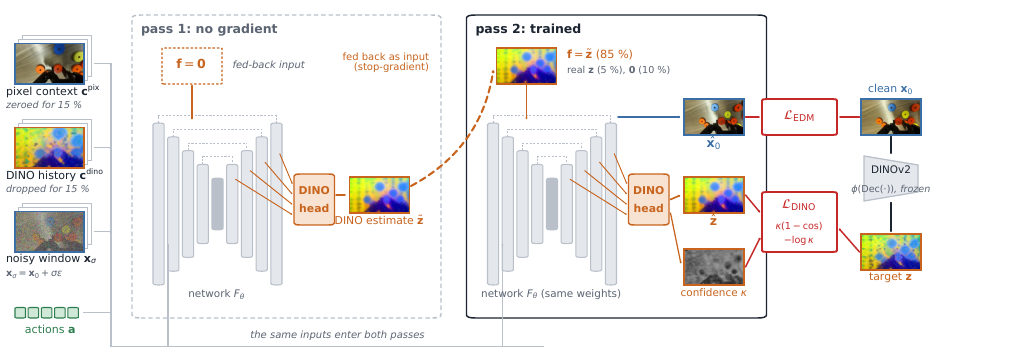}
  \caption{\textbf{One training step of \df: the network first predicts the DINO features of the clean future, then
  receives that prediction as an input.} The same inputs enter two passes of the same network $F_\theta$: the pixel
  context $\cpix$ (set to zero for 15\,\% of the samples by pixel-context dropout), the DINO history $\cdino$ (dropped for
  15\,\%), the noisy window $\x_\sigma$ and the actions $\act$. Pass~1 runs without gradient and with zero fed-back input,
  $\fb=\mathbf 0$. Its DINO head, which reads a feature pyramid over the decoder blocks, returns the DINO estimate $\tz$.
  Pass~2 receives $\tz$ as the fed-back input $\fb$ (dashed: no gradient flows into pass~1). It is trained with the EDM
  loss on the denoiser's estimate $\hx_0$, and with the confidence-weighted DINO loss of \cref{eq:conf} on its DINO
  estimate $\hz$ and confidence $\kappa$, against the frozen DINOv2 features $\z$ of the clean frames. Images: a held-out
  window, wrist camera. DINO maps show the first three principal components of the features; $\kappa$ is dark where the
  model is confident.}
  \label{fig:train}
\end{figure*}

\begin{figure*}[t]
  \centering
  \includegraphics[width=\textwidth]{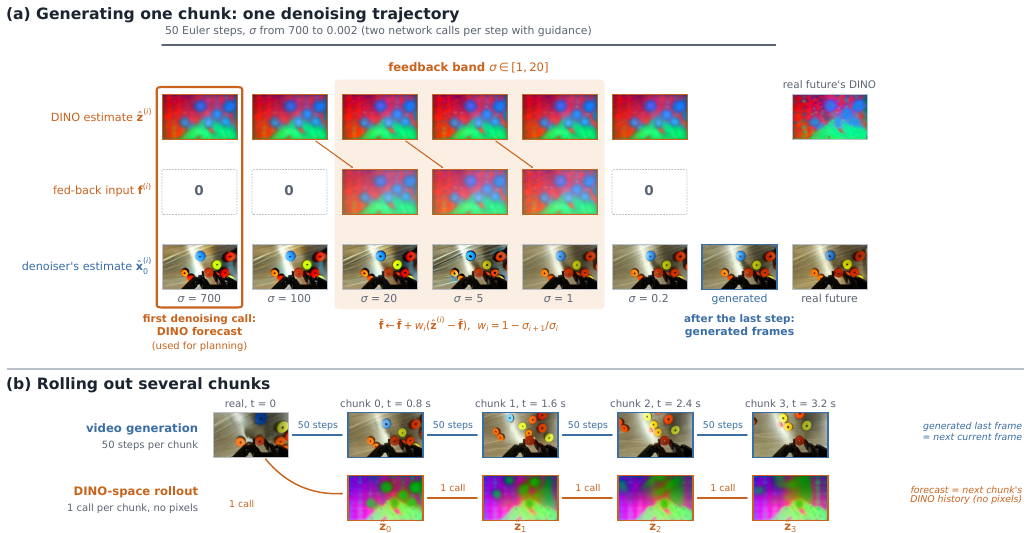}
  \caption{\textbf{Sampling: the DINO forecast is read in the first denoising call, and the remaining steps generate the
  video.} (a)~One 50-step denoising trajectory of one chunk, shown at selected noise levels (wrist camera). Top: the DINO
  estimate $\hz^{(i)}$. Middle: the fed-back input $\fb^{(i)}$ of damped band feedback (\cref{eq:feedback}). It is zero
  outside the band $\sigma\in[1,20]$ and a damped average of the recent DINO estimates inside it; the figure draws it with
  the previous column's estimate, which the average follows closely. Bottom: the denoiser's estimate $\hx_0^{(i)}$,
  decoded. The planner uses only the DINO forecast of the first denoising call, and video generation runs all steps. (b)~Rolling out four chunks. Video
  generation (top) runs 50 steps per chunk and feeds the last generated frame back as the next current frame. A
  DINO-space rollout (bottom) calls the network once per chunk, without pixels after chunk~0, and feeds each DINO
  forecast back as DINO history (\cref{eq:latent_rollout}). DINO maps: first three principal components, one color scale
  per row.}
  \label{fig:sample}
\end{figure*}

\begin{figure*}[t]
  \centering
  \includegraphics[width=\textwidth]{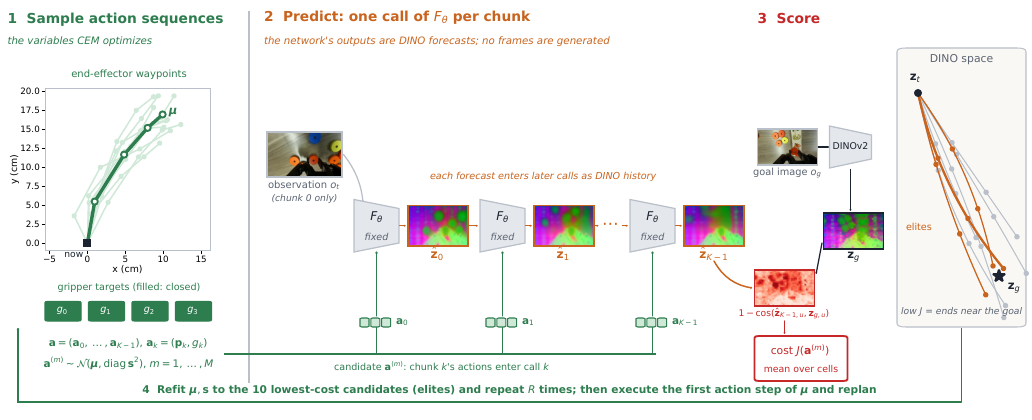}
  \caption{\textbf{Planning with the DINO forecast. The cross-entropy method (CEM) optimizes the action sequence, and
  the network only predicts DINO features.} (1)~CEM samples $M$ candidate action sequences of end-effector waypoints $\mathbf p_k$ and gripper
  targets $g_k$ (dark green: the mean $\boldsymbol\mu$). (2)~For each candidate, the fixed network $F_\theta$ computes a
  DINO-space rollout, in which only chunk~0 sees real frames and each DINO forecast $\hz_k$ enters later calls as DINO
  history. (3)~The last forecast is compared cell by cell with the goal image's DINOv2 features $\z_g$ (red: per-cell
  cost), which gives $J$ (\cref{eq:cost}). Right: schematic rollouts in DINO space from the current features $\z_t$.
  (4)~CEM refits to the lowest-cost candidates and repeats, and the robot executes the first action step. Example: a
  held-out window (wrist camera) with the recorded motion as the mean and illustrative candidates
  (the window of \cref{fig:train,fig:sample}).}
  \label{fig:plan}
\end{figure*}

This section illustrates training (\cref{fig:train}), sampling (\cref{fig:sample}) and planning (\cref{fig:plan}) on one
held-out window, and supports \cref{sec:method:df,sec:method:dial,sec:method:autonomy,sec:method:coupling}. The three
figures expand the two panels of \cref{fig:method} in the main text.

\paragraph{How \cref{fig:method} was made.} \Cref{fig:method} is an illustration on the held-out window of
\cref{fig:train,fig:sample,fig:plan} (wrist camera). The DINO maps of its panel~(a) come from \ours without the copy gate, which is closed on the wrist camera anyway (\cref{sec:supp:gate}), and the trajectory of its panel~(b) was sampled with band feedback, which feeds back the previous step's DINO
estimate; the damped average of \cref{eq:feedback} follows that estimate closely. The noise on $\x_\sigma$ is drawn
schematically.

\paragraph{The examples in \cref{fig:teaser,fig:gen_qual}.} The left side of \cref{fig:teaser} shows the reach test of REALM's banana task at episode~0, seen from REALM's second exterior camera. Every planner starts from the same state with the same goal image, and the baselines plan with their training-side camera, as in \cref{tab:closed}. \ours (three views) reaches the goal pose after 7 plans, 4.4\,cm from it. The plot gives the distance of the flange to the goal pose after every plan; after 20 plans, DINO-WM ends 13.5\,cm from the goal pose, V-JEPA~2-AC (retrained) 23.1\,cm and JEPA-WM 47.6\,cm. The right side shows window 153 of the 256 video windows of \cref{tab:gen} on the wrist camera, at frames 16, 28 and 40 (3.2, 5.6 and 8.0\,s) of the ten-chunk rollouts of Base (the Base of \cref{tab:gen}) and of \ours (damped band feedback), from the same window and sampler noise. \Cref{fig:gen_qual} shows windows 104 and 219, with the same models and sampler noise.

\section{Implementation details}
\label{sec:supp:impl}

This section gives the architecture, training and evaluation details of \ours that \cref{sec:method,sec:exp:setup}
summarize.

\paragraph{World model.} The backbone is Ctrl-World's action-conditioned SVD UNet~\cite{ctrlworld} (1.52\,B parameters)
with its CLIP image and text encoders, the SVD autoencoder and an MLP action encoder. The two exterior cameras and the
wrist camera, $192\times320$ pixels each, are encoded separately to $4\times24\times40$ latents and stacked along the
height into one $4\times72\times40$ latent per frame. Frames are at 5\,Hz. The model sees six history frames as context,
and a window holds the current frame and the next four frames (one 0.8\,s chunk). The actions are 7-dimensional: the
absolute end-effector pose in the robot's base frame (position and Euler angles) and the gripper state of every frame,
scaled to $[-1,1]$ by the dataset's 1st and 99th percentiles. A planner's relative action steps are integrated from the
current pose and interpolated to the 5\,Hz frames before they enter the model.

\paragraph{Input layout.} Every frame enters the UNet's input convolution (\texttt{conv\_in}) as [noisy latent (4) |
current-frame latent (4) | DINO features (768) | confidence (1)], 777 channels in total. The 769 new channels are
zero-initialized, so training starts exactly at the base model. The history frames carry the DINO features of their own
frame, computed from that frame alone (the DINO history $\cdino$), with confidence $q=1$. The window frames carry the
fed-back input $\fb$, which is zero at the first denoising call, with its confidence $q=1-1/\kappa$. The features are normalized
per cell with LayerNorm, without affine parameters, before they enter.

\paragraph{DINO target.} The target encoder is DINOv2-B/14 (\texttt{vit\_base\_patch14\_dinov2.lvd142m}), and the
target $\z=\phidino(\Dec(\x_0))$ is its final-norm patch tokens. It is computed on each view's real frame after the
autoencoder round trip, that is, on the frame decoded from its latent, so the target is what the latent can represent.
Each frame is resized bicubically from $192\times320$ to $336\times560$ pixels, which gives $24\times40$ patches of
14\,px, one per cell.

\paragraph{Head.} The head is a feature pyramid over the four up blocks of the UNet decoder (1280, 1280, 640 and 320
channels). Each tap is projected to 256 channels by a $1\times1$ convolution, resized bilinearly view by view to the
$24\times40$ cell grid (so no information leaks across views), and the taps are summed. Two $3\times3$ convolutions
with GroupNorm and SiLU follow, then the REPA projector as $1\times1$ convolutions ($256\to2048\to2048\to768$, SiLU),
and a $1\times1$ convolution on the projector's last hidden layer that predicts the confidence logit $\ell$. The head has
8.38\,M parameters. Its weights are Xavier-initialized with zero biases, and the confidence convolution is
zero-initialized, so $\kappa=2$ at the start of training. The copy gate's bias is initialized so that $m_u\approx0.05$ on the exterior cameras (a bias of $-3$),
close to the head without a gate; this value was set once and not tuned. The head of the original \df reads only the output of the
last up block through the REPA projector; the pyramid replaces that input (\cref{sec:method:df}).

\paragraph{The EDM loss.} The denoiser uses EDM preconditioning~\cite{edm} and is trained with
\begin{equation}
  \mathcal L_{\text{EDM}} = \E_{\x_0,\sigma,\epsilon}\, \omega(\sigma)\,\big\| D_\theta(\x_0+\sigma\epsilon;\sigma,\cc,\act)-\x_0\big\|^2 ,
  \label{eq:edm}
\end{equation}
where $\epsilon\sim\mathcal N(\mathbf 0,\mathbf I)$, the noise level $\sigma$ has $\ln\sigma\sim\mathcal N(0.7,1.6^2)$,
and $\omega(\sigma)$ is EDM's weight. Intuitively, at any noise level the denoiser estimates the clean future given
the context and the actions.

\paragraph{The DINO history in a DINO-space rollout.} In \cref{eq:latent_rollout}, $\cdino_k$ holds the features of
the six frames 0.8 to 4.8\,s before the current frame of chunk $k$. The current frame, which is the last frame of
chunk $k{-}1$, belongs to the denoised window, so its DINO channels carry the fed-back input, which is zero in a
DINO-space rollout. It therefore enters with neither pixels nor DINO features, as under pixel-context dropout.
$\cdino_k$ thus holds forecasts of chunks up to $k{-}2$, and the motion of chunk $k{-}1$ reaches the model through
the actions.

\paragraph{Losses.} The EDM loss (\cref{eq:edm}) uses $\sigma_{\text{data}}=1$ and SVD's preconditioning, with noise label $c_{\text{noise}}=\tfrac14\ln\sigma$. The action and text conditioning are dropped
together for 5\,\% of the samples, for classifier-free guidance. The DINO term is \cref{eq:conf},
$\kappa\,(1-\cos(\hz,\z))-\log\kappa$ per cell with $\kappa=1+e^{\ell}$, averaged over cells and weighted 0.05 against
the EDM loss. Each training step runs two passes on the same noisy input. The first pass runs without gradient and with
zero fed-back input, and gives the estimate $\tz$. The second pass takes $\tz$ as its fed-back input (the real features
for 5\,\% of the samples and zeros for 10\,\%) and computes both losses. The DINO history is dropped for 15\,\% of the
samples. Pixel-context dropout sets $\cpix$, the history latents and the current-frame latent, to zero for another
15\,\% while keeping their DINO history.

\paragraph{Optimization and compute.} We use AdamW with learning rate $10^{-5}$ and weight decay 0.01, and learning rate
$10^{-4}$ without weight decay for the head. Gradients are clipped at 1. Training uses bf16 mixed precision with FSDP and
gradient checkpointing, and an EMA with decay 0.9995, whose weights are the ones we evaluate. The global batch is 32 and
the seed is 2234. Every DROID model continues the EMA weights of a Ctrl-World model trained on DROID for 80k steps for 38k steps. \ours and
its variants were trained on one node of 8 GPUs (batch 4 per GPU, 2.63\,s per step, 53.5\,GiB peak memory, about
28\,h). Each training step runs two passes of the network, one of them without gradient, and computes the DINO target
from the decoded frames, against one pass for Base. On the same 8-GPU H200 nodes and batch, a replicate of Base takes
0.86\,s per step, so a training step of \ours costs about three times one of Base. Most of the difference is the
target: on one H200 at batch 4, decoding the window and history frames and computing their DINO features takes 1.49 of
the 2.56\,s of a step of \ours, and with these features precomputed a step takes 1.08\,s, against 0.82\,s for Base.
The video comparison
is therefore at equal steps and data, not at equal training compute; at sampling time both make the same number of
network calls per step (two, with guidance).
Base was trained twice with the same data order, global batch, seed and EMA: on the 8-GPU nodes of \ours (the Base
of \cref{tab:gen}) and on a second cluster with different accelerators at batch 1 on each of 32 devices (Base, run 2, in
\cref{tab:supp:gen_schedules}). The draws of the training noise differ between runs, so no two runs are
noise-matched. The two Base runs differ by up to 0.11\,dB in PSNR, and by 0.07\,dB on the wrist camera at one chunk. \ours was also trained a
second time, on the same nodes with seed 2235 (\ours, run 2, in \cref{tab:supp:gen_schedules}). The two runs of \ours
differ by up to 0.06\,dB in PSNR, and the second run keeps the first one's lead over Base on the wrist camera at one
chunk (0.12\,dB, against 0.13\,dB for the first run). With three cameras, the second run plans to 1.6\,cm on the cloth set of
\cref{tab:plan}, against 1.5\,cm for the first; paired on the same windows, the difference is within two standard
errors, so the planning result replicates across training seeds. %
The other repeated
run is trained with the predictor-only model's seed and a reweighted DINO loss, which weights the DINO loss by the
inverse of the density of EDM's training noise levels, capped at 10 (\cref{tab:abl_gen}); with band feedback it differs from \ours without the copy gate by at most 0.05\,dB of
PSNR. \ours (exterior only) is a separate model with the same recipe, initialization, steps and seed. Each of its
training samples holds one of the two exterior cameras, chosen at random, and its copy gate acts on that view. The
predictor-only model is \ours without the copy gate with the weight of the EDM loss set to zero; its seed is 1234.
The control Base + DINO head
(\cref{tab:abl_readout}) trains the pyramid DINO head of \ours for 38k steps on the frozen Base at 118k steps (EMA
weights): the trunk is not updated, the generative loss is off, and the head's learning rate, data order and seed are
those of \ours. Base has no DINO input, so the head reads only Base's features.

\paragraph{Sampler.} We use Euler steps on a Karras schedule~\cite{edm}: 50 steps from $\sigma=700$ to 0.002 (Karras
exponent 7), of which 24 lie above $\sigma=20$, 12 in $[1,20]$ and 14 below 1. Classifier-free guidance acts on the
action and the text, with its scale ramped from 1 to 2 over the window's frames as in SVD; the planner uses no guidance.
Damped band feedback (\cref{eq:feedback}) keeps one running state $\bar\fb$ per guidance branch. The state starts at the
DINO forecast, $\bar\fb^{(1)}=\hz^{(0)}$, moves toward each new DINO estimate with weight
$w_i=1-\sigma_{i+1}/\sigma_i$ (0.18 to 0.27 per step in the band), and is fed back only for $\sigma_i\in[1,20]$. Zeros
are fed at the first step, as in the reference sampler of \df, and outside the band.

\paragraph{Weights of the state of damped band feedback.} Unrolling \cref{eq:feedback}, the state fed back at step $i$ gives the DINO
estimate $\hz^{(j)}$ of an earlier step $j$ the weight $\sigma_i\,(1/\sigma_{j+1}-1/\sigma_j)$. Each estimate therefore
counts in proportion to how much $1/\sigma$ grew at its step. The estimates made above a noise level $s$ together carry a
weight of about $\sigma_i/s$, and in the band about half of the weight lies on the last three estimates. The DINO
forecast keeps $\sigma_i/\sigma_1$: 2.8\,\% at the first step of the band ($\sigma=17.3$) and 0.19\,\% at its last
($\sigma=1.17$), where the 11 estimates made inside the band hold 93\,\%. The fed-back input is thus the head's running
estimate, started by the forecast; it stays close to the forecast in content only because the head's output changes
little with the noise level (\cref{tab:supp:read}).

\paragraph{Evaluation protocols.} Windows are drawn from held-out episodes with seed 42, the same draw for every model. One-chunk sample sets take 8 samples per window, each with its own seed keyed to the window and the sample index, so the sampler noise is paired across models. Frames 1 to 4 are scored against the autoencoded real frames. Ten-chunk rollouts (256 windows, one rollout each) feed the model its own generated frames as context, and their DINO features, computed frame by frame, as DINO history. FID and FVD are computed per camera view over every generated frame and on 16-frame clips, respectively; for the exterior cameras of \cref{tab:gen}, over the frames of both. All differences are paired, with 95\,\% bootstrap intervals over windows. The 256 windows are a seeded draw over all held-out clips and come from 196 episodes, so we also resample episodes (\cref{tab:gen,tab:supp:heldout}); the daggers of \cref{tab:gen} use the intervals clustered by episode. Daggers mark single comparisons and are not corrected for their number. FID is biased upward when windows are resampled, so only its paired differences carry intervals. We call two models level when the interval of their paired difference includes zero, without an equivalence margin.

\paragraph{Which model each result uses.} Several analyses use \ours without the copy gate. \Cref{tab:supp:versions} lists the model and the feedback schedule behind the main tables and figures; the other captions name the model where it is not \ours with the copy gate.

\begin{table}[h]
  \centering
  \footnotesize
  \setlength{\tabcolsep}{3pt}
  \begin{tabular}{@{}p{0.47\linewidth}p{0.24\linewidth}p{0.22\linewidth}@{}}
    \toprule
    result & model & video sampler \\
    \midrule
    \cref{tab:forecast,tab:supp:forecast_ci} & gate & damped band \\
    \cref{fig:sigma} & gate & band \\
    \cref{tab:plan,tab:closed,tab:supp:plan_cat,tab:supp:lab,tab:supp:camera,tab:supp:real_pooled,tab:supp:real_tasks}, \cref{fig:supp:realm_threshold} & gate & none (forecast) \\
    \cref{tab:supp:rerank} & gate & forecast, then damped band \\
    \cref{tab:gen,tab:supp:gen_schedules,tab:supp:heldout}, \cref{tab:gen:onechunk,tab:gen:rollout}, \cref{fig:gen_renders,fig:gen_qual} & gate & as named; default damped band \\
    \cref{tab:abl_readout,tab:supp:readout_full,tab:abl_gate,tab:supp:read,tab:supp:split,tab:supp:robolab} & gate and no gate, as marked & band (forecast $\rho$) \\
    \cref{tab:supp:nogate_gen,tab:samplers} & no gate & as named \\
    \cref{tab:abl_gen,tab:abl_target,tab:budget,tab:steps} & no gate & band (forecast $\rho$) \\
    \cref{tab:supp:probe}, \cref{fig:train,fig:sample,fig:plan} & no gate & damped band \\
    \cref{fig:method} & no gate (panel a) & band (panel b) \\
    \cref{tab:other,tab:supp:onecam_gen,tab:supp:onecam_probe,tab:supp:onecam_plan,tab:supp:onecam_multi} & no gate, one camera & damped band \\
    \cref{fig:teaser} & gate & damped band (b) \\
    \bottomrule
  \end{tabular}
  \caption{\textbf{The model and feedback schedule behind the main results.} Gate: \ours with the copy gate, the main
  model. No gate: \ours without it, trained identically. Planning uses only the DINO forecast and involves no video
  sampler. The predictor-only model has no gate and another seed (\cref{sec:supp:impl}).}
  \label{tab:supp:versions}
\end{table}

\section{The DINO estimate across noise levels}
\label{sec:supp:sigma}

\begin{figure}[t]
  \centering
  \includegraphics[width=\linewidth]{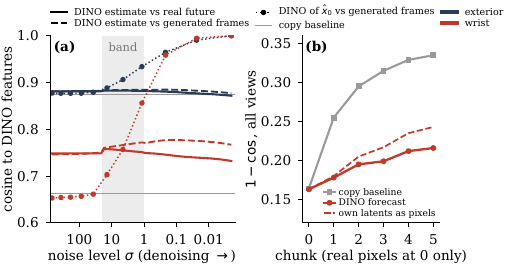}
  \caption{\textbf{The DINO forecast is about as accurate as the later DINO estimates, and it rolls out without pixels.} \ours, 16
  held-out windows. (a)~One 50-step trajectory with band feedback (shaded: the band), chunk~0. Solid: the DINO
  estimate's cosine to the real future. Dashed: the same estimate scored against the frames being generated. Dotted: the
  DINO features of the denoiser's estimate $\hx_0$. Gray: the copy baseline. (b)~DINO-space rollout with real pixels at
  chunk~0 only: the error $1-\rho$ of the DINO forecast over all views, against the copy baseline, which repeats the last
  real frame's features. Dashed: the model's own one-step latents as pixel context instead of zeros. In (b), the copy baseline takes the start frame decoded together with its real window, which shares appearance with the next frames through the temporal autoencoder, so at chunk~0 it is closer to the real future than the copy baseline of \cref{tab:supp:read,tab:forecast,tab:supp:forecast_ci}, which decodes the current frame alone.}
  \label{fig:sigma}
\end{figure}

This section measures how the DINO estimate changes with the noise level of the model's input, and supports
\cref{sec:method:dial,sec:exp:design}. \Cref{tab:supp:probe} and the paragraph on moving and static cells use \ours without the copy gate. \Cref{tab:supp:read} gives the DINO estimate of \ours with and without the copy gate when the head is shown the real future
noised to $\sigma$, in one call with zero fed-back input (16 held-out windows). Its cosine with the real future's
features barely rises from $\sigma=700$ to $\sigma=0.2$: by 0.003 on the exterior cameras and by 0.031 on the wrist
camera. Over the same range, the DINO features of the denoiser's own estimate $\hx_0$ rise from below the copy baseline
to 0.940 on the exterior cameras and 0.907 on the wrist camera. The predictor-only model, the model trained with the
reweighted DINO loss, a model whose head reads one decoder block (\texttt{up\_blocks[1]}), and a model trained from SVD
for 10k steps all show the same pattern. The forecast is read at $\sigma=700$, which lies 3.7 standard deviations above the mean of the
training distribution of $\ln\sigma$ and receives a zero fed-back input in only 10\,\% of the training samples. The flat
rows of \cref{tab:supp:read} show that this extrapolation is benign: the head's output at $\sigma=700$ is as accurate as
at $\sigma=20$, well inside the training range.

\begin{table}[h]
  \centering
  \small
  \setlength{\tabcolsep}{3.2pt}
  \begin{tabular}{@{}lccccc@{}}
    \toprule
    noise level $\sigma$ & 700 & 20 & 5 & 1 & 0.2 \\
    \midrule
    \multicolumn{6}{@{}l}{\emph{exterior cameras}} \\
    \ours, DINO estimate & .881 & .881 & .882 & .883 & .884 \\
    \ours, DINO features of $\hx_0$ & .866 & .870 & .889 & .915 & .940 \\
    no copy gate, DINO estimate & .843 & .844 & .845 & .846 & .846 \\
    no copy gate, DINO features of $\hx_0$ & .865 & .867 & .886 & .913 & .940 \\
    predictor only & .864 & .864 & .865 & .867 & .870 \\
    reweighted DINO loss & .840 & .839 & .839 & .840 & .842 \\
    head on \texttt{up\_blocks[1]} & .775 & .776 & .777 & .779 & .779 \\
    from SVD, 10k steps & .799 & .801 & .803 & .805 & .805 \\
    \midrule
    \multicolumn{6}{@{}l}{\emph{wrist camera}} \\
    \ours, DINO estimate & .748 & .750 & .757 & .769 & .780 \\
    \ours, DINO features of $\hx_0$ & .627 & .639 & .682 & .799 & .907 \\
    no copy gate, DINO estimate & .745 & .747 & .754 & .766 & .776 \\
    no copy gate, DINO features of $\hx_0$ & .629 & .638 & .681 & .798 & .907 \\
    predictor only & .757 & .759 & .766 & .782 & .801 \\
    reweighted DINO loss & .742 & .744 & .749 & .760 & .773 \\
    head on \texttt{up\_blocks[1]} & .706 & .708 & .718 & .731 & .738 \\
    from SVD, 10k steps & .696 & .698 & .714 & .732 & .741 \\
    \bottomrule
  \end{tabular}
  \caption{\textbf{The DINO estimate changes little with the noise level of the input, while the DINO features of the
  denoiser's estimate approach the real future's.} Cosine to the real future's DINOv2 features when the model is given the real window
  noised to $\sigma$ (one call, zero fed-back input; 16 windows, frames 1 to 4, chunk 0). Rows other than ``DINO
  features of $\hx_0$'' give the DINO estimate of each model's head. All rows below the first two are models without the
  copy gate. The copy baseline scores 0.874 on the exterior cameras and 0.663 on the wrist camera.}
  \label{tab:supp:read}
\end{table}

\begin{table}[t]
  \centering
  \footnotesize
  \setlength{\tabcolsep}{2.6pt}
  \begin{tabular}{@{}lccccc@{}}
    \toprule
    & & \multicolumn{2}{c}{exterior} & \multicolumn{2}{c}{wrist} \\
    \cmidrule(lr){3-4}\cmidrule(lr){5-6}
    prediction & steps & chunk 0 & chunk 5 & chunk 0 & chunk 5 \\
    \midrule
    copy baseline & 0 & 0.861 & 0.808 & 0.650 & 0.537 \\
    \midrule
    Base + DINO head & 1 & 0.774 & -- & 0.719 & -- \\
    \midrule
    \multicolumn{6}{@{}l}{\textit{\ours}} \\
    \quad DINO of one-step $\hx_0$ & 1 & 0.853 & 0.798 & 0.623 & 0.508 \\
    \quad DINO forecast & 1 & 0.877 & \textbf{0.845} & \textbf{0.747} & \textbf{0.669} \\
    \quad DINO estimate, last step & 50 & 0.868 & 0.836 & 0.733 & 0.650 \\
    \quad DINO of generated frames & 50 & \textbf{0.891} & 0.827 & 0.743 & 0.568 \\
    \bottomrule
  \end{tabular}
  \caption{\textbf{The DINO forecast is closer to the real future than the copy baseline on every camera, at the first
  chunk and after five.} Forecast cosine $\rho$ on 256 held-out windows, at chunks 0 and 5 of ten-chunk rollouts with
  damped band feedback (at chunk~5 the context is generated). Steps: denoising steps per chunk. One-step $\hx_0$: the
  one-step latents. --: not run. Paired intervals: \cref{tab:supp:forecast_ci}.}
  \label{tab:forecast}
\end{table}

\paragraph{The forecast as a prediction.} \Cref{tab:forecast} asks whether the DINO forecast predicts the future
better than assuming that nothing changes. It compares the forecast with the copy baseline, which repeats the DINO
features of the current frame, on 256 held-out windows. The DINO forecast is closer to the real future than the copy
baseline for every camera group, at the first chunk and after five, and the paired intervals exclude zero
(\cref{tab:supp:forecast_ci}). The lead is largest on the wrist camera, where the view changes most: the forecast
cosine is 0.747 against 0.650 at the first chunk and 0.669 against 0.537 after five. At the first chunk, the forecast
is level with the DINO features of the generated frames on the wrist camera and slightly below them on the exterior
cameras. After five chunks it is clearly ahead on both, because the generated frames have drifted. The lead comes
from the DINO head and not from the image, since the DINO features of the one-step latents are below the copy
baseline. The forecast remains coarse: it does not reach the optimum of its loss, the direction of the mean of the future's normalized DINO features given the context and the actions, and fed back at every denoising step it
degrades the video (\cref{sec:supp:coupling}).

\paragraph{Base on the windows of \cref{tab:forecast}.} In \cref{tab:forecast}, the copy baseline repeats the current frame's DINO features in the rollout of \ours; in the rollout of the second Base run it scores 0.807 on the exterior cameras and 0.530 on the wrist camera at chunk~5. In the rollout of Base on the same 256 windows, the DINO features of
the one-step latents score 0.856 and 0.798 on the exterior cameras at chunks 0 and 5 and 0.625 and 0.502 on the wrist
camera, and those of the generated frames 0.891 and 0.826 on the exterior cameras and 0.738 and 0.559 on the wrist
camera. They are within 0.01 of the corresponding rows of \ours, so the one-step latents and the generated frames of
the two models are equally close to the real future in DINO features.
The DINO estimate of \ours at the last of the 50 steps is below the DINO forecast in every column of \cref{tab:forecast}.
Base + DINO head was evaluated at chunk~0 only.
Its forecast is 0.086 below the copy baseline on the exterior cameras (95\,\% interval 0.080 to 0.093) and 0.069 above
it on the wrist camera (0.058 to 0.080).

\paragraph{Intervals for \cref{tab:forecast}.} \Cref{tab:supp:forecast_ci} gives the paired differences between the
DINO forecast and the copy baseline, and between the DINO forecast and the DINO features of the generated frames, on
the 256 windows of \cref{tab:forecast}. The bootstrap resamples the 196 episodes of the windows. The forecast is ahead
of the copy baseline in every column, with intervals that exclude zero. Against the generated frames, it is slightly
behind on the exterior cameras at chunk~0, level on the wrist camera at chunk~0, and ahead at chunk~5 on both. The
comparison with the generated frames favors the forecast in one respect: under the cosine, a mean prediction has an
advantage over a single sample.

\begin{table}[t]
  \centering
  \footnotesize
  \setlength{\tabcolsep}{1.8pt}
  \begin{tabular}{@{}llcc@{}}
    \toprule
    view & chunk & forecast $-$ copy & forecast $-$ generated \\
    \midrule
    exterior & 0 & $+0.017$ [$+0.014$, $+0.019$] & $-0.014$ [$-0.015$, $-0.012$] \\
     & 5 & $+0.038$ [$+0.035$, $+0.041$] & $+0.018$ [$+0.016$, $+0.020$] \\
    wrist & 0 & $+0.097$ [$+0.086$, $+0.107$] & $+0.004$ [$-0.003$, $+0.010$] \\
     & 5 & $+0.133$ [$+0.126$, $+0.140$] & $+0.101$ [$+0.096$, $+0.107$] \\
    \bottomrule
  \end{tabular}
  \caption{\textbf{On 256 windows, the forecast is ahead of the copy baseline in every column, and ahead of the
  generated frames after five chunks.} Paired difference in forecast cosine $\rho$ between the DINO forecast and the
  copy baseline, and between the DINO forecast and the DINO features of the generated frames (\cref{tab:forecast}), with
  95\,\% bootstrap intervals clustered by episode (196 episodes).}
  \label{tab:supp:forecast_ci}
\end{table}

\paragraph{Moving and static cells.} We split the cells into those whose real features change within the chunk (a
cosine change above 0.15) and the static rest (64 windows, one call with zero fed-back input). On the exterior cameras,
the gain from lower noise is confined to the moving cells, which rise from 0.759 at $\sigma=700$ to 0.787 at
$\sigma=0.2$, while the static cells stay at 0.853. On the wrist camera, most of the gain is also on the moving cells
(from 0.709 to 0.752; static cells from 0.805 to 0.809). Feeding the DINO estimate back repeatedly at the same noise
level adds 0.003 to 0.012 at the first repetition and nothing after it. Even when the real future's features are fed
back with confidence $q=1$, the DINO estimate reaches only 0.872 on the exterior cameras and 0.821 on the wrist camera,
so the network does not pass its fed-back input through to the head unchanged.

\paragraph{Along a denoising trajectory.} In \cref{fig:sigma}a (\ours, band feedback, 16 windows), the DINO estimate
gains at most 0.002 on the exterior cameras and 0.010 on the wrist camera over the DINO forecast, inside the band, and at
$\sigma=0.002$ it ends 0.009 and 0.016 below the forecast (0.009 and 0.014 on the 256 windows of \cref{tab:forecast}). The rest of this paragraph
is measured on \ours without the copy gate. Over the 50 steps of the sampler with band feedback (16 windows), its DINO
estimate stays near 0.843 on the exterior cameras and 0.744 on the wrist camera against the real future. Against the
finished sample it rises only to 0.845 and 0.773 at $\sigma=0.22$, where the DINO features of $\hx_0$ already reach 0.965
and 0.958 against that sample. In the last steps the DINO estimate falls, to 0.818 and 0.729 against the real future at
$\sigma=0.002$. The fall comes from the noise label $c_{\text{noise}}=\tfrac14\ln\sigma$, which at $\sigma=0.002$ lies
4.3 standard deviations below the training distribution of $\ln\sigma$. Holding the label at its value for $\sigma=0.05$
removes the fall and leaves the generated frames unchanged.

\paragraph{DINO-space rollouts.} In the DINO-space rollout of \cref{fig:sigma}b (16 windows), the DINO forecast is
ahead of the copy baseline from chunk~1 on. At chunk~1 the paired difference in error is $-0.077$, with a 95\,\%
window-bootstrap interval of $[-0.096,-0.058]$. Its error ($1-\rho$) grows from 0.163 at chunk~0 to 0.216 at chunk~5, and that of the copy
baseline (the last real frame) from 0.164 to 0.335; the forecast leads by 0.12 at chunks 4 and 5. Feeding the
one-step latents back as pixel context instead of zeros makes later chunks worse ($+0.027$ at chunk~5).

\paragraph{Probes on the frozen features.} Does the head miss DINO content that the network's features hold at low noise? We train new heads on the frozen features of \ours (500 training windows, 150 held-out windows, 4000 steps). They gain as little from $\sigma=700$ to $\sigma=0.2$ as the model's own head (\cref{tab:supp:probe}), so a head of this size reads no more of the future's DINO content from the features at low noise than at pure noise. A small convolutional network on the noisy latent itself improves as the noise falls but stays far below the heads, so computing DINO features from the latent takes more than a small network.

\begin{table}[h]
  \centering
  \small
  \setlength{\tabcolsep}{3.2pt}
  \begin{tabular}{@{}lcccc@{}}
    \toprule
    & \multicolumn{2}{c}{exterior cameras} & \multicolumn{2}{c}{wrist camera} \\
    \cmidrule(lr){2-3}\cmidrule(lr){4-5}
    head & $\sigma{=}700$ & $\sigma{=}0.2$ & $\sigma{=}700$ & $\sigma{=}0.2$ \\
    \midrule
    own head of \ours & 0.845 & 0.847 & 0.765 & 0.783 \\
    new head, same size & 0.801 & 0.804 & 0.729 & 0.746 \\
    new head, 2.5$\times$ size & 0.815 & 0.818 & 0.739 & 0.759 \\
    small CNN on noisy latent & 0.389 & 0.630 & 0.425 & 0.611 \\
    \bottomrule
  \end{tabular}
  \caption{\textbf{Heads trained on the frozen features gain as little from low noise as the model's own head.} Cosine
  to the real future's DINOv2 features at the highest and a low noise level, for heads trained on the frozen features
  of \ours (new pyramid heads of the same size and of 2.5 times the parameters) and for a small convolutional network
  (CNN) on the noisy latent itself (150 held-out windows).}
  \label{tab:supp:probe}
\end{table}

\section{Full generation results}
\label{sec:suppl:gen}

\begin{figure*}[t]
  \centering
  \includegraphics[width=\textwidth]{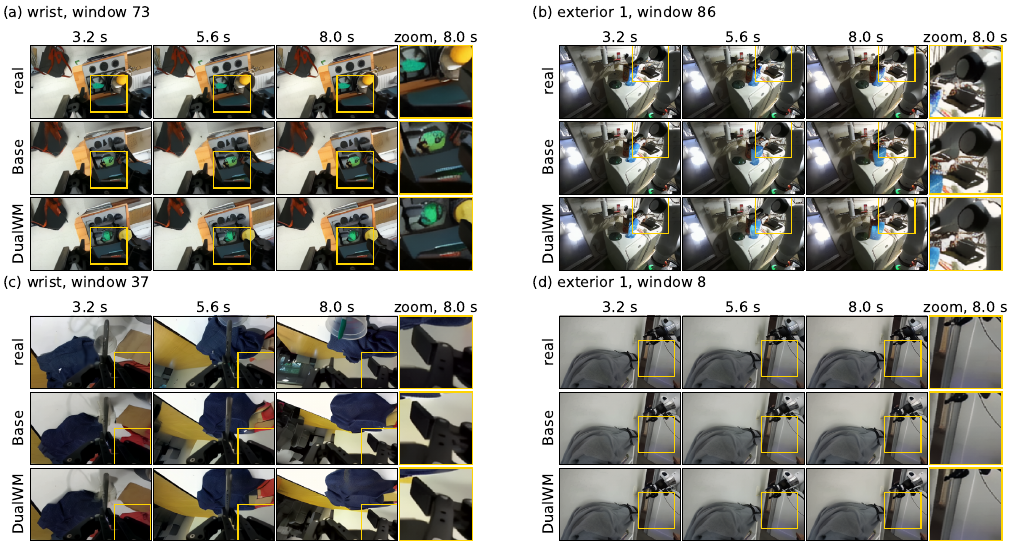}
  \caption{\textbf{More rollouts in which \ours stays closer to the real frames than Base.} Ten-chunk rollouts of Base
  and \ours (damped band feedback) from the same window and sampler noise, with the real (autoencoded) frames, on the
  wrist camera (a,~c) and on the exterior cameras (b,~d). The box marks a $96\times96$ region at 8\,s in which \ours
  stays closer to the real frame, enlarged on the right. }
  \label{fig:gen_renders}
\end{figure*}

This section gives the complete generation results of \ours with damped band feedback against Base, per camera view, behind \cref{tab:gen} and \cref{sec:exp:gen}. The model without the copy gate is in \cref{tab:supp:nogate_gen}. Every block of the tables gives Base, \ours and their paired difference $\Delta$ (\ours minus Base). A dagger marks a difference whose 95\,\% window-bootstrap interval excludes zero, and bold marks the better model where the difference is significant. \Cref{tab:gen:onechunk} scores one-chunk samples (8 per window) with pixel and perceptual metrics and sharpness. \Cref{tab:gen:rollout} scores ten-chunk rollouts per horizon: chunk 0, chunks 1 to 4, chunks 5 to 9 (4 to 8\,s) and all chunks. These two tables compare with the second Base run; \cref{tab:gen} compares with the first. On the wrist camera, \ours is better than Base on PSNR, SSIM, LPIPS and DISTS~\cite{dists} at one chunk, and on PSNR, LPIPS and DISTS over the rollouts. On the exterior cameras it is level with Base at one chunk and better in PSNR over the rollouts, and it is slightly worse in sharpness. Against this second run, no FID or FVD difference is significant on any camera (on the wrist camera, 27.8 against 28.5 and 83.3 against 89.6, both lower for \ours); against the first run, which \cref{tab:gen} uses with an episode bootstrap, the wrist camera's FID and FVD are lower for \ours (27.8 against 28.8 and 83.3 against 94.9). Against the second run, in chunks 5 to 9, points on the gripper, tracked with CoTracker3 from the real current frame through the generated and the real video of the exterior cameras, are 1.6\,cm from their real positions for \ours and 1.9\,cm for Base (4.3 against 4.8\,px); the difference is within the tracker's resolution of about 1\,px, so the two models move the gripper alike. \Cref{fig:gen_qual,fig:gen_renders} show rollouts in which \ours stays closer to the real frames than Base. %

\paragraph{A held-out draw of windows.} The feedback schedule was chosen partly on the evaluation windows (\cref{sec:supp:coupling}), so we repeat the main comparison on a fresh draw: 256 windows from 182 held-out episodes, drawn with another seed, with Base, \ours without feedback and \ours with damped band feedback (\cref{tab:supp:heldout}). Two results replicate. First, against Base, \ours keeps its lead on the wrist camera at one chunk (0.16\,dB), and over all ten chunks it is ahead on the wrist camera in PSNR (0.13\,dB), SSIM, LPIPS and FID; over chunks 5 to 9 its wrist lead is 0.10\,dB, with an interval that includes zero. Second, the gain of damped band feedback over no feedback, on the same weights, is positive in every PSNR column, with intervals that exclude zero (0.10 to 0.32\,dB), and over all ten chunks it improves SSIM, LPIPS, FID and FVD on both camera groups as well, so the schedule's gain replicates on a fresh draw of windows. One result does not replicate: on the exterior cameras, \ours is level with Base in PSNR over all ten chunks and over chunks 5 to 9, where \cref{tab:gen,tab:supp:gen_schedules} mark a small lead. The wrist camera's lead thus replicates, and the exterior cameras are level or slightly ahead. The lead is not a difference between training runs: the second training run of Base (\cref{sec:supp:impl}) differs from the first by at most 0.0015 in wrist LPIPS over all ten chunks on either draw, and \ours leads both runs on both draws, by 0.0066 and 0.0067 on the evaluation windows and by 0.0057 and 0.0072 on the held-out windows, with intervals that exclude zero. As on the evaluation windows, \ours without feedback is below Base (0.11 to 0.22\,dB).

\begin{table*}[t]
  \centering
  \footnotesize
  \setlength{\tabcolsep}{2.2pt}
  \begin{tabular}{@{}lccccc@{}}
    \toprule
    & & \multicolumn{2}{c}{\ours} & \multicolumn{2}{c}{damped band minus} \\
    \cmidrule(lr){3-4}\cmidrule(lr){5-6}
    metric & Base & none & damped & Base & no feedback \\
    \midrule
    \multicolumn{6}{@{}l}{\emph{all ten chunks, as in \cref{tab:gen}}} \\
    PSNR (dB), exterior & 22.67 & 22.55 & 22.68 & $+0.01$ [$-0.04$, $+0.06$] & $+0.13$ [$+0.09$, $+0.19$]$^{\dagger}$ \\
    SSIM, exterior & 0.840 & 0.835 & 0.839 & $-0.0008$ [$-0.0017$, $+0.0001$] & $+0.0037$ [$+0.0026$, $+0.0051$]$^{\dagger}$ \\
    LPIPS, exterior & 0.072 & 0.074 & 0.072 & $-0.0006$ [$-0.0013$, $-0.0000$]$^{\dagger}$ & $-0.0025$ [$-0.0032$, $-0.0019$]$^{\dagger}$ \\
    FID, exterior & 8.26 & 8.42 & 8.19 & $-0.07$ [$-0.49$, $+0.14$] & $-0.23$ [$-0.56$, $-0.16$]$^{\dagger}$ \\
    FVD, exterior & 21.41 & 22.97 & 21.40 & $-0.01$ [$-2.02$, $+1.26$] & $-1.57$ [$-3.83$, $-0.54$]$^{\dagger}$ \\
    PSNR (dB), wrist & 17.54 & 17.39 & 17.67 & $+0.13$ [$+0.04$, $+0.21$]$^{\dagger}$ & $+0.28$ [$+0.22$, $+0.34$]$^{\dagger}$ \\
    SSIM, wrist & 0.605 & 0.599 & 0.608 & $+0.0027$ [$+0.0004$, $+0.0051$]$^{\dagger}$ & $+0.0084$ [$+0.0066$, $+0.0104$]$^{\dagger}$ \\
    LPIPS, wrist & 0.294 & 0.298 & 0.288 & $-0.0057$ [$-0.0084$, $-0.0031$]$^{\dagger}$ & $-0.0096$ [$-0.0117$, $-0.0076$]$^{\dagger}$ \\
    FID, wrist & 28.08 & 29.11 & 27.22 & $-0.85$ [$-1.85$, $-0.14$]$^{\dagger}$ & $-1.88$ [$-3.13$, $-1.33$]$^{\dagger}$ \\
    FVD, wrist & 85.41 & 87.54 & 79.72 & $-5.69$ [$-13.25$, $+1.41$] & $-7.82$ [$-14.52$, $-0.71$]$^{\dagger}$ \\
    \multicolumn{6}{@{}l}{\emph{PSNR (dB), one chunk}} \\
    exterior & 26.37 & 26.26 & 26.36 & $-0.01$ [$-0.05$, $+0.03$] & $+0.10$ [$+0.07$, $+0.12$]$^{\dagger}$ \\
    wrist & 22.42 & 22.31 & 22.58 & $+0.16$ [$+0.09$, $+0.22$]$^{\dagger}$ & $+0.27$ [$+0.23$, $+0.31$]$^{\dagger}$ \\
    \multicolumn{6}{@{}l}{\emph{PSNR (dB), chunks 5--9}} \\
    exterior & 21.50 & 21.38 & 21.51 & $+0.01$ [$-0.05$, $+0.07$] & $+0.13$ [$+0.07$, $+0.19$]$^{\dagger}$ \\
    wrist & 16.02 & 15.81 & 16.12 & $+0.10$ [$-0.01$, $+0.21$] & $+0.32$ [$+0.23$, $+0.41$]$^{\dagger}$ \\
    \bottomrule
  \end{tabular}
  \caption{\textbf{On a held-out draw of windows, \ours keeps its lead over Base on the wrist camera and is level with
  Base in PSNR on the exterior cameras, and damped band feedback improves on no feedback in every metric.} 256 windows from 182 episodes,
  drawn with another seed than the evaluation windows of \cref{tab:gen}; the same protocol and sampler noise for the
  three runs. Differences are paired, with 95\,\% bootstrap intervals clustered by episode (2{,}000 resamples; FID and
  FVD 100); $^{\dagger}$: the interval excludes zero. }
  \label{tab:supp:heldout}
\end{table*}

\begin{table*}[t]
  \centering
  \footnotesize
  \setlength{\tabcolsep}{3pt}
  \begin{tabular}{@{}lccccccccc@{}}
    \toprule
    & \multicolumn{3}{c}{exterior 1} & \multicolumn{3}{c}{exterior 2} & \multicolumn{3}{c}{wrist} \\
    \cmidrule(lr){2-4}\cmidrule(lr){5-7}\cmidrule(lr){8-10}
    metric & Base & \ours & $\Delta$ & Base & \ours & $\Delta$ & Base & \ours & $\Delta$ \\
    \midrule
    PSNR$\uparrow$ & 26.35 & 26.38 & $+0.03$ & 26.30 & 26.35 & $+0.05$ & 22.03 & \textbf{22.23} & $+0.20$$^{\dagger}$ \\
    SSIM$\uparrow$ & 0.901 & 0.902 & $+0.000$ & 0.901 & 0.902 & $+0.000$ & 0.741 & \textbf{0.746} & $+0.005$$^{\dagger}$ \\
    LPIPS$\downarrow$ & 0.038 & 0.038 & $-0.000$ & 0.038 & 0.038 & $-0.000$ & 0.134 & \textbf{0.130} & $-0.004$$^{\dagger}$ \\
    DISTS$\downarrow$ & 0.052 & 0.052 & $+0.000$ & 0.052 & 0.052 & $+0.000$ & 0.104 & \textbf{0.103} & $-0.001$$^{\dagger}$ \\
    sharpness $|\log|\downarrow$ & \textbf{0.043} & 0.046 & $+0.003$$^{\dagger}$ & \textbf{0.042} & 0.044 & $+0.002$$^{\dagger}$ & 0.136 & 0.135 & $-0.001$ \\
    \bottomrule
  \end{tabular}
  \caption{\textbf{One-chunk generation per camera view: \ours improves the wrist camera's PSNR, SSIM, LPIPS and DISTS, is level with Base on these metrics on the exterior cameras, and is slightly worse on the exterior cameras' sharpness.} Base here is the second Base run (\cref{tab:supp:gen_schedules}), on which these metrics were computed. Each block gives Base, \ours with damped band feedback and their paired difference $\Delta$ (\ours minus Base). $N=8$ samples per window, 256 windows.  Sharpness: $|\log|$ of the ratio to the real frame's sharpness. $^{\dagger}$: the paired 95\,\% interval excludes zero; bold: the better model where the difference is significant.}
  \label{tab:gen:onechunk}
\end{table*}

\begin{table*}[t]
  \centering
  \footnotesize
  \setlength{\tabcolsep}{3pt}
  \begin{tabular}{@{}llccccccccc@{}}
    \toprule
    & & \multicolumn{3}{c}{exterior 1} & \multicolumn{3}{c}{exterior 2} & \multicolumn{3}{c}{wrist} \\
    \cmidrule(lr){3-5}\cmidrule(lr){6-8}\cmidrule(lr){9-11}
    metric & chunks & Base & \ours & $\Delta$ & Base & \ours & $\Delta$ & Base & \ours & $\Delta$ \\
    \midrule
    PSNR$\uparrow$ & 0 & 26.28 & 26.30 & $+0.02$ & 26.30 & 26.33 & $+0.03$ & 22.50 & \textbf{22.64} & $+0.14$$^{\dagger}$ \\
     & 1--4 & 22.70 & \textbf{22.79} & $+0.09$$^{\dagger}$ & 22.94 & \textbf{23.01} & $+0.08$$^{\dagger}$ & 17.63 & 17.65 & $+0.02$ \\
     & 5--9 & 21.16 & \textbf{21.30} & $+0.13$$^{\dagger}$ & 21.34 & \textbf{21.47} & $+0.13$$^{\dagger}$ & 15.52 & \textbf{15.70} & $+0.18$$^{\dagger}$ \\
     & all & 22.29 & \textbf{22.39} & $+0.10$$^{\dagger}$ & 22.47 & \textbf{22.57} & $+0.10$$^{\dagger}$ & 17.06 & \textbf{17.18} & $+0.11$$^{\dagger}$ \\
    \addlinespace
    SSIM$\uparrow$ & 0 & 0.897 & 0.898 & $+0.000$ & 0.898 & 0.898 & $+0.000$ & 0.739 & \textbf{0.744} & $+0.006$$^{\dagger}$ \\
     & 1--4 & 0.838 & \textbf{0.839} & $+0.001$$^{\dagger}$ & 0.842 & 0.842 & $+0.001$ & 0.607 & 0.608 & $+0.001$ \\
     & 5--9 & 0.805 & 0.806 & $+0.001$ & 0.807 & 0.808 & $+0.001$ & 0.545 & \textbf{0.548} & $+0.003$$^{\dagger}$ \\
     & all & 0.827 & 0.829 & $+0.001$ & 0.830 & 0.831 & $+0.001$ & 0.589 & \textbf{0.592} & $+0.002$$^{\dagger}$ \\
    \addlinespace
    LPIPS$\downarrow$ & 0 & 0.039 & 0.039 & $-0.000$ & 0.039 & 0.039 & $-0.000$ & 0.136 & \textbf{0.132} & $-0.004$$^{\dagger}$ \\
     & 1--4 & 0.074 & 0.073 & $-0.001$ & 0.072 & \textbf{0.071} & $-0.001$$^{\dagger}$ & 0.284 & \textbf{0.279} & $-0.005$$^{\dagger}$ \\
     & 5--9 & 0.096 & 0.095 & $-0.001$ & 0.097 & \textbf{0.095} & $-0.002$$^{\dagger}$ & 0.373 & \textbf{0.364} & $-0.009$$^{\dagger}$ \\
     & all & 0.081 & 0.080 & $-0.001$ & 0.081 & \textbf{0.080} & $-0.001$$^{\dagger}$ & 0.314 & \textbf{0.307} & $-0.007$$^{\dagger}$ \\
    \addlinespace
    DISTS$\downarrow$ & 0 & 0.053 & 0.053 & $+0.000$ & 0.053 & 0.053 & $+0.000$ & 0.104 & \textbf{0.103} & $-0.001$$^{\dagger}$ \\
     & 1--4 & 0.076 & 0.075 & $-0.000$ & 0.075 & 0.075 & $-0.000$ & 0.164 & \textbf{0.161} & $-0.002$$^{\dagger}$ \\
     & 5--9 & 0.089 & 0.089 & $-0.000$ & 0.089 & \textbf{0.088} & $-0.001$$^{\dagger}$ & 0.196 & \textbf{0.193} & $-0.004$$^{\dagger}$ \\
     & all & 0.080 & 0.080 & $-0.000$ & 0.080 & 0.080 & $-0.001$ & 0.174 & \textbf{0.171} & $-0.003$$^{\dagger}$ \\
    \addlinespace
    FID$\downarrow$ & all & 13.8 & 13.8 & $+0.0$ & 14.0 & 14.0 & $-0.0$ & 28.5 & 27.8 & $-0.8$ \\
    FVD$\downarrow$ & all & 42.5 & 41.4 & $-1.1$ & 44.2 & 43.4 & $-0.8$ & 89.6 & 83.3 & $-6.3$ \\
    \bottomrule
  \end{tabular}
  \caption{\textbf{Ten-chunk rollouts per camera view: \ours is better than Base in PSNR on every camera over chunks 5 to 9 and over all chunks, and in LPIPS and DISTS on the wrist camera at every horizon; the FID and FVD differences are not significant (on the wrist camera, \ours is lower in both).} Base here is the second Base run (\cref{tab:supp:gen_schedules}), on which these metrics were computed. Each block gives Base, \ours with damped band feedback and their paired difference $\Delta$, by horizon: chunk 0, chunks 1 to 4, chunks 5 to 9 (4 to 8\,s) and all chunks. 256 windows, one rollout each; every chunk has 4 frames at 5\,Hz. FID is computed over every generated frame of the view, and FVD on 16-frame clips (frames 1 to 16 and 25 to 40). $^{\dagger}$: the paired 95\,\% interval excludes zero (for FID and FVD, both models are evaluated on the same resampled windows); bold: the better model where the difference is significant.}
  \label{tab:gen:rollout}
\end{table*}

\section{The copy gate}
\label{sec:supp:gate}

\begin{table}[t]
  \centering
  \footnotesize
  \setlength{\tabcolsep}{1.3pt}
  \begin{tabular}{@{}lcccccccc@{}}
    \toprule
    & \multicolumn{3}{c}{forecast $\rho$, exterior} & \multicolumn{3}{c}{planning} & \multicolumn{2}{c}{PSNR, exterior} \\
    \cmidrule(lr){2-4}\cmidrule(lr){5-7}\cmidrule(lr){8-9}
    copy gate & all & static & changing & 0.8\,s & subtasks & carry & 1 chunk & 4--8\,s \\
    \midrule
    \xmark & 0.843 & 0.871 & 0.760 & 1.5 & \textbf{11.3} & 9/9 & 26.28 & 21.22 \\
    \cmark & \textbf{0.881} & \textbf{0.921} & \textbf{0.767} & 1.5 & 12.3 & 9/9 & \textbf{26.36} & \textbf{21.38} \\
    \midrule
    copy baseline & 0.874 & & & & & & & \\
    \bottomrule
  \end{tabular}
  \caption{\textbf{The copy gate makes the DINO forecast reach the copy baseline on the exterior cameras and improves
  their video, without changing planning.} \ours without and with the copy gate, trained identically. Forecast $\rho$ (16 windows, band feedback) at
  chunk~0 over all exterior cells, static cells (86\,\%) and changing cells (\cref{sec:supp:gate}). Planning: $E$ (cm)
  and REALM carry. PSNR (dB): one chunk, and chunks 5 to 9 of ten-chunk rollouts. Paired
  differences (with $-$ without): forecast $+0.038$; subtasks $+0.9$\,cm (s.e.\ 1.2); PSNR, chunks 5 to 9, $+0.17$\,dB
  (95\,\% interval $+0.11$ to $+0.23$). Wrist camera: \cref{sec:supp:gate}.}
  \label{tab:abl_gate}
\end{table}

\paragraph{Definition.} The gate mixes the head's own prediction $\mathbf y_u$ at cell $u$ with the features
$\z^{\text{hist}}_u$ of the newest DINO-history frame (\cref{sec:method:autonomy}), as in \cref{eq:gate}:
\begin{equation}
  \hz_u = m_u\,\|\mathbf y_u\|\,\frac{\z^{\text{hist}}_u}{\|\z^{\text{hist}}_u\|} + (1-m_u)\,\mathbf y_u,
  \label{eq:supp:gate}
\end{equation}
where the gate value is $m_u=\operatorname{sigmoid}(\gamma_u+b_{v(u)})$, $\gamma_u$ is a zero-initialized $1\times1$
convolution of the head's features, and $b_{v(u)}$ is a bias for the camera view $v(u)$ of cell $u$. Intuitively, the
head repeats what it last saw where the scene stays the same and predicts anew where the arm and the objects move. The
copied features are rescaled to the length of $\mathbf y_u$, so the gate changes mainly the direction of the
output, on which the losses and the planning cost depend. The gate is closed on the wrist camera. The newest
DINO-history frame lies 0.8\,s before the current frame, whereas the copy baseline of \cref{tab:forecast} repeats the
current frame.

This section gives the measurements behind \cref{tab:abl_gate}. \Cref{tab:supp:split} splits the DINO forecast's
cosine to the real future by whether a cell changes. We call a cell \emph{static} when the current frame's DINO features
at that cell are close to the real future's (cosine at least 0.9), and \emph{changing} when they are far from them
(cosine below 0.7). On the exterior cameras 86\,\% of the cells are static; on the wrist camera 25\,\%. The copy gate
raises the exterior forecast on the static cells from 0.871 to 0.921 and leaves the changing cells and the wrist camera,
where the gate is closed, almost unchanged. The predictor-only model is also more accurate than \ours without the gate on
the static cells (0.896 against 0.871), but not on the changing cells (0.761 against 0.760). The DINO head trained on
Base's frozen features (\cref{tab:abl_readout}) is less accurate on the static cells (0.792), which explains most of its
lower overall cosine, while it is only 0.02 to 0.03 below the other models on the changing cells, where candidate
action sequences differ. \Cref{tab:supp:nogate_gen} gives the generation results of \ours without the copy gate, with the columns of
\cref{tab:supp:gen_schedules}.

\begin{table}[h]
  \centering
  \small
  \setlength{\tabcolsep}{3pt}
  \begin{tabular}{@{}lcccc@{}}
    \toprule
    & \multicolumn{2}{c}{exterior cameras} & \multicolumn{2}{c}{wrist camera} \\
    \cmidrule(lr){2-3}\cmidrule(lr){4-5}
    model & changing & static & changing & static \\
    \midrule
    Base + DINO head & 0.738 & 0.792 & 0.682 & 0.810 \\
    no copy gate & 0.760 & 0.871 & 0.701 & 0.829 \\
    no copy gate, predictor only & 0.761 & 0.896 & 0.703 & \textbf{0.850} \\
    \ours & \textbf{0.767} & \textbf{0.921} & \textbf{0.704} & 0.835 \\
    \midrule
    share of cells & 14\,\% & 86\,\% & 75\,\% & 25\,\% \\
    \bottomrule
  \end{tabular}
  \caption{\textbf{The models differ mostly on the static cells; on the cells that change they are within 0.03.} Cosine
  of the DINO forecast to the real future's DINOv2 features at chunk~0, 16 held-out windows, split by whether the
  current frame's features at a cell stay close to the future's (static: cosine at least 0.9) or not (changing: below
  0.7); cells in between are left out. Base + DINO head: the DINO head of \ours trained on Base's frozen features; no copy
  gate: \ours without the copy gate.}
  \label{tab:supp:split}
\end{table}

\begin{table*}[t]
  \centering
  \footnotesize
  \setlength{\tabcolsep}{2.0pt}
  \begin{tabular}{@{}llcccccccccc@{}}
    \toprule
    & & \multicolumn{2}{c}{one chunk, exterior} & \multicolumn{2}{c}{one chunk, wrist} & \multicolumn{3}{c}{ten chunks, exterior} & \multicolumn{3}{c}{ten chunks, wrist} \\
    \cmidrule(lr){3-4}\cmidrule(lr){5-6}\cmidrule(lr){7-9}\cmidrule(lr){10-12}
    model & feedback & PSNR$\uparrow$ & DISTS$\downarrow$ & PSNR$\uparrow$ & DISTS$\downarrow$ & PSNR$\uparrow$ & DISTS$\downarrow$ & FID$\downarrow$ & PSNR$\uparrow$ & DISTS$\downarrow$ & FID$\downarrow$ \\
    \midrule
    Base & -- & 26.32 & 0.052 & 22.03 & 0.104 & 21.25 & 0.089 & 8.9 & 15.52 & 0.196 & 28.5 \\
    no gate & no feedback & 26.18 & 0.053 & 21.93 & 0.106 & 21.10 & 0.091 & 9.5 & 15.44 & 0.197 & 30.1 \\
    no gate & at every step & 25.66 & 0.056 & 21.42 & 0.107 & 19.68 & 0.107 & 11.6 & 14.73 & 0.205 & 28.6 \\
    no gate & band & 26.19 & 0.053 & 21.89 & 0.104 & 21.10 & 0.090 & 9.3 & 15.37 & 0.194 & 27.1 \\
    no gate & band, forecast history & \multicolumn{4}{c}{same as band} & 21.09 & 0.090 & 9.2 & 15.39 & 0.193 & 27.2 \\
    no gate & damped band & 26.28 & 0.053 & 22.18 & 0.104 & 21.22 & 0.090 & 9.3 & 15.62 & 0.194 & 27.6 \\
    no gate & oracle features & 27.51 & 0.050 & 26.03 & 0.088 & 24.10 & 0.076 & 7.6 & 22.41 & 0.134 & 19.7 \\
    \bottomrule
  \end{tabular}
  \caption{\textbf{Without the copy gate, the exterior cameras are behind Base in DISTS and FID, and feedback at every
  step degrades long rollouts.} Base here is the second Base run (\cref{tab:supp:gen_schedules}). Generation results of \ours without the copy gate, with the columns and windows of
  \cref{tab:supp:gen_schedules} (ten chunks: PSNR and DISTS over chunks 5 to 9, FID over all chunks). With damped band feedback, the paired differences to Base are, on the exterior cameras, $-0.04$\,dB
  one-chunk PSNR (within the interval), $+0.001$ DISTS and $+0.4$ FID over the rollouts (both significant), and on the
  wrist camera $+0.15$\,dB one-chunk PSNR and $-0.9$ FID (both significant).}
  \label{tab:supp:nogate_gen}
\end{table*}

\section{Additional ablations}
\label{sec:supp:ablations}

\paragraph{What each component does, and what measures it.} \Cref{tab:supp:ledger} lists the components of \ours, the
result that measures each, and the measured effect, including the components whose effect we did not isolate.

\begin{table*}[t]
  \centering
  \footnotesize
  \setlength{\tabcolsep}{3pt}
  \begin{tabular}{@{}p{0.17\linewidth}p{0.2\linewidth}p{0.17\linewidth}p{0.4\linewidth}@{}}
    \toprule
    component & purpose & measured by & measured effect \\
    \midrule
    DINO head and loss (\cref{eq:df}) & the DINO forecast & \cref{tab:forecast,tab:abl_readout} & forecast closer to the
    real future than the copy baseline on every camera; the same head on the frozen Base plans as accurately offline
    (1.48 against 1.50\,cm) and reaches less often in closed loop (REALM, episodes 0 to 9: 5 against 19 of 20, $p<0.001$; REALM and RoboLab, episodes 0 to 4: 6 against 16 of 20, $p=0.004$) \\
    generative loss & video from the same weights & \cref{tab:abl_gen,tab:abl_readout} & without it (predictor only):
    forecast closer to the target, planning 0.7\,cm worse at 0.8\,s, level over subtasks and in REALM \\
    DINO history and pixel-context dropout & DINO-space rollouts & \cref{fig:sigma}, \cref{tab:abl_readout} &
    enable rollouts without pixels (the frozen-network head cannot roll out in DINO space: 74\,cm over subtasks);
    each not ablated alone; the copy gate copies from the DINO history \\
    copy gate & copy static exterior cells & \cref{tab:abl_gate} & exterior forecast $+0.038$, video $+0.17$\,dB over
    chunks 5 to 9; planning unchanged at 0.8\,s, $+0.9$\,cm over subtasks (s.e.\ 1.2) \\
    pyramid head & read the forecast from all decoder blocks & \cref{tab:supp:components,tab:supp:read} & trained with a head on the last decoder block instead: forecast lower by 0.012 to 0.014 on the wrist camera and by 0.002 to 0.003 on the exterior cameras, video and planning level; a head on \texttt{up\_blocks[1]} forecasts worse (0.775 against 0.843 on the exterior cameras, models without the gate) \\
    confidence (\cref{eq:conf}) & weight the DINO loss; fed back & \cref{tab:supp:components}, \cref{sec:supp:conf} & trained without it: forecast lower by 0.031 to 0.035 on the exterior cameras and by 0.007 to 0.022 on the wrist camera, exterior PSNR 0.10 to 0.11\,dB higher, planning level; no planning result uses it as a weight \\
    damped band feedback (\cref{eq:feedback}) & feed the head's estimate back during generation &
    \cref{tab:gen,tab:supp:heldout} & $+0.16$ (exterior) and $+0.22$\,dB (wrist) PSNR over no feedback on the same
    weights over ten chunks, replicated on held-out windows \\
    \bottomrule
  \end{tabular}
  \caption{\textbf{Components of \ours, what each is for, and its measured effect.} Effects are paired differences on
  the same windows or tests, as reported in the tables named.}
  \label{tab:supp:ledger}
\end{table*}

\paragraph{Components added one at a time.} \Cref{tab:supp:components} adds the components of \ours one at a time and compares the DINO forecasts on the 256 windows of \cref{tab:forecast}. Every model starts from the same initialization and is trained for the same 38k steps with the same seed. The first has the DINO head on the last decoder block, as in the original \df, together with the DINO history and pixel-context dropout. Adding the confidence raises the forecast by 0.031 to 0.035 on the exterior cameras and by 0.007 to 0.022 on the wrist camera. Replacing the one-block head with the pyramid adds 0.012 to 0.014 on the wrist camera and 0.002 to 0.003 on the exterior cameras, and the copy gate adds 0.029 to 0.039 on the exterior cameras and 0.003 on the wrist camera. Every step raises the forecast in every column, with paired intervals clustered by episode that exclude zero. A second training run of \ours with another seed (\cref{sec:supp:impl}) forecasts within 0.0003 of the first in every column, so even the smallest step, 0.002 on the exterior cameras, is several times the difference between two runs. Only the full model forecasts the exterior cameras better than the copy baseline at the first chunk. The first two models were trained on the second cluster of \cref{sec:supp:impl}, so the comparison of the pyramid with the one-block head also crosses clusters; the other two steps do not. The video changes much less. On the exterior cameras, the confidence lowers PSNR by 0.10\,dB at one chunk and by 0.11\,dB in chunks 5 to 9, the pyramid leaves it level, and the copy gate raises it by 0.08 and 0.17\,dB, so the full model has the best exterior video of the four over the rollouts. No step changes the wrist camera's PSNR significantly. The cost of the confidence is the size of the 0.11\,dB between two training runs of Base (\cref{sec:supp:impl}). Planning does not separate the models: their error on the cloth set is 1.50 to 1.55\,cm, and no paired difference exceeds 0.05\,cm, against a standard error of 0.10 to 0.13\,cm.

\begin{table*}[t]
  \centering
  \footnotesize
  \setlength{\tabcolsep}{3.0pt}
  \begin{tabular}{@{}lccccccccc@{}}
    \toprule
    & \multicolumn{4}{c}{forecast $\rho$} & \multicolumn{4}{c}{PSNR (dB)} & planning \\
    \cmidrule(lr){2-5}\cmidrule(lr){6-9}\cmidrule(l){10-10}
    & \multicolumn{2}{c}{exterior} & \multicolumn{2}{c}{wrist} & \multicolumn{2}{c}{exterior} & \multicolumn{2}{c}{wrist} & \\
    \cmidrule(lr){2-3}\cmidrule(lr){4-5}\cmidrule(lr){6-7}\cmidrule(lr){8-9}
    model & chunk 0 & chunk 5 & chunk 0 & chunk 5 & 1 chunk & 4--8\,s & 1 chunk & 4--8\,s & $E$ (cm) \\
    \midrule
    copy baseline & 0.861 & 0.808 & 0.650 & 0.537 & & & & & \\
    \midrule
    DINO head, history, dropout & 0.801 & 0.782 & 0.708 & 0.648 & 26.38 & 21.26 & 22.26 & 15.67 & 1.55 \\
    \quad + confidence & 0.836 & 0.813 & 0.730 & 0.655 & 26.28 & 21.15 & 22.23 & 15.65 & 1.50 \\
    \quad + pyramid head & 0.839 & 0.817 & 0.744 & 0.667 & 26.28 & 21.22 & 22.18 & 15.62 & 1.52 \\
    \quad + copy gate (\ours) & \textbf{0.877} & \textbf{0.845} & \textbf{0.747} & \textbf{0.669} & 26.36 & \textbf{21.38} & 22.23 & 15.70 & 1.50 \\
    \bottomrule
  \end{tabular}
  \caption{\textbf{Each component raises the DINO forecast; the video changes little and planning stays level.} Models that add the components of \ours one at a time, on the 256 held-out windows of \cref{tab:forecast} with damped band feedback. Forecast cosine $\rho$ at chunks 0 and 5 of ten-chunk rollouts; PSNR of one-chunk samples (8 per window) and of chunks 5 to 9 of the rollouts; planning error $E$ on the cloth set of \cref{tab:plan} (110 windows, three cameras). The first model's head reads the last decoder block; ``dropout'': pixel-context dropout. In the forecast columns, each row differs from the one above it by a paired difference whose 95\,\% interval, clustered by episode, excludes zero; bold marks the best model where it differs significantly from every other.}
  \label{tab:supp:components}
\end{table*}

This section gives four studies to which \cref{sec:exp:plan,sec:exp:abl} refer: the generative loss
(\cref{tab:abl_gen}), the target encoder (\cref{tab:abl_target}), the planning budget (\cref{tab:budget}) and the
number of denoising steps before the DINO estimate is read (\cref{tab:steps}). All four use \ours without the copy
gate (\cref{tab:supp:versions}).

\begin{table}[t]
  \centering
  \footnotesize
  \setlength{\tabcolsep}{2.6pt}
  \begin{tabular}{@{}cccccccc@{}}
    \toprule
    & & \multicolumn{2}{c}{forecast $\rho$} & \multicolumn{2}{c}{DROID, 0.8\,s} & lab & subtasks \\
    \cmidrule(lr){3-4}\cmidrule(lr){5-6}
    gen.\ loss & seed & exterior & wrist & $E$ (cm) & gripper & $E$ (cm) & $E$ (cm) \\
    \midrule
    \cmark & A & 0.843 & 0.745 & \textbf{1.5} & 17/18 & \textbf{3.5} & \textbf{11.3} \\
    \xmark & B & \textbf{0.864} & \textbf{0.757} & 2.3 & \textbf{18/18} & 4.2 & 11.5 \\
    \cmark$^{*}$ & B & 0.840 & 0.742 & 1.7 & -- & -- & -- \\
    \bottomrule
  \end{tabular}
  \caption{\textbf{Without the generative loss, the DINO forecast is closer to the target features but plans worse one
  chunk ahead and no better over subtasks.} \ours (three views) trained with and without the EDM loss (\xmark: the predictor-only model),
  with the same data and steps. Forecast $\rho$: the DINO forecast's cosine to the real future at chunk~0 (16 windows;
  \cref{tab:supp:read}). Lab: the 18 windows of the JEPA-WMs lab set that have a wrist camera. $^{*}$Trained with the predictor-only model's seed and the
  reweighted DINO loss (\cref{sec:supp:impl}). Paired differences in $E$ at 0.8\,s (standard error): predictor only
  $-$ \ours, $+0.74$ (0.20); seed-B model $-$ \ours, $+0.19$ (0.16); predictor only $-$ seed-B model, $+0.55$ (0.20).}
  \label{tab:abl_gen}
\end{table}

\paragraph{Generative loss.} We ask whether the generative objective matters for planning, or whether a predictor
trained only on the DINO loss would do as well. \Cref{tab:abl_gen} trains \ours with the EDM loss switched off. The
resulting predictor-only model forecasts the real future's features slightly better (0.864 against 0.843 on the
exterior cameras), yet it plans worse at 0.8\,s (2.3 against 1.5\,cm) and is no better on the lab set (4.2 against
3.5\,cm) or on the subtasks (11.5 against 11.3\,cm). The predictor-only model was trained with another seed, so we also
train the generative model with that seed (third row, which also uses the reweighted DINO loss). It plans at 1.7\,cm,
better than the predictor-only model and level with \ours. The generative objective therefore makes the DINO forecast
more useful for planning at 0.8\,s than its similarity to the target features suggests. The higher cosine of the
predictor-only model comes from the static cells: on the exterior cameras it is 0.896 against 0.871 there, and 0.761
against 0.760 on the cells that change (\cref{tab:supp:split}). As for the copy gate, the cosine over all cells is
dominated by cells in which every candidate action sequence makes the same error.

\begin{table}[t]
  \centering
  \small
  \setlength{\tabcolsep}{4pt}
  \begin{tabular}{@{}lcccc@{}}
    \toprule
    & \multicolumn{2}{c}{DROID, 0.8\,s} & subtasks & \\
    \cmidrule(lr){2-3}\cmidrule(lr){4-4}
    target encoder & $E$ (cm)$\downarrow$ & gripper$\uparrow$ & $E$ (cm)$\downarrow$ & s / plan \\
    \midrule
    DINOv2 & \textbf{1.5} & 17/18 & 11.3 & 211 \\
    DINOv3~\cite{dinov3} & 1.7 & \textbf{18/18} & 9.5 & 212 \\
    VGGT-L4~\cite{vggt} & 1.6 & \textbf{18/18} & \textbf{5.2} & 222 \\
    \bottomrule
  \end{tabular}
  \caption{\textbf{The three target encoders plan about equally well at 0.8\,s.} \ours (three views, without the copy
  gate) trained with different target encoders; protocol as in \cref{tab:plan}. VGGT-L4: layer~4 of a VGGT finetuned on DROID.
  Paired differences in $E$ to DINOv2 at 0.8\,s (standard error): DINOv3 $+0.13$ (0.10), VGGT-L4 $+0.04$ (0.10)\,cm.}
  \label{tab:abl_target}
\end{table}

\paragraph{Target encoder.} \Cref{tab:abl_target} replaces DINOv2 by DINOv3 or by VGGT-L4, which takes the three views of a frame as one set and whose features we standardize per channel. At 0.8\,s the three target encoders plan about equally well (the paired differences are at most 0.13\,cm). On the subtasks, VGGT-L4 reaches the lowest error (5.2\,cm), and in REALM it matches DINOv2 on reach and carry and grasps in 3 of 9 tests against 2 of 9 (\cref{tab:supp:robolab}). In video generation, the DINOv3 model needs damped band feedback: with band feedback it loses 0.23\,dB of wrist PSNR in chunks 5 to 9 against the DINOv2 model (256 windows, paired), and with damped band feedback it is level with the DINOv2 model on PSNR, FID and FVD in every view and at every horizon. The VGGT-L4 model is slightly less accurate in pixels: with damped band feedback, its PSNR is 0.07\,dB lower on the exterior cameras at one chunk and 0.09 to 0.12\,dB lower on the wrist camera, and its FID and FVD are level. We keep DINOv2 as the target encoder of the main results: it is much smaller and faster than VGGT-L4 (a ViT-B with 768 channels, against a DINOv3-L encoder followed by four VGGT blocks with 2{,}048 channels), and DINOv3, of the same size, plans about as well. The subtask and RoboLab results suggest that a stronger target such as VGGT-L4 can improve planning further.

\begin{table}[t]
  \centering
  \small
  \setlength{\tabcolsep}{4pt}
  \begin{tabular}{@{}lccc@{}}
    \toprule
    planner, $M\times R$ & rollouts & $E$ (cm)$\downarrow$ & s / plan$\downarrow$ \\
    \midrule
    \ours, $300\times15$ (protocol) & 4{,}500 & \textbf{1.57} & 211 \\
    \ours, $300\times5$ & 1{,}500 & 2.92 & 71 \\
    \ours, $100\times5$ & 500 & 3.95 & 24 \\
    \ours, $50\times3$ & 150 & 6.23 & 8 \\
    \midrule
    JEPA-WM, trained camera & 4{,}500 & 3.91 & 49 \\
    V-JEPA 2-AC, trained camera & 4{,}500 & 5.45 & 97 \\
    DINO-WM, trained camera & 4{,}500 & 5.29 & 9 \\
    \midrule
    JEPA-WM, second camera & 4{,}500 & 7.70 & 49 \\
    V-JEPA 2-AC, second camera & 4{,}500 & 9.00 & 97 \\
    DINO-WM, second camera & 4{,}500 & 8.97 & 9 \\
    \bottomrule
  \end{tabular}
  \caption{\textbf{With a smaller search, \ours is level with JEPA-WM at half its planning time and leads V-JEPA~2-AC
  at less than its planning time.} \ours (three views, without the copy gate) with smaller searches ($M$ candidates, $R$
  iterations), and the baselines with their full search ($300\times15$) on the camera they were trained on and on
  DROID's second exterior camera (\cref{sec:supp:plan}), on 55 windows of the cloth set (one per episode). These 55 windows are a subset
  of the 110 in \cref{tab:plan}, so the errors differ from that table. s / plan: median on one H200 GPU (\ours with the copy gate takes 213\,s at $300\times15$; larger baseline searches on the L40S are in \cref{tab:supp:budget_base}). Paired differences in the text.}
  \label{tab:budget}
\end{table}

\paragraph{Planning cost.} Each plan of \ours takes longer than a plan of the \fwms (\cref{sec:exp:plan}). \Cref{tab:budget} therefore shrinks our search, for \ours without the copy gate, which plans as \ours does at 0.8\,s (1.52 against 1.50\,cm, \cref{tab:supp:paired}). Against the baselines on the camera they were trained on, the lead of the full search shrinks with the search. At about the planning time of V-JEPA~2-AC (71 against 97\,s), \ours errs by 2.9\,cm against 5.5\,cm (paired difference $-2.5$\,cm, standard error 0.7). At less than the planning time of JEPA-WM (24 against 49\,s), it errs by 4.0\,cm against 3.9\,cm ($+0.0$, s.e.\ 0.6), and at the planning time of DINO-WM (8 against 9\,s) by 6.2\,cm against 5.3\,cm ($+0.9$, s.e.\ 0.9). With DROID's second exterior camera, where the baselines err by 7.7 to 9.0\,cm, \ours leads at every search size. The one-call forecast makes the full search affordable for a network of this size; with a smaller search, \ours is level with the best of the baselines, JEPA-WM, at half its planning time, and in closed loop it reaches and carries as often at the baselines' planning time as with its full search (\cref{tab:supp:closed_time}). The times of \cref{tab:budget} and \cref{sec:exp:plan} are medians on one H200 GPU. With the protocol's search, a plan of \ours (exterior only) takes 71\,s and one of \ours (three views) 213\,s (the 110 windows of \cref{tab:plan}). The time of a plan grows with the number of views times the number of candidate rollouts, so one view with 4{,}500 rollouts takes as long as three views with 1{,}500 (71\,s, \cref{tab:budget}).

\paragraph{Larger searches for the baselines.} \Cref{tab:budget} gives \ours a smaller search. We also ask the converse question, namely whether the baselines close the gap when they are given a larger search at a planning time close to that of \ours. On the same 55 windows, with each baseline on the camera it was trained on, we enlarge the CEM of JEPA-WM to $M=600$ candidates and $R=30$ iterations, that of V-JEPA~2-AC to $600\times15$, and that of DINO-WM, whose plans are the fastest, to $1{,}500\times70$. These searches evaluate four, two and 23 times the rollouts of the protocol, and everything else stays as in the protocol. On one L40S GPU they take 376 to 404\,s per plan, about 70\,\% of the time of \ours (three views) (\cref{tab:supp:budget_base}). However, the larger searches lower the baselines' errors by only 0.06 to 0.85\,cm. Every baseline therefore remains behind \ours (three views), by 2.1 to 3.8\,cm, and behind \ours (exterior only), by 1.3 to 3.0\,cm, although the exterior-only model plans in less than half their time. In contrast, \ours without the copy gate gains from a larger search, from 3.95\,cm at $100\times5$ to 1.57\,cm at $300\times15$ (\cref{tab:budget}). The baselines are thus limited by their predictions or their costs rather than by the search.

\begin{table*}[t]
  \centering
  \footnotesize
  \setlength{\tabcolsep}{4pt}
  \begin{tabular}{@{}llrrcccc@{}}
    \toprule
    planner & $M\times R$ & rollouts & s / plan$\downarrow$ & $E$ (cm)$\downarrow$ & \makecell{change to\\$300\times15$} & \makecell{\ours (three views)\\minus planner} & \makecell{\ours (exterior only)\\minus planner} \\
    \midrule
    JEPA-WM & $300\times15$ & 4{,}500 & -- & 3.91\,{\scriptsize$\pm$0.55} & -- & $-2.46$ (0.56) & $-1.63$ (0.55) \\
    & $600\times30$ & 18{,}000 & 404 & 3.59\,{\scriptsize$\pm$0.53} & $-0.32$ (0.21) & $-2.14$ (0.54) & $-1.31$ (0.53) \\
    V-JEPA 2-AC, retrained & $300\times15$ & 4{,}500 & -- & 5.45\,{\scriptsize$\pm$0.79} & -- & $-4.00$ (0.72) & $-3.18$ (0.66) \\
    & $600\times15$ & 9{,}000 & 384 & 4.61\,{\scriptsize$\pm$0.76} & $-0.85$ (0.44) & $-3.16$ (0.74) & $-2.33$ (0.71) \\
    DINO-WM & $300\times15$ & 4{,}500 & -- & 5.29\,{\scriptsize$\pm$0.84} & -- & $-3.84$ (0.83) & $-3.02$ (0.78) \\
    & $1{,}500\times70$ & 105{,}000 & 376 & 5.23\,{\scriptsize$\pm$0.84} & $-0.06$ (0.34) & $-3.78$ (0.83) & $-2.95$ (0.79) \\
    \midrule
    \ours (exterior only) & $300\times15$ & 4{,}500 & 180 & 2.28\,{\scriptsize$\pm$0.42} & & & \\
    \ours (three views) & $300\times15$ & 4{,}500 & 553 & \textbf{1.45}\,{\scriptsize$\pm$0.27} & & & \\
    \bottomrule
  \end{tabular}
  \caption{\textbf{With four to 23 times the rollouts, the baselines improve by at most 0.85\,cm and remain behind both of our models.} Action error $E$ ($\pm$ standard error) on the 55 windows of \cref{tab:budget}, each baseline on the exterior camera it was trained on, with the search of the protocol ($300\times15$) and with a larger one. $M\times R$: candidates and iterations, with 10 elites. s / plan: median on one L40S GPU (the times of the $300\times15$ searches on the H200 are in \cref{tab:budget}). Change and differences: paired by window, in cm, with the standard error in brackets; negative values mean that \ours is closer to the demonstrated motion. \ours with the copy gate, as in \cref{tab:plan}.}
  \label{tab:supp:budget_base}
\end{table*}

\begin{table}[t]
  \centering
  \footnotesize
  \setlength{\tabcolsep}{3pt}
  \begin{tabular}{@{}lccc@{}}
    \toprule
    estimate read after & windows & DINOv2 & DINOv3 \\
    \midrule
    2 steps, to $\sigma{=}17$ & 55 & $+0.05$ (0.15) & $+0.11$ (0.13) \\
    4 steps, to $\sigma{=}17$ & 55 & $-0.04$ (0.14) & $+0.01$ (0.26) \\
    4 steps, to $\sigma\to0$ & 55 & $+0.02$ (0.17) & $+0.05$ (0.26) \\
    8 steps, to $\sigma\to0$ & 28 & $\mathbf{+0.26}$ (0.12) & $-0.12$ (0.31) \\
    8 steps, label at $\sigma{=}0.05$ & 28 & $+0.13$ (0.09) & -- \\
    \bottomrule
  \end{tabular}
  \caption{\textbf{Planning with DINO estimates after more denoising steps is no better than planning with the DINO
  forecast.} Change in action error $E$ (cm) when the planner reads the DINO estimate after $k$ denoising steps instead
  of the DINO forecast, paired on the same windows (standard error in brackets; positive: worse). Each further step
  multiplies the planning cost. Label: the noise label of the network input. Models without the copy gate.}
  \label{tab:steps}
\end{table}

\paragraph{Number of denoising steps.} The planner can read the DINO estimate after $k$ denoising steps instead of the
DINO forecast, including short trajectories that stop at $\sigma\approx17$, where the estimate is most accurate.
\Cref{tab:steps} shows that no variant improves on the DINO forecast, at two to eight times the cost. Running eight
steps down to $\sigma\to0$ increases the error by 0.26\,cm, as the fall of the estimate at the lowest noise levels
(\cref{sec:supp:sigma}) predicts, and holding the noise label at $\sigma{=}0.05$ halves this increase. The DINO forecast
thus ranks candidate action sequences as well as the estimates after further denoising.

\section{Feedback schedules}
\label{sec:supp:coupling}

This section compares damped band feedback (\cref{sec:method:coupling}) with other feedback schedules. It supports \cref{sec:exp:gen}. The schedules are: feedback at every step ($\fb^{(i)}=\hz^{(i-1)}$ at every
step, the original sampler of \df), band feedback ($\fb^{(i)}=\hz^{(i-1)}$ in the band only), band feedback with a
forecast history (generated frames enter the DINO history with their DINO forecast), the held forecast (the DINO
forecast held fixed through the band) and no feedback. \Cref{tab:supp:gen_schedules} gives every schedule's
generation metrics, and \cref{tab:samplers} reports the schedules of \ours without the copy gate as paired differences to its band feedback.

\begin{table*}[t]
  \centering
  \footnotesize
  \setlength{\tabcolsep}{1.4pt}
  \resizebox{\textwidth}{!}{%
  \begin{tabular}{@{}llcccccccccc@{}}
    \toprule
    & & \multicolumn{4}{c}{one chunk (256 windows $\times$ 8 samples)} & \multicolumn{6}{c}{ten chunks (256 windows; chunks 5--9; FID: all chunks)} \\
    \cmidrule(lr){3-6}\cmidrule(lr){7-12}
    & & \multicolumn{2}{c}{exterior cameras} & \multicolumn{2}{c}{wrist camera} & \multicolumn{3}{c}{exterior cameras} & \multicolumn{3}{c}{wrist camera} \\
    \cmidrule(lr){3-4}\cmidrule(lr){5-6}\cmidrule(lr){7-9}\cmidrule(lr){10-12}
    model & feedback & PSNR$\uparrow$ & DISTS$\downarrow$ & PSNR$\uparrow$ & DISTS$\downarrow$ & PSNR$\uparrow$ & DISTS$\downarrow$ & FID$\downarrow$ & PSNR$\uparrow$ & DISTS$\downarrow$ & FID$\downarrow$ \\
    \midrule
    Base & -- & 26.35 & 0.052 & 22.10 & 0.104 & 21.25 & 0.090 & 9.1 & 15.64 & 0.196 & 28.8 \\
    Base, run 2 & -- & 26.32 & 0.052 & 22.03 & 0.104 & 21.25 & 0.089 & 8.9 & 15.52 & 0.196 & 28.5 \\
    \ours & no feedback & 26.26 & 0.053 & 21.98 & 0.105 & 21.20 & 0.090 & 9.3 & 15.48 & 0.197 & 30.1 \\
    \ours & at every step & 26.26 & 0.052 & 21.78 & 0.104 & 21.20 & 0.089 & 8.9 & 15.10 & 0.196 & 27.5 \\
    \ours & band & 26.29 & 0.052 & 21.98 & 0.103 & 21.28 & 0.089 & 8.9 & 15.44 & 0.193 & 27.0 \\
    \ours & band, forecast history & \multicolumn{4}{c}{same as band (no generated history in one chunk)} & 21.24 & 0.089 & 8.9 & 15.44 & 0.193 & 27.0 \\
    \ours & damped band (ours) & 26.36 & 0.052 & \textbf{22.23} & \textbf{0.103} & \textbf{21.38} & \textbf{0.089} & 9.0 & 15.70 & \textbf{0.193} & 27.8 \\
    \ours & held forecast & \multicolumn{4}{c}{ten-chunk rollouts only} & 21.39 & 0.089 & 9.1 & 15.84 & 0.195 & 29.0 \\
    \ours, run 2 & damped band & 26.38 & 0.052 & 22.22 & 0.103 & 21.32 & 0.089 & 9.1 & 15.67 & 0.193 & 27.6 \\
    \midrule
    \multicolumn{2}{@{}l}{damped band $-$ Base} & $+0.02$ & $-0.000$ & $+0.13$$^{\dagger}$ & $-0.001$$^{\dagger}$ & $+0.13$$^{\dagger}$ & $-0.001$$^{\dagger}$ & $-0.2$ & $+0.07$ & $-0.003$$^{\dagger}$ & $-1.0$ \\
    \multicolumn{2}{@{}l}{Base $-$ Base, run 2} & $+0.02$ & $+0.0002$$^{\dagger}$ & $+0.07$$^{\dagger}$ & $+0.000$ & $-0.00$ & $+0.001$$^{\dagger}$ & $+0.2$ & $+0.11$$^{\dagger}$ & $-0.000$ & $+0.3$ \\
    \multicolumn{2}{@{}l}{\ours $-$ \ours, run 2} & $-0.02$ & $+0.000$ & $+0.02$ & $+0.000$ & $+0.06$$^{\dagger}$ & $-0.001$$^{\dagger}$ & $-0.1$ & $+0.03$ & $+0.000$ & $+0.2$ \\
    \midrule
    \ours & oracle features & 27.59 & 0.049 & 26.07 & 0.088 & 24.24 & 0.075 & 7.4 & 22.47 & 0.134 & 19.7 \\
    \bottomrule
  \end{tabular}}
  \caption{\textbf{Fed back at every step, the DINO estimate lowers the wrist camera's PSNR over long rollouts; band
  and damped band feedback keep every camera level with or above Base.} Every feedback schedule of \ours (with the copy
  gate) on the windows of \cref{tab:gen}. Exterior cameras: PSNR and DISTS are averaged over the two cameras. PSNR and DISTS of the ten-chunk rollouts are over chunks 5 to 9; FID is over
  every frame of all ten chunks, and the exterior FID pools the frames of both exterior cameras
  (\cref{tab:gen:rollout} gives it per camera).  $^{\dagger}$: the 95\,\% window-bootstrap interval of the difference
  from Base excludes zero (uncorrected); the FID differences carry no interval here (\cref{tab:gen} tests FID and FVD with the episode bootstrap). Bold: the better of Base and damped band where significant. Forecast history:
  generated frames enter the DINO history with their DINO forecast. Held forecast: the DINO forecast fed back unchanged
  through the band (\cref{sec:supp:coupling}), run for ten-chunk rollouts only. Base: the same network trained for video
  alone, on the cluster of \ours; Base, run 2: the same recipe on a second cluster. \ours, run 2: a second training run
of \ours with another seed. The model without the copy gate: \cref{tab:supp:nogate_gen}.}
  \label{tab:supp:gen_schedules}
\end{table*}

\begin{table*}[t]
  \centering
  \footnotesize
  \setlength{\tabcolsep}{2.6pt}
  \begin{tabular}{@{}lccccc@{}}
    \toprule
    & \multicolumn{2}{c}{one chunk} & \multicolumn{3}{c}{ten chunks} \\
    \cmidrule(lr){2-3}\cmidrule(lr){4-6}
    feedback schedule & PSNR, exterior & PSNR, wrist & PSNR, exterior & PSNR, wrist & FID, wrist \\
    \midrule
    feedback at every step & -0.53$^{\dagger}$ & -0.48$^{\dagger}$ & -1.42$^{\dagger}$ & -0.64$^{\dagger}$ & +1.51$^{\dagger}$ \\
    damped band feedback & \textbf{+0.09}$^{\dagger}$ & \textbf{+0.28}$^{\dagger}$ & \textbf{+0.12}$^{\dagger}$ & \textbf{+0.25}$^{\dagger}$ & +0.52 \\
    held forecast & \textbf{+0.14}$^{\dagger}$ & \textbf{+0.44}$^{\dagger}$ & \textbf{+0.14}$^{\dagger}$ & \textbf{+0.42}$^{\dagger}$ & +1.69$^{\dagger}$ \\
    \bottomrule
  \end{tabular}
  \caption{\textbf{Without the copy gate, damped band feedback raises PSNR over band feedback without a significant FID cost, while feedback at every step lowers it.} All rows are \ours \emph{without} the copy gate, the model of \cref{tab:supp:nogate_gen}; \cref{tab:supp:gen_schedules} gives the same schedules for \ours. Each entry is the paired difference to the model without the copy gate under band feedback (the previous step's DINO estimate fed back for $\sigma\in[1,20]$), on the same windows and sampler noise. Held forecast: the DINO forecast held fixed in the band. 256 windows; one chunk: mean over 8 samples; ten chunks: PSNR over chunks 5 to 9, FID over every frame. $^{\dagger}$: the 95\,\% window-bootstrap interval excludes zero (not corrected for the number of comparisons); bold where that difference is an improvement.}
  \label{tab:samplers}
\end{table*}

\paragraph{Feedback schedules.} For \ours, feeding back the previous step's DINO estimate at every step mainly costs the wrist camera (\cref{tab:supp:gen_schedules}). Against band feedback, its PSNR is 0.20\,dB lower at one chunk and 0.34\,dB lower in chunks 5 to 9 on the wrist camera, which puts it 0.32 and 0.54\,dB below Base, and only 0.03 and 0.08\,dB lower on the exterior cameras; DISTS and FID stay level with Base. Without the copy gate the cost is much larger, 0.5\,dB of PSNR at one chunk on every view and 1.4\,dB in chunks 5 to 9 on the exterior cameras (\cref{tab:samplers,tab:supp:nogate_gen}), so the gate removes most of the harm on the exterior cameras. The rest of this paragraph and \cref{tab:samplers} report the model without the copy gate. Within the band we compare three ways of feeding back the DINO estimate: band feedback (the previous step's estimate, the reference of \cref{tab:samplers}), the held forecast (the DINO forecast held fixed), and damped band feedback (\cref{eq:feedback}). The held forecast raises PSNR most, but it blurs the frames: the wrist FID of ten-chunk rollouts rises by 1.7, and sharpness falls. Damped band feedback raises PSNR on every view, by 0.09\,dB on the exterior cameras and 0.28\,dB on the wrist camera at one chunk and by 0.12 and 0.25\,dB in chunks 5 to 9, with FID, FVD and DISTS unchanged within their intervals (for \ours with the gate, the same four differences are 0.07, 0.25, 0.10 and 0.26\,dB; \cref{tab:supp:gen_schedules}). Because the state $\bar\fb$ of damped band feedback weights each estimate by the growth of $1/\sigma$ at its step (\cref{sec:supp:impl}), it averages over the last few estimates rather than over the whole trajectory. Since the DINO estimate changes little along the trajectory (\cref{sec:supp:sigma}), damping mainly removes the step-to-step variation of the estimate and the self-reinforcement of feeding back the previous step's estimate. With no feedback (\cref{tab:gen}), the DINO history still holds the features of the decoded history frames; only the fed-back input is zero. Band feedback has a slightly lower wrist FID than damped band feedback over the rollouts (27.0 vs.\ 27.8), at a slightly lower PSNR (\cref{tab:supp:gen_schedules}).

\paragraph{How the schedule was chosen.} The band and the damped variant were chosen on the evaluation windows of \cref{tab:gen}, on the model without the copy gate (\cref{tab:samplers}). Feedback above the band alone is harmless, since the window is still mostly noise, and feedback below it costs fidelity, since the content is largely fixed and the DINO estimate falls at the lowest noise levels (\cref{sec:supp:sigma}). On a fresh draw of windows, the PSNR gain of damped band feedback over no feedback replicates (\cref{tab:supp:heldout}).

\section{Planning details}
\label{sec:supp:plan}

This section gives the planning protocols and the additional planning results behind \cref{sec:exp:plan,sec:exp:closed}.

\paragraph{Protocol.} We use JEPA-WMs' offline DROID protocol~\cite{jepawms} unchanged, and score the plans with our error $E$
(\cref{sec:exp:plan}) instead of the authors' own metric. CEM runs with $M=300$
candidates, $R=15$ iterations and 10 elites, a mean of 0 and a standard deviation of 0.1 on every action dimension, the
current mean re-inserted as a sample, and a box clip of 0.1 on the six pose dimensions and 0.75 on the gripper. The three
planned action steps are executed open loop. The baselines run in the authors' code with their released DROID
checkpoints, and our models run through the same CEM on the same episodes. One action step is 4 frames of 15\,Hz video
(0.27\,s), the training cadence of the DROID models; the authors' loader assumes 30\,fps, so the configuration sets
8\,fps to obtain it. Our planner interpolates each candidate's three waypoints to the 5\,Hz frames of its chunks,
computes the DINO-space rollout over the chunks that cover them (\cref{eq:latent_rollout}; real pixels at chunk 0 only),
and scores $1-\cos$ between the DINO forecast of the last frame and the goal image's DINO features (\cref{eq:cost}). Its
context is seven real frames 0.8\,s apart.

\paragraph{Inputs of the compared systems.} Every baseline receives one frame of one exterior camera, the current one,
cropped to its central square and resized to the model's resolution (224 pixels for DINO-WM, 256 for the others), and
predicts under relative end-effector actions (translation, rotation and gripper change per action step). The released
V-JEPA~2-AC also receives the arm's pose and gripper state; the other three receive no robot state.
The released checkpoints were trained on one exterior camera, the one on the robot's left (see ``Camera side'' below),
and we did not retrain any baseline. Offline, each baseline receives this camera, and \ours (exterior only) DROID's
second exterior camera, uncropped, which is on the robot's left in 48 of the 110 windows of the cloth set. On the real
robot, both receive the exterior camera on the robot's left. In the simulators, the baselines receive the exterior
camera on the robot's left, REALM's second and RoboLab's first, and \ours (exterior only) the first exterior camera,
which is on the robot's right in REALM. \ours (three views) receives both exterior cameras and the
wrist camera. Both receive
seven frames and, through the action input, the absolute end-effector pose that a candidate reaches
(\cref{sec:supp:impl}). The systems thus differ in backbone size, views, context length, resolution and action input.
Every planner uses the CEM settings of JEPA-WMs, including V-JEPA~2-AC, whose own published recipe differs. The
released checkpoints may have seen our held-out episodes in training, since the held-out split is ours. \ours did not
see them.

\paragraph{One context frame.} The baselines receive one frame, and \ours receives seven. To test how much the planning of \ours depends on the six older frames, we fill every context slot with the current frame, that is, its images, its pose and its gripper state, and otherwise repeat the runs of \cref{tab:plan} with the same windows, seeds and views. The first plan of every closed-loop test has such a context, since no older frames exist yet. With one context frame, the error rises by 0.2 to 0.7\,cm on the cloth set and by 0.9 to 3.3\,cm over the subtasks, where the differences lie within about one and a half standard errors (\cref{tab:supp:oneframe}). Nevertheless, every model remains well ahead of the best baseline of \cref{tab:plan}, JEPA-WM, which errs by 4.3\,cm on the cloth set and 26.7\,cm over the subtasks. For example, \ours (exterior only) with one context frame plans to 3.3\,cm and 14.4\,cm. The lead of \ours therefore does not depend on its longer context.

\paragraph{No text instruction.} \ours is trained with DROID's language instruction, which the baselines do not use. Planning the cloth set of \cref{tab:plan} again with an empty instruction, with the same windows, seeds and three views, gives an error of 1.52\,cm against 1.50\,cm with the instruction (paired difference $+0.02$\,cm, standard error 0.10\,cm over episodes). Planning to a goal image therefore does not rely on the instruction.

\paragraph{No absolute pose.} The baselines receive relative end-effector actions, whereas \ours receives the absolute end-effector pose of every frame and thus the position of the arm. To test how much planning relies on this, we retrain \ours with every pose given relative to the current frame, that is, the change in position in the robot's base frame and in Euler angles, with the gripper state unchanged, so that the model never receives the position of the arm. Like \ours, it continues the same 80k-step Ctrl-World model with the same schedule, seed and batch size. Its training loss ends 1.5 to 3.3\,\% above that of \ours over the last 20k steps. Planning the cloth set of \cref{tab:plan} with the same windows, seeds and three views, it errs by 1.89\,cm at the end of training (118k steps), against 1.50\,cm for \ours (paired difference $+0.39$\,cm, standard error 0.17\,cm over episodes). The absolute pose thus lowers the error by 0.4\,cm, whereas the best baseline of \cref{tab:plan}, JEPA-WM, errs by 4.3\,cm.

\begin{table}[t]
  \centering
  \footnotesize
  \setlength{\tabcolsep}{2.0pt}
  \begin{tabular}{@{}lcccc@{}}
    \toprule
    & 7 frames & 1 frame & change & worse \\
    \midrule
    \multicolumn{5}{@{}l}{\textit{cloth set (110 windows)}} \\
    \ours (three views) & 1.50\,{\scriptsize$\pm$0.27} & 1.73\,{\scriptsize$\pm$0.25} & $+0.23$ (0.11) & 71 \\
    \ours (exterior only) & 2.58\,{\scriptsize$\pm$0.38} & 3.28\,{\scriptsize$\pm$0.49} & $+0.69$ (0.25) & 68 \\
    predictor only & 2.26\,{\scriptsize$\pm$0.40} & 2.53\,{\scriptsize$\pm$0.38} & $+0.27$ (0.16) & 69 \\
    \midrule
    \multicolumn{5}{@{}l}{\textit{subtasks (27)}} \\
    \ours (three views) & 12.25\,{\scriptsize$\pm$4.10} & 13.16\,{\scriptsize$\pm$4.31} & $+0.90$ (1.25) & 12 \\
    \ours (exterior only) & 11.08\,{\scriptsize$\pm$2.22} & 14.38\,{\scriptsize$\pm$3.46} & $+3.30$ (2.26) & 14 \\
    predictor only & 11.48\,{\scriptsize$\pm$3.70} & 12.75\,{\scriptsize$\pm$3.10} & $+1.27$ (2.09) & 18 \\
    \bottomrule
  \end{tabular}
  \caption{\textbf{With one context frame, our models plan slightly worse and remain far ahead of the best baseline.} Action error $E$ (cm, $\pm$ standard error over episodes) with the seven context frames of \cref{tab:plan} and with every context slot filled by the current frame (images, pose and gripper state), on the same windows with the same seeds and views. Change: one frame minus seven frames, paired by window (standard error over episodes in brackets). Worse: windows on which one frame gives the larger error. Predictor only: three views, no copy gate (\cref{tab:abl_readout}). The best baseline of \cref{tab:plan}, JEPA-WM, errs by 4.3\,cm on the cloth set and 26.7\,cm over the subtasks.}
  \label{tab:supp:oneframe}
\end{table}

\paragraph{Camera side.} The DROID checkpoints of DINO-WM, JEPA-WM and V-JEPA~2-AC (the version retrained on DROID by the JEPA-WMs authors, and the released one) were trained on one exterior camera per episode, the one that DROID's metadata lists as the left camera, which is on the robot's left in every DROID episode. In \cref{tab:plan}, each baseline sees this camera. \ours (exterior only) sees DROID's second exterior camera (the one with the larger serial number), which is on the robot's left in 48 of the 110 windows of the cloth set and in 11 of the 27 subtasks, and on its right in the other 62 and 16. As an additional result, \cref{tab:supp:camera} also gives the baselines with the second camera, so that in those 62 windows they see the side of the robot they were not trained on. There, the second camera costs DINO-WM, JEPA-WM and the retrained V-JEPA~2-AC 6.3 to 7.9\,cm (paired, 95\,\% intervals clustered by episode exclude zero for all three), and they do no better than the no-motion baseline. With the camera they were trained on, they reach 3.7 to 5.8\,cm on these windows. This is 2.0 to 4.1\,cm behind \ours (three views), with intervals that exclude zero, and 1.0 to 3.1\,cm behind \ours (exterior only), which sees the right-side camera there; for JEPA-WM this last difference (1.0\,cm) is within its interval. On the other 48 windows, DROID's second exterior camera is the left one, so every planner sees the same camera: there the baselines err by 5.1 to 6.9\,cm (the released V-JEPA~2-AC by 15.1\,cm) and \ours (exterior only) by 2.4\,cm. Over all 110 windows, \ours (exterior only) errs by 1.7\,cm less than JEPA-WM on its training camera (paired standard error 0.5), by 3.3\,cm less than the retrained V-JEPA~2-AC (0.7) and by 3.5\,cm less than DINO-WM (0.7). With the second camera on every window, the baselines err by 8.7 to 10.2\,cm. On the 62 windows, the released V-JEPA~2-AC gains 4.1\,cm from its training camera and stays at 14.9\,cm. On the subtasks, JEPA-WM and the retrained V-JEPA~2-AC gain about 17\,cm from their training camera, while DINO-WM and the released V-JEPA~2-AC do not gain measurably, and all four stay above \ours in the mean. \ours (exterior only) trains on one of the two exterior cameras per sample, chosen at random, and errs by 2.4\,cm where its camera is on the robot's left and 2.8\,cm where it is on the right. A planner that works from one side only depends on a choice that the dataset does not fix, since camera placement in DROID varies between labs. In closed loop the baselines see the camera on the robot's left, their training side, in every setting; \ours (exterior only) sees the camera on the robot's right in REALM and the one on its left in RoboLab and on the real robot (\cref{sec:supp:plan,sec:supp:real}).

\begin{table*}[t]
  \centering
  \footnotesize
  \setlength{\tabcolsep}{2.2pt}
  \begin{tabular}{@{}lccccccc@{}}
    \toprule
    & 48 windows & \multicolumn{2}{c}{62 windows} & \multicolumn{2}{c}{all 110 windows} & \multicolumn{2}{c}{27 subtasks} \\
    \cmidrule(lr){2-2}\cmidrule(lr){3-4}\cmidrule(lr){5-6}\cmidrule(lr){7-8}
    planner & second (left) & second (right) & trained & trained & second & trained & second \\
    \midrule
    DINO-WM & 6.9\,{\scriptsize$\pm$1.6} & 12.7\,{\scriptsize$\pm$1.5} & 5.4\,{\scriptsize$\pm$0.6} & 6.1\,{\scriptsize$\pm$0.8} & 10.2\,{\scriptsize$\pm$1.2} & 40.0\,{\scriptsize$\pm$6.1} & 43.5\,{\scriptsize$\pm$6.4} \\
    V-JEPA 2-AC, retrained & 6.0\,{\scriptsize$\pm$1.1} & 12.1\,{\scriptsize$\pm$1.5} & 5.8\,{\scriptsize$\pm$1.0} & 5.9\,{\scriptsize$\pm$0.7} & 9.4\,{\scriptsize$\pm$1.0} & 29.2\,{\scriptsize$\pm$5.9} & 46.1\,{\scriptsize$\pm$8.0} \\
    V-JEPA 2-AC, released & 15.1\,{\scriptsize$\pm$1.5} & 19.1\,{\scriptsize$\pm$1.6} & 14.9\,{\scriptsize$\pm$1.2} & 15.0\,{\scriptsize$\pm$0.9} & 17.3\,{\scriptsize$\pm$1.1} & 59.3\,{\scriptsize$\pm$8.8} & 60.7\,{\scriptsize$\pm$8.5} \\
    JEPA-WM & 5.1\,{\scriptsize$\pm$1.3} & 11.6\,{\scriptsize$\pm$1.4} & 3.7\,{\scriptsize$\pm$0.5} & 4.3\,{\scriptsize$\pm$0.6} & 8.7\,{\scriptsize$\pm$1.1} & 26.7\,{\scriptsize$\pm$5.4} & 44.3\,{\scriptsize$\pm$7.8} \\
    \midrule
    no-motion baseline & 11.6\,{\scriptsize$\pm$1.2} & 11.4\,{\scriptsize$\pm$1.5} & -- & -- & 11.5\,{\scriptsize$\pm$1.0} & -- & 29.2\,{\scriptsize$\pm$3.9} \\
    \ours (exterior only) & 2.4\,{\scriptsize$\pm$0.4} & 2.8\,{\scriptsize$\pm$0.6} & -- & -- & 2.6\,{\scriptsize$\pm$0.4} & -- & 11.1\,{\scriptsize$\pm$2.2} \\
    \ours (three views) & \textbf{1.2}\,{\scriptsize$\pm$0.2} & \textbf{1.7}\,{\scriptsize$\pm$0.5} & -- & -- & \textbf{1.5}\,{\scriptsize$\pm$0.3} & -- & 12.3\,{\scriptsize$\pm$4.1} \\
    \bottomrule
  \end{tabular}
  \caption{\textbf{Trained on the camera on the robot's left, the baselines lose most of their accuracy when given a
  camera on its right.} Action error $E$ (cm, $\pm$ standard error clustered by episode). Left, second: DROID's second
  exterior camera, which is on the robot's left in 48 windows of the cloth set (0.8\,s) and on its right in
  62. Trained: each baseline with the camera it was trained on (the left one), as in \cref{tab:plan}. The rows of \ours
  and of the no-motion baseline have no training side and give the second camera (all cameras for three views);
  \cref{tab:plan} compares them with the baselines' ``trained'' columns.}
  \label{tab:supp:camera}
\end{table*}

\paragraph{Gripper changes at 0.8\,s.} Of the 18 recorded gripper changes in the cloth set, \ours (three
views) reproduces 17 and \ours (exterior only) 6, against 7 for DINO-WM, 6 for JEPA-WM, 5 and 6 for the retrained and
the released V-JEPA~2-AC, and none for the no-motion baseline. The wrist camera thus matters mainly for the gripper.

\paragraph{The cloth set.} The set holds 55 held-out DROID episodes, curated from DROID's instructions and
RoboInter's segments: wiping a surface (19 episodes), folding or unfolding cloth (18) and moving a cloth (18), with two
windows each and frames at the native $1280\times720$ resolution. The episodes are successful episodes of our held-out
split (one episode in a hundred, by a hash of the episode's identifier), found by keyword in the instructions and
curated by hand before any planner was run: of 74 matches we dropped those in which the cloth is not the manipulated
object and mixed multi-step episodes. Each window starts at a uniformly random frame (fixed seed), inside the span
that RoboInter marks for the cloth where it exists (27 episodes), with the goal three action steps later. The split holds out episodes, not labs: every evaluation
episode has training episodes from the same lab and day. The standard errors of \cref{tab:plan,tab:supp:paired} are
clustered by episode. \Cref{tab:supp:plan_cat} gives the action error per
category. Paired on the same windows, the errors of the baselines, each on its training camera, are 2.8 to 4.6\,cm
larger than that of \ours (three views), and 13.5\,cm for the released V-JEPA~2-AC, with standard errors of 0.6 to
0.9\,cm when clustered by episode (\cref{tab:supp:paired}); \ours leads in every category.

\paragraph{The other-tasks set.} To test whether the results depend on the cloth tasks, we draw a second set from the successful episodes of our held-out split, excluding every episode of the cloth set and of the subtasks and every instruction that matches the cloth set's keywords (438 candidates): 55 episodes, drawn uniformly with a fixed seed. Each contributes two windows that start at uniformly random frames, with the goal three action steps later. By first verb, 39 episodes pick and place, 4 open or close, 3 push, pull or turn, 2 pour, and 7 do other tasks; they come from eleven labs. For the 9 episodes without a language instruction, the keywords were matched against DROID's task description, which is also the text \ours receives. Each baseline sees the exterior camera it was trained on (DROID's left camera), and \ours (exterior only) sees DROID's second exterior camera, as on the cloth set. \Cref{tab:supp:other} gives the results. \ours (exterior only) errs by 1.9\,cm less than JEPA-WM, the best baseline (standard error 0.8), and \ours (three views) by 3.2\,cm less (0.8); both intervals exclude zero. The no-motion error is 12.7\,cm, against 11.5\,cm on the cloth set, so the arm moves about as far.

\begin{table}[t]
  \centering
  \footnotesize
  \setlength{\tabcolsep}{1.6pt}
  \begin{tabular}{@{}lccc@{}}
    \toprule
    & & \multicolumn{2}{c}{diff.\ to \ours} \\
    \cmidrule(lr){3-4}
    planner & $E$ (cm) & mean & s.e. \\
    \midrule
    no-motion baseline & 11.52\,{\scriptsize$\pm$0.96} & $+10.02$ & 0.82 \\
    DINO-WM & 6.06\,{\scriptsize$\pm$0.77} & $+4.56$ & 0.76 \\
    V-JEPA 2-AC, retrained & 5.90\,{\scriptsize$\pm$0.73} & $+4.39$ & 0.70 \\
    V-JEPA 2-AC, released & 15.00\,{\scriptsize$\pm$0.94} & $+13.50$ & 0.87 \\
    JEPA-WM & 4.31\,{\scriptsize$\pm$0.62} & $+2.81$ & 0.62 \\
    \ours (exterior only) & 2.58\,{\scriptsize$\pm$0.38} & $+1.08$ & 0.19 \\
    Base, one-step latents (sq.\ error) & 2.16\,{\scriptsize$\pm$0.62} & $+0.66$ & 0.59 \\
    Base, one-step latents (cosine) & 1.70\,{\scriptsize$\pm$0.32} & $+0.20$ & 0.28 \\
    Base + DINO head & 1.48\,{\scriptsize$\pm$0.22} & $-0.02$ & 0.08 \\
    predictor only (no gate) & 2.26\,{\scriptsize$\pm$0.40} & $+0.76$ & 0.19 \\
    \ours (no gate) & 1.52\,{\scriptsize$\pm$0.23} & $+0.02$ & 0.10 \\
    \ours, on latents & 1.34\,{\scriptsize$\pm$0.21} & $-0.17$ & 0.07 \\
    \ours (three views) & 1.50\,{\scriptsize$\pm$0.27} & -- & -- \\
    \bottomrule
  \end{tabular}
  \caption{\textbf{At 0.8\,s, the baselines are 2.8 to 4.6\,cm behind \ours, while the networks built from our backbone
  are within about 1\,cm of each other.} Action error $E$ on the 110 windows of the cloth set, with standard
  errors clustered over the 55 episodes (two windows each), and the paired difference of each planner to \ours (three
  views, copy gate) on the same windows. Each baseline sees the exterior camera it was trained on, as in
  \cref{tab:plan}. The one-step latents of Base are not separated from \ours ($+0.66$\,cm, s.e.\
  0.59). Clustering by episode raises the standard errors of the baselines' paired differences from 0.56--0.80\,cm
  (by window) to 0.62--0.87\,cm.}
  \label{tab:supp:paired}
\end{table}

\begin{table}[h]
  \centering
  \small
  \setlength{\tabcolsep}{3pt}
  \begin{tabular}{@{}lccc@{}}
    \toprule
    $E$ (cm)$\downarrow$ & wipe & fold & move cloth \\
    \midrule
    no-motion baseline & 10.9 & 9.6 & 14.1 \\
    DINO-WM & 5.4 & 5.2 & 7.6 \\
    V-JEPA 2-AC, retrained & 3.3 & 6.5 & 8.1 \\
    V-JEPA 2-AC, released & 13.4 & 13.6 & 18.2 \\
    JEPA-WM & 3.3 & 3.4 & 6.3 \\
    \ours (exterior only) & 2.0 & 2.1 & 3.7 \\
    \ours (three views) & \textbf{1.1} & \textbf{1.3} & \textbf{2.0} \\
    \bottomrule
  \end{tabular}
  \caption{\textbf{\ours has the lowest action error in every task category.} Action error $E$ per category of the
  cloth set (38, 36 and 36 windows). Each baseline sees the exterior camera it was trained on.}
  \label{tab:supp:plan_cat}
\end{table}

\begin{table*}[t]
  \centering
  \footnotesize
  \setlength{\tabcolsep}{4pt}
  \begin{tabular}{@{}lccc@{}}
    \toprule
    & & \multicolumn{2}{c}{paired difference to \ours} \\
    \cmidrule(lr){3-4}
    planner & $E$ (cm) & exterior only & three views \\
    \midrule
    no-motion baseline & 12.68\,{\scriptsize$\pm$1.03} & $+8.95$ & $+10.22$ \\
    \midrule
    DINO-WM & 6.84\,{\scriptsize$\pm$0.64} & $+3.11$ {\scriptsize[1.81, 4.47]} & $+4.38$ {\scriptsize[3.14, 5.74]} \\
    V-JEPA 2-AC, retrained & 7.71\,{\scriptsize$\pm$0.97} & $+3.98$ {\scriptsize[2.28, 5.88]} & $+5.25$ {\scriptsize[3.53, 7.19]} \\
    V-JEPA 2-AC, released & 15.29\,{\scriptsize$\pm$1.21} & $+11.57$ & $+12.84$ \\
    JEPA-WM & 5.65\,{\scriptsize$\pm$0.84} & $+1.92$ {\scriptsize[0.44, 3.59]} & $+3.19$ {\scriptsize[1.70, 4.91]} \\
    \midrule
    \ours (exterior only) & 3.73\,{\scriptsize$\pm$0.52} & -- & $+1.27$ {\scriptsize[0.55, 2.05]} \\
    \ours (three views) & \textbf{2.45}\,{\scriptsize$\pm$0.41} & -- & -- \\
    \bottomrule
  \end{tabular}
  \caption{\textbf{On other DROID tasks, \ours keeps its lead over the baselines.} Action error $E$ on the 110 windows
  of the other-tasks set ($\pm$ standard error clustered over the 55 episodes) and paired differences to \ours with the
  same views, with 95\,\% intervals clustered by episode. Each baseline sees the exterior camera it was trained on.}
  \label{tab:supp:other}
\end{table*}

\paragraph{JEPA-WMs' own lab set.} The authors' lab set has 64 windows from 14 recordings on the DROID robot, recorded at 30\,Hz, their loader's
frame rate for this set, and the arm moves 0.55 times as far per frame as in 15\,Hz DROID. Their 8-frame action steps
therefore last 0.27\,s, a 3-step plan covers one 0.8\,s chunk of our model, and our context frames are 24 raw frames
apart. \Cref{tab:supp:lab} gives the results at this rate, with our models given the recorded context frames as
history. Our exterior-only model leads on pick and folding (1.8 and 8.5\,cm against 2.8 to 3.1 and 9.3 to
11.2\,cm); on push, JEPA-WM is better (2.2 against 2.6\,cm). On the 18 windows with a wrist camera (5 recordings), our
three-view model is level with the baselines (3.4\,cm against 2.7 to 3.9\,cm; paired difference to DINO-WM 0.7\,cm,
standard error 0.7). It reproduces all 5 recorded gripper changes with no false trigger, where DINO-WM reproduces 4 with 3
false triggers and the other baselines at most 1. The wrist camera of this set differs from DROID's: the gripper's
fingers fill the sides and the bottom of a close-up view, and our crop of the $4{:}3$ frames to the $16{:}9$ format of
training removes part of them. On these episodes, which come from five recordings, the wrist camera therefore does not
improve the arm's motion (2.4\,cm for the exterior-only model), but it still gives the gripper changes.

\begin{table}[h]
  \centering
  \small
  \setlength{\tabcolsep}{3pt}
  \begin{tabular}{@{}lccc@{}}
    \toprule
    & \multicolumn{2}{c}{all 64 windows} & 18 with wrist \\
    \cmidrule(lr){2-3}\cmidrule(lr){4-4}
    & $E$ (cm)$\downarrow$ & \makecell{paired\\difference} & $E$ (cm)$\downarrow$ \\
    \midrule
    no-motion baseline & 9.8 & -- & -- \\
    DINO-WM & 4.2 & $+1.3$ (0.3) & 2.7 \\
    V-JEPA 2-AC, retrained & 4.4 & $+1.5$ (0.4) & 3.1 \\
    V-JEPA 2-AC, released & 12.5 & -- & -- \\
    JEPA-WM & 3.6 & $+0.8$ (0.2) & 3.9 \\
    \ours (exterior only) & \textbf{2.9} & -- & \textbf{2.4} \\
    \ours (three views) & -- & -- & 3.4 \\
    \bottomrule
  \end{tabular}
  \caption{\textbf{On JEPA-WMs' own lab set, our exterior-only model is ahead of every baseline, and our three-view
  model is level with them on the windows with a wrist camera.} Action error $E$ at the set's 30\,Hz rate. Paired
  difference: the baseline minus \ours (exterior only), with the standard error in brackets. Without the copy gate:
  3.0 and 3.2\,cm (exterior only), 3.5\,cm (three views). \Cref{tab:plan} gives no three-view result on this set because only 18 of its 64 windows have a wrist camera.}
  \label{tab:supp:lab}
\end{table}

\paragraph{The released V-JEPA 2-AC weights.} Under this protocol, the planned net motion of the released model points
away from the recorded motion (direction cosine 0.25, against 0.53 for the other baselines and 0.99 for ours), is
1.4 times too long and carries 1.65 times the recorded rotation. No permutation of the axes or change of sign repairs it.
It fails in the same way on the authors' lab set (12.5\,cm against 9.8\,cm for the no-motion baseline), so the cause is
not our data conversion. Unlike the retrained model, it also takes the robot state as input. JEPA-WMs compare against
their retrained model, and so do we.

\paragraph{Multi-step subtasks.} The 27 subtasks are a seeded draw from RoboInter's segments on our held-out episodes:
segments that RoboInter rates as primary, of the skills pick, place, transfer and push,
1.6 to 4.8\,s long, eight per skill (push has only three eligible segments). A subtask starts at the segment's start,
and its goal is the frame at its end, rounded up to whole chunks. Under JEPA-WMs' protocol for every planner (\cref{tab:plan}), the configurations fix the
horizon, so each baseline runs once per horizon group. With 3 to 7 subtasks per horizon, the means are dominated by a
few long subtasks, so we also report medians.
The median errors of the baselines rise from 5 to 21\,cm at 6 steps to 23 to 60\,cm at 18 steps. With the VGGT-L4 target encoder, the
three-view model reaches the lowest error (5.2\,cm mean, 3.5\,cm median, no subtask above 23\,cm). The exterior-only
models reach 11.1\,cm with the copy gate, and 13.6 and 14.8\,cm without it (DINOv2 and DINOv3 targets), and
reproduce 9, 7 and 9 of the 19 gripper changes, against 18 for
every three-view model. Paired on the 27 subtasks, \ours (three views) is 14 to 28\,cm better than DINO-WM, JEPA-WM and the
retrained V-JEPA~2-AC, with standard errors of 6 to 7\,cm, and better on 19 to 24 of the subtasks (47\,cm and 26 subtasks
against the released V-JEPA~2-AC). The median errors are 5.1\,cm for \ours (three views), 3.4\,cm for it without the
copy gate and 3.2 to 3.5\,cm for the other three-view models (DINOv3 and VGGT-L4 targets, predictor only), all without
the copy gate, against 15 to 39\,cm for the baselines. DINO-WM, JEPA-WM and the retrained V-JEPA~2-AC reproduce 4 to 6 of the 19 gripper changes, and the released
V-JEPA~2-AC reproduces 7.

\paragraph{Re-ranking by generated video.}
\label{sec:supp:rerank}
To use the two outputs of the network together, we let the generated video judge the planner's candidates on the 110
windows of the cloth set. CEM plans with the DINO forecast exactly as before. The eight candidates of its
last iteration with the lowest forecast cost are then each generated as video by the same weights, with the sampler of
\cref{tab:gen} (50 steps, damped band feedback, the same context and actions). Each is scored by the cost of
\cref{eq:cost} on the DINO features of its generated last frame, and the candidate with the lowest generated cost is
the re-ranked pick. \Cref{tab:supp:rerank} compares it with CEM's own output, paired per window, with standard errors
clustered by episode. The re-ranked pick is level with CEM's output ($-0.014$\,cm, standard error 0.034), although
re-ranking changes the pick in 85\,\% of the windows. Choosing by the generated video therefore gives plans as good
as the forecast's: the one-call forecast judges candidates as well as 50-step generation, at about one hundredth of
the network calls per candidate. The headroom is small but real: an oracle that picks the candidate with the lowest
true error among the eight gains 0.27\,cm (standard error 0.035). Neither cost finds it. Within a window, the Spearman
correlation between cost and true error over the eight candidates is 0.11 for the forecast cost and 0.12 for the
generated cost, and the eight candidates differ by only 0.6\,cm in the median. Re-ranking adds 50\,s to the 213\,s of
a plan.

\paragraph{The forecast and the generated video agree.} On the 256 windows of \cref{tab:forecast}, the DINO forecast is as close to the DINO features of the frames that the same weights generate under the same actions as it is to the real future at the first chunk (0.879 against 0.877 on the exterior cameras, 0.750 against 0.747 on the wrist camera). After five chunks it is closer to the generated frames (0.885 and 0.751) than either is to the real future (the forecast 0.845 and 0.669, the generated frames 0.827 and 0.568), so the two outputs drift together. For the plans that CEM chose on the cloth set, the forecast's cost and the cost of the video generated under the same plan agree across the 110 windows (Spearman correlation 0.83, 95\,\% interval 0.73 to 0.89 over episodes), and the generated cost is higher by 0.02 on average. Within a window the two costs rank the nine plans (the eight candidates and CEM's output) differently (Spearman correlation 0.07), as these plans are nearly equivalent.

\paragraph{The forecast does not depend on the sampler noise.} The forecast is read in the first call, from the context, the actions and pure noise. For 24 windows with contact, each sampled with eight noise draws, the forecasts of one window lie 0.010 to 0.035 apart (mean pairwise distance of unit DINO features, from static exterior cells to the wrist camera), against 0.34 to 0.65 for the generated samples. A forecast's deviation from draw to draw is 3 to 6\,\% of the size of the sample's and uncorrelated with it; without the copy gate, it is 6 to 8\,\%. The forecast is therefore one prediction per action sequence, so a plan's cost needs one call and no average over samples, while the video commits to one of several possible futures.

\begin{table}[t]
  \centering
  \footnotesize
  \setlength{\tabcolsep}{2.4pt}
  \begin{tabular}{@{}lcc@{}}
    \toprule
    pick & $E$ (cm) & diff.\ to CEM's output \\
    \midrule
    CEM's output (forecast) & 1.50\,{\scriptsize$\pm$0.27} & -- \\
    best of 8 by forecast cost & 1.50\,{\scriptsize$\pm$0.27} & $-0.01$\,{\scriptsize$\pm$0.03} \\
    best of 8 by generated cost (re-ranked) & 1.49\,{\scriptsize$\pm$0.27} & $-0.01$\,{\scriptsize$\pm$0.03} \\
    random of 8 & 1.57\,{\scriptsize$\pm$0.27} & -- \\
    oracle of 8 (lowest true $E$) & 1.23\,{\scriptsize$\pm$0.25} & $-0.27$\,{\scriptsize$\pm$0.04} \\
    \bottomrule
  \end{tabular}
  \caption{\textbf{Choosing among the planner's best candidates by their generated video gives plans as good as
  choosing by the one-call forecast.} Action error $E$ on the 110 windows of the cloth set for \ours
  (three views), and the paired difference to CEM's own output ($\pm$ standard error clustered over the 55 episodes).
  The eight candidates are those of CEM's last iteration with the lowest forecast cost. CEM's output is the mean of
  its elites and is reproduced exactly from the stored run.}
  \label{tab:supp:rerank}
\end{table}

\begin{table}[t]
  \centering
  \footnotesize
  \setlength{\tabcolsep}{0.9pt}
  \begin{tabular}{@{}llcccccc@{}}
    \toprule
    & & DROID & \multicolumn{2}{c}{subtasks} & \multicolumn{3}{c}{REALM} \\
    \cmidrule(lr){4-5}\cmidrule(lr){6-8}
    network & rollout & 0.8\,s & mean & median & reach & carry & closest \\
    \midrule
    Base, one-step latents & latents & 2.2 & 20.8 & 7.7 & 2/10 & 3/9 & 7.6 \\
    Base + DINO head & DINO & 1.5 & 74.2 & 76.8 & -- & -- & -- \\
    Base + DINO head & latents & 1.5 & \textbf{9.6} & 3.8 & 5/20$^{*}$ & 15/18$^{*}$ & 6.3$^{*}$ \\
    \midrule
    predictor only$^{\circ}$ & DINO & 2.3 & 11.5 & 3.5 & \textbf{9/10} & \textbf{9/9} & \textbf{3.9} \\
    \midrule
    {\ours}$^{\circ}$ & DINO & 1.5 & 11.3 & \textbf{3.4} & \textbf{9/10} & \textbf{9/9} & 4.0 \\
    \ours & DINO & 1.5 & 12.3 & 5.1 & \textbf{19/20}$^{*}$ & \textbf{18/18}$^{*}$ & 4.3$^{*}$ \\
    \ours & latents & \textbf{1.3} & 11.4 & 3.6 & 8/10 & \textbf{9/9} & 4.5 \\
    \bottomrule
  \end{tabular}
  \caption{\textbf{The controls of \cref{tab:abl_readout} with both rollout modes, the model without the copy gate
  and the medians over the subtasks.} Networks trained for video (Base), for the forecast (predictor only) or for both
  (\ours), all with three views. Rollout: from the DINO history (DINO), or from the one-step latents without DINO
  history and copy gate (latents). $E$ in cm. REALM: successful tests and median closest approach in reach tests (cm);
  $^{*}$episodes 0 to 9 of both scenes (20 reach and 18 carry tests; exact sign test on reach, \ours against Base +
  DINO head, $p<0.001$), other rows episodes 0 to 4. $^{\circ}$No gate. --: not run.}
  \label{tab:supp:readout_full}
\end{table}

\paragraph{All rows of \cref{tab:abl_readout}.} \Cref{tab:supp:readout_full} gives the networks of \cref{tab:abl_readout} with both ways of continuing past the first chunk: a DINO-space rollout (\cref{eq:latent_rollout}), or a rollout on latents, in which the one-step latents of a chunk are the pixel context of the next, without DINO history and copy gate. Base + DINO head cannot roll out in DINO space, because the frozen Base has no DINO input (74.2\,cm over subtasks), so \cref{tab:abl_readout} gives it rolled out on latents; at 0.8\,s it gives the same plan in both modes. The row ``Base, one-step latents'' uses a squared-error cost on the one-step latents. With the cosine cost instead of the squared error, the one-step latents of Base plan to 1.7\,cm at 0.8\,s and 32.5\,cm on the subtasks; they are not separated from \ours on the cloth set (\cref{tab:supp:paired}). On the subtasks, Base + DINO head rolled out on latents is 2.6\,cm better than \ours with DINO-space rollouts (paired, s.e.\ 1.2). \Cref{tab:abl_readout} evaluates the one-step latents of Base on the carry tests only; we also ran the reach tests. In REALM, they reach the goal pose in 2 of 10 tests, carry in 3 of 9 and grasp in 3 of 9, and their median closest approach in the reach tests is 7.6\,cm, against 4.3\,cm for \ours. In RoboLab, the one-step latents of Base reach the goal pose in 4 of 10 tests and carry in 6 of 10, and the predictor-only model reaches in 7 and carries in 9 (\cref{tab:supp:robolab}). Over both simulators, on episodes 0 to 4, the two networks trained for video alone, Base with its one-step latents and Base + DINO head, each reach the goal pose in 6 of 20 tests, and the two trained on the forecast, the predictor-only model and \ours, each in 16 of 20 (Fisher's exact test, $p=0.004$ for each pair). The predictor-only model has no copy gate, and \ours without the gate reaches and carries as often as \ours with it on the same tests (9 of 10 and 9 of 9). The DINO history is what the copy gate copies from, which raises the exterior forecast by 0.038 and the exterior video by 0.17\,dB over chunks 5 to 9 (\cref{tab:abl_gate}), and it lets a rollout run without pixels: adding the one-step latents as pixel context to a DINO-space rollout makes its later forecasts worse (\cref{fig:sigma}b). \ours rolled out on latents is discussed in \cref{sec:supp:failures}.

\paragraph{Where the lead over the baselines comes from.} \ours differs from the published \fwms in its backbone, its inputs and its training, and the tests of this section remove several of these differences one at a time. With one context frame instead of seven, \ours (exterior only) still plans to 3.3\,cm, against 4.3\,cm for JEPA-WM (\cref{tab:supp:oneframe}). With every baseline on the camera it was trained on, \ours (exterior only) errs by 1.7\,cm less than JEPA-WM over the 110 windows of the cloth set (paired standard error 0.5). With four to 23 times the rollouts, the baselines improve by at most 0.85\,cm (\cref{tab:supp:budget_base}), and at the baselines' planning time \ours reaches and carries in REALM as often as with its full search (\cref{tab:supp:closed_time}). The predictor-only model, which has the backbone and inputs of \ours but no generative loss, reaches and carries as often as \ours and is level with it over subtasks, so the lead does not come from training for video as well. On the same backbone and inputs, the one-step latents of Base plan as well as \ours one chunk ahead (1.7 against 1.5\,cm with the cosine cost), but over subtasks they err by 20.8\,cm with the squared-error cost and 32.5\,cm with the cosine cost, against 9.6 to 12.3\,cm for the networks with a DINO head (\cref{tab:supp:readout_full}), and in closed loop the two networks trained on the forecast reach the goal pose in 16 of 20 tests, against 6 of 20 for the two trained for video alone. The DINO head thus carries a plan beyond one chunk, and training the network on the forecast makes it precise in closed loop.

\paragraph{Closed loop.} The closed-loop tests use REALM~\cite{realm} (put the green block into the bowl; put the banana into the box) and RoboLab~\cite{robolab} (put the banana into the bowl; the Rubik's cube and the banana), both with the DROID Franka and pose-randomized scenes. Scripted demonstrations divide each episode into stages. A test starts at one stage and is given the images of the next stage as the goal: reach (the pre-grasp pose), carry (the grasped object held over its target), grasp on the table (the gripper closed on the object before lifting) and place (the object released into the target). Every planner receives its camera views and at most 20 plans. The baselines receive the exterior camera on the side they were trained on, the robot's left: REALM's second exterior camera (below) and RoboLab's first, its over-the-shoulder left camera, 0.57\,m to the left of the robot's base. \ours (exterior only) receives the first exterior camera of each simulator, which in REALM is on the robot's right. Every planner uses the CEM of the offline protocol ($M=300$, $R=15$, 10 elites, three action steps of 0.53\,s, the first executed). The candidates of \ours span two chunks, so its plans take longer than those of the baselines. On one H200 GPU, a plan takes about 420\,s for three views and 140\,s for one, against 8 to 97\,s for the baselines; on one L40S GPU, it takes about 1{,}120 and 365\,s, against 15 to 191\,s. \Cref{tab:supp:closed_time} repeats the REALM tests of \ours at the planning time of the baselines. Success is checked after every plan. Reach succeeds when the flange is within 5\,cm of its position at the demonstration's next stage. This is a criterion on the arm's pose, not on the object. Carry succeeds when the object is within 5\,cm, horizontally, of its position at the demonstration's next stage and is held at least 3\,cm above its resting height. Grasp is the simulator's own grasp flag in REALM; in RoboLab the gripper must be closed on the object within 3\,cm of its in-hand position. No test covers a whole task from the initial state. The cap of 20 plans limits planners that move little per plan. The gripper command keeps its state and changes only when an executed step moves it by at least 0.25 in that direction, as a held object leaves the gripper's reading part-closed. This rule is part of the test loop and is the same for every planner. In REALM, a camera read returns the image of two render calls earlier, so every control step is rendered, and the step whose frame is kept renders five times before the read; the goal images are re-rendered from the stored demonstration states in the same way. Place is solved by opening the gripper at once (9 of 9 in REALM and 9 of 10 in RoboLab), so it is not reported in \cref{tab:closed,tab:supp:robolab}. \Cref{tab:supp:robolab} gives the RoboLab results. Fisher's exact test of \ours (three views) against the best baseline gives $p<0.001$ for reach and $p=0.009$ for carry in REALM, and $p=0.18$ and $0.63$ on the first five episodes of each RoboLab task; over both simulators it gives $p<0.001$ and $p=0.013$ (\cref{tab:closed}). Over ten episodes of each RoboLab task (\cref{tab:supp:robolab}), it gives $p=0.056$ for reach (14 against 7 of 20) and $p=0.014$ for carry (18 against 10 of 20). For \ours (exterior only) it gives $p<0.001$ and $p=0.35$ in REALM, $p<0.001$ and $p=0.18$ over both simulators, and $p<0.001$ and $p=0.041$ over RoboLab's 20 tests. The tests are not corrected for their number.

\paragraph{Twenty tests per simulator.} \Cref{tab:supp:closed20} repeats the simulator columns of \cref{tab:closed} on episodes 0 to 9 of every scene and task, twice the tests, with the same planners, cameras and protocol. No baseline reaches the goal in more than 1 of 20 REALM tests or 7 of 20 RoboLab tests, while \ours (three views) reaches in 19 and 14 and \ours (exterior only) in 17 and 18. Over both simulators, \ours (three views) reaches in 33 of 40 tests and carries in 36 of 38, against at most 8 and 17 for a baseline (Fisher's exact test, $p<0.001$ for both), and \ours (exterior only) reaches in 35 and carries in 27 ($p<0.001$ and $p=0.036$). Two columns do not separate \ours from the best baseline: the REALM carry of \ours (exterior only), 10 of 18 against 7 of 18 for DINO-WM ($p=0.51$), and the RoboLab reach of \ours (three views), 14 against 7 of 20 ($p=0.056$).

\begin{table}[t]
  \centering
  \footnotesize
  \setlength{\tabcolsep}{1.7pt}
  \begin{tabular}{@{}lccccccc@{}}
    \toprule
    & \multicolumn{3}{c}{REALM} & \multicolumn{2}{c}{RoboLab} & \multicolumn{2}{c}{both} \\
    \cmidrule(lr){2-4}\cmidrule(lr){5-6}\cmidrule(lr){7-8}
    planner & reach & closest & carry & reach & carry & reach & carry \\
    \midrule
    DINO-WM & 1/20 & 23.9 & 7/18 & 4/20 & 10/20 & 5/40 & 17/38 \\
    JEPA-WM & 0/20 & 26.0 & 3/18 & 3/20 & 2/20 & 3/40 & 5/38 \\
    V-JEPA 2-AC, retr. & 0/20 & 22.6 & 6/18 & 5/20 & 4/20 & 5/40 & 10/38 \\
    V-JEPA 2-AC, rel. & 1/20 & 28.8 & 6/18 & 7/20 & 6/20 & 8/40 & 12/38 \\
    \midrule
    \ours (ext.\ only) & 17/20 & \textbf{3.9} & 10/18 & \textbf{18/20} & 17/20 & \textbf{35/40} & 27/38 \\
    \ours (three views) & \textbf{19/20} & 4.3 & \textbf{18/18} & 14/20 & \textbf{18/20} & 33/40 & \textbf{36/38} \\
    \bottomrule
  \end{tabular}
  \caption{\textbf{With twice the tests, \ours reaches and carries more often than every baseline in both simulators.} The simulator columns of \cref{tab:closed} on episodes 0 to 9 of each REALM scene and RoboLab task (\cref{tab:closed}: episodes 0 to 4), with the same planners and cameras. Closest: the median closest approach of the flange to the goal in the REALM reach tests (cm). REALM carry has 18 tests because the demonstrations of two banana episodes have no valid carry stage. Fisher's exact test against the best baseline of each column, \ours (three views): REALM reach and carry $p<0.001$, RoboLab reach $p=0.056$ and carry $p=0.014$, both simulators $p<0.001$ for reach and carry; \ours (exterior only): REALM reach $p<0.001$ and carry $p=0.51$, RoboLab reach $p<0.001$ and carry $p=0.041$, both simulators reach $p<0.001$ and carry $p=0.036$. Both: both simulators. Ext.: exterior. Retr., rel.: retrained, released.}
  \label{tab:supp:closed20}
\end{table}

\paragraph{Closed loop at the baselines' planning time.} A plan of \ours takes longer than a plan of the baselines, so we ask whether its lead in closed loop depends on its larger search. We repeat the REALM reach and carry tests of \cref{tab:closed} with smaller searches for \ours, chosen so that its plans take about as long as those of the baselines on the same GPU. \ours (three views) searches $M=150$ candidates over $R=5$ iterations and plans in 185\,s on one L40S GPU, against 191\,s for V-JEPA~2-AC. \ours (exterior only) searches $100\times5$ and plans in 40\,s, between DINO-WM (15\,s) and JEPA-WM (100\,s). Everything else stays as in \cref{tab:closed}. With these searches, \ours (three views) reaches the goal pose in 10 of 10 tests and carries the object in 9 of 9, and \ours (exterior only) in 8 of 10 and 7 of 9, as often as with the full search (\cref{tab:supp:closed_time}). In contrast, no baseline reaches the goal pose in any of the 10 tests, and they carry the object in 1 to 3 of 9. Against the best baseline, Fisher's exact test gives $p<0.001$ for reach and $p=0.009$ for carry for \ours (three views), and $p<0.001$ and $p=0.15$ for \ours (exterior only). The lead of \ours in closed loop therefore does not come from its larger search.

\begin{table}[t]
  \centering
  \footnotesize
  \setlength{\tabcolsep}{2.6pt}
  \begin{tabular}{@{}llrccc@{}}
    \toprule
    planner & $M\times R$ & s / plan & reach & closest (cm) & carry \\
    \midrule
    DINO-WM & $300\times15$ & 15 & 0/10 & 18.0 & 3/9 \\
    JEPA-WM & $300\times15$ & 100 & 0/10 & 24.9 & 1/9 \\
    V-JEPA 2-AC, retrained & $300\times15$ & 191 & 0/10 & 22.6 & 3/9 \\
    V-JEPA 2-AC, released & $300\times15$ & 191 & 0/10 & 25.2 & 2/9 \\
    \midrule
    \ours (exterior only) & $100\times5$ & 40 & 8/10 & 4.3 & 7/9 \\
    & $300\times15$ & 365 & 8/10 & \textbf{3.9} & 6/9 \\
    \ours (three views) & $150\times5$ & 185 & \textbf{10/10} & 4.1 & \textbf{9/9} \\
    & $300\times15$ & 1{,}120 & 9/10 & 4.3 & \textbf{9/9} \\
    \bottomrule
  \end{tabular}
  \caption{\textbf{At about the planning time of the baselines on the same GPU, \ours reaches and carries as often as with its full search.} REALM reach and carry tests of \cref{tab:closed} (episodes 0 to 4 of both scenes), each baseline on the exterior camera it was trained on. $M\times R$: CEM candidates and iterations. s / plan: median on one L40S GPU; for \ours with $300\times15$, whose REALM plans ran on the H200, the time of the same model and search in RoboLab on the L40S. Closest: the median closest approach of the flange to the goal in the reach tests. Rows with $300\times15$ repeat \cref{tab:closed}.}
  \label{tab:supp:closed_time}
\end{table}

\begin{table}[t]
  \centering
  \footnotesize
  \setlength{\tabcolsep}{3pt}
  \begin{tabular}{@{}lcccccc@{}}
    \toprule
    & \multicolumn{3}{c}{REALM} & \multicolumn{3}{c}{RoboLab} \\
    \cmidrule(lr){2-4}\cmidrule(lr){5-7}
    planner & reach & carry & grasp & reach & carry & grasp \\
    \midrule
    DINO-WM~\cite{dinowm} & 0/10 & 2/9 & 1/9 & 4/20 & 10/20 & 0/10 \\
    JEPA-WM~\cite{jepawms} & 0/10 & 1/9 & 1/9 & 3/20 & 2/20 & 0/10 \\
    V-JEPA 2-AC, retrained & 3/10 & 1/9 & 1/9 & 5/20 & 4/20 & 0/10 \\
    V-JEPA 2-AC, released & 2/10 & 3/9 & 1/9 & 7/20 & 6/20 & 0/10 \\
    \midrule
    \ours (three views) & \textbf{9/10} & \textbf{9/9} & 1/9 & 14/20 & 18/20 & 0/10 \\
    \ours (exterior only) & 8/10 & 6/9 & 2/9 & 18/20 & 17/20 & -- \\
    \midrule
    \multicolumn{7}{@{}l}{\textit{without the copy gate}} \\
    \ours (three views) & \textbf{9/10} & \textbf{9/9} & 2/9 & 7/10 & \textbf{10/10} & 0/10 \\
    \ours (exterior only) & 8/10 & 5/9 & 2/9 & 8/10 & 9/10 & \textbf{1/10} \\
    \ours, VGGT-L4 target & \textbf{9/10} & \textbf{9/9} & \textbf{3/9} & \textbf{10/10} & 9/10 & 0/10 \\
    \midrule
    \multicolumn{7}{@{}l}{\textit{controls of \cref{tab:abl_readout}}} \\
    Base, one-step latents & 2/10 & 3/9 & \textbf{3/9} & 4/10 & 6/10 & -- \\
    Base + DINO head & 4/10 & 7/9 & 1/9 & 2/10 & 1/10 & -- \\
    predictor only & \textbf{9/10} & \textbf{9/9} & 2/9 & 7/10 & 9/10 & -- \\
    \bottomrule
  \end{tabular}
  \caption{\textbf{In RoboLab, as in REALM, \ours reaches and carries more often than every baseline.} Successful stage tests, with the closed-loop protocol of \cref{sec:exp:closed}. RoboLab: two tasks (banana, Rubik's cube), with 10 episodes each for the reach and carry tests of the baselines and \ours and 5 each elsewhere. \ours (three views) reaches the goal pose in 14 of 20 tests and \ours (exterior only) in 18, against at most 7 for a baseline. Fisher's exact test against the best baseline in RoboLab alone: \ours (three views) reach $p=0.056$, carry $p=0.014$ (18 against 10 of 20); \ours (exterior only) reach $p<0.001$, carry $p=0.041$. On the first five episodes of each task, over both simulators, \ours (three views) gives reach $p<0.001$ and carry $p=0.013$ (\cref{tab:closed}). Without the copy gate, our models reach and carry about as often as with it. In REALM, the baselines here see its first exterior camera, on the robot's right, the side they were not trained on (with the second camera, their training side: \cref{tab:closed}); the REALM columns of \ours repeat \cref{tab:closed}. VGGT-L4: layer~4 of a DROID-finetuned VGGT~\cite{vggt} as target encoder. Controls: the networks of \cref{tab:abl_readout}, Base + DINO head rolled out on latents and predictor only without the copy gate (REALM episodes 0 to 4). --: not run. Failures: \cref{sec:supp:failures}.}
  \label{tab:supp:robolab}
\end{table}

\paragraph{The 20-plan limit in RoboLab.} Over the 20 reach tests of \cref{tab:supp:robolab}, RoboLab's reach starts 17 to 23\,cm from the goal (median per planner). The baselines move the flange by 1.1 to 1.8\,cm per plan (median; the released V-JEPA~2-AC by 3.7\,cm), so 20 plans cover 22 to 36\,cm, enough only for a nearly straight path, and only 31 to 48\,\% of their steps longer than 5\,mm point within $60^\circ$ of the goal. Our two models step 4.2 and 3.8\,cm per plan, and 56 and 55\,\% of their steps point toward the goal. The limit thus contributes to the baselines' failures in RoboLab reach but does not explain them: the released V-JEPA~2-AC, whose steps are about as long as ours, reaches in 7 of 20 tests, and in REALM the baselines' median closest approach is 18 to 25\,cm (\cref{tab:closed}).

\paragraph{REALM's two exterior cameras.} REALM's second exterior camera, which the baselines see in
\cref{tab:closed}, is on the robot's left, the side on which they were trained. It is a DROID placement, farther
forward than 99\,\% of DROID's left cameras (0.60\,m ahead of the robot's base, against a median of 0.23\,m), and the
arm is out of its view at the start of both scenes. The first exterior camera is on the robot's right, and the arm is
in its view at the start of the banana scene. With the first camera, on the same tests, DINO-WM, JEPA-WM and the
retrained and released V-JEPA~2-AC reach in 0, 0, 3 and 2 of 10 tests and carry in 2, 1, 1 and 3 of 9
(\cref{tab:supp:robolab}), and their median closest approaches in the reach tests are 12.9, 31.2, 19.4 and 28.2\,cm,
against 18.0, 24.9, 22.6 and 25.2\,cm with the second camera. In the banana scene, where the arm is in the first camera's view from the start, none of the four reaches the goal in any of its five tests. On either camera, no baseline reaches in more than 3 of
10 tests or carries in more than 3 of 9, so their REALM failures come neither from the camera's side nor from the arm being out of view. %

\paragraph{Cost landscapes in REALM.} To see whether the baselines' REALM failures come from their costs or from our
test loop, we score twelve fixed action sequences with each planner's own cost: the demonstrated motion over the planners' three action steps, no motion, seven turns of it
about the vertical, the motion scaled by 0.5 and by 1.5, and the motion with its vertical component negated. Every
reach and carry test of \cref{tab:closed} on episodes 0 to 4 (19 tests) gives its start frame and goal image, and the
baselines are scored with both exterior cameras. Rescoring each planner's first closed-loop plan reproduces the cost it
logged in the closed loop (median absolute difference at most 0.009, against median costs of 0.018 to 1.24), so these
are the costs the closed loop used. \Cref{tab:supp:realm_landscape} shows that the baselines' costs rarely point to
the goal. A candidate that ends nearest the goal is the cheapest in 4 to 8 of the 19 tests, with either camera, and
in 16 for \ours. The demonstration stops short of the goal, by a median of 10\,cm, and the motion scaled by 1.5 ends
equally near it, so \ours most often prefers the scaled motion (13 tests) and ranks the demonstration first in 3; its
mean rank is 2.2, against 4.6 to 5.8 for the baselines (chance 6.5). The camera on the baselines' training side does
not change this. The baselines thus fail in REALM because their predictions from these frames do not favor motion
toward the goal, and not because of the test loop or the viewpoint.

\begin{table}[t]
  \centering
  \footnotesize
  \setlength{\tabcolsep}{2pt}
  \begin{tabular}{@{}llccc@{}}
    \toprule
    & & demo. & toward & nearest \\
    planner & camera & cheapest & demo. & goal \\
    \midrule
    DINO-WM & right & 3 (4.6) & 8 & 6 \\
            & left & 1 (5.6) & 6 & 4 \\
    JEPA-WM & right & 0 (4.8) & 6 & 5 \\
            & left & 1 (5.0) & 7 & 7 \\
    V-JEPA 2-AC, retr. & right & 2 (4.6) & 6 & 5 \\
            & left & 2 (5.0) & 9 & 8 \\
    V-JEPA 2-AC, rel. & right & 1 (5.8) & 6 & 5 \\
            & left & 1 (5.6) & 6 & 4 \\
    \midrule
    \ours & 3 views & 3 (2.2) & \textbf{16} & \textbf{16} \\
    \bottomrule
  \end{tabular}
  \caption{\textbf{In REALM, the baselines' own costs rarely make a motion toward the goal the cheapest.} Twelve fixed
  candidates scored by each planner's cost in 19 REALM tests (reach and carry, episodes 0 to 4). Demo.\ cheapest: tests in which the demonstrated motion has the lowest cost (mean rank in parentheses; chance 1.6 tests
  and 6.5). Toward demo.: the cheapest candidate is the demonstration or it scaled by 0.5 or 1.5 (chance
  4.8). Nearest goal: the cheapest candidate is one whose end is nearest the goal's flange position.
  Right: REALM's first exterior camera; left: its second, the baselines' training side, which they see in
  \cref{tab:closed}.
  Retr., rel.: retrained, released.}
  \label{tab:supp:realm_landscape}
\end{table}

\begin{figure*}[t]
  \centering
  \includegraphics[width=\textwidth]{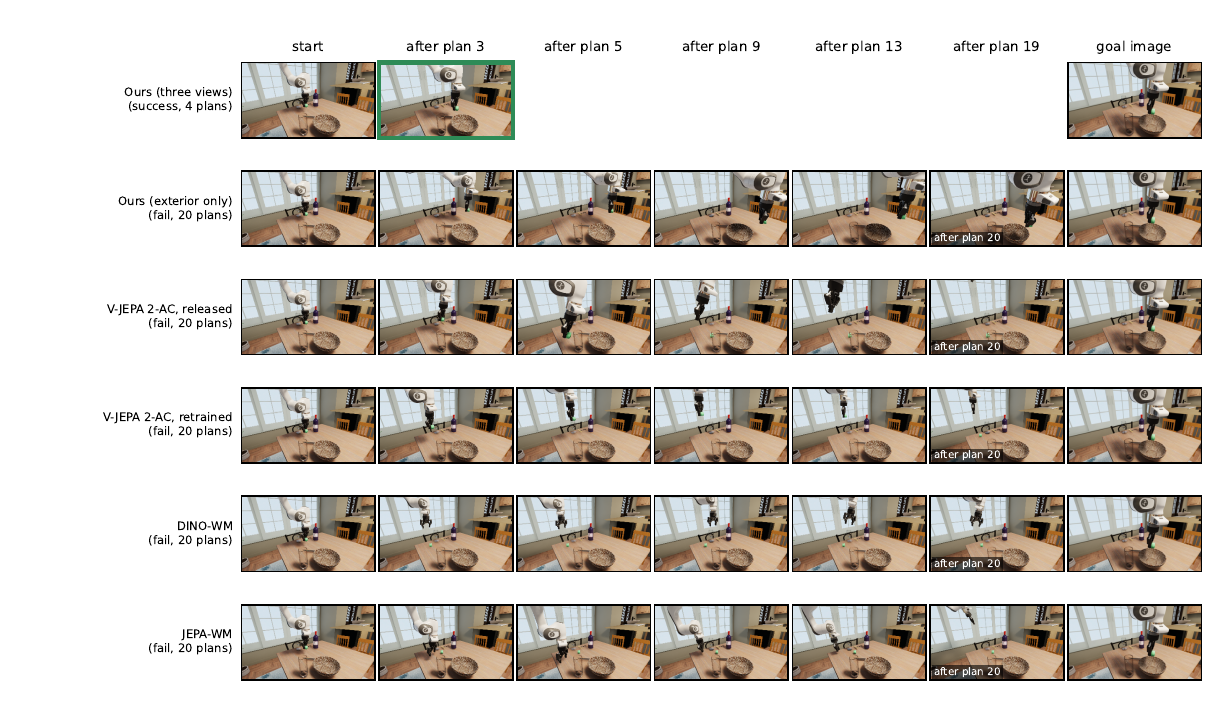}
  \caption{\textbf{In a REALM carry test, \ours (three views) brings the block over the bowl in 4 plans, and no baseline does in 20.} Episode~0 of the green-block task, with the same start state and goal image (right) for every planner, seen from the second exterior camera, the camera each baseline plans with, as in \cref{tab:closed}. \ours (three views) plans with all three cameras and \ours (exterior only) with the first exterior camera. Each plan executes one 0.53\,s action step. The first column is the start, and the others show frames saved after selected plans; a finished row ends with its last saved frame (framed in green on success), which can precede its last plan by one. Episode~0 of the banana task is in \cref{fig:realm_rollouts_banana}.}
  \label{fig:realm_rollouts}
\end{figure*}

\begin{figure*}[t]
  \centering
  \includegraphics[width=\textwidth]{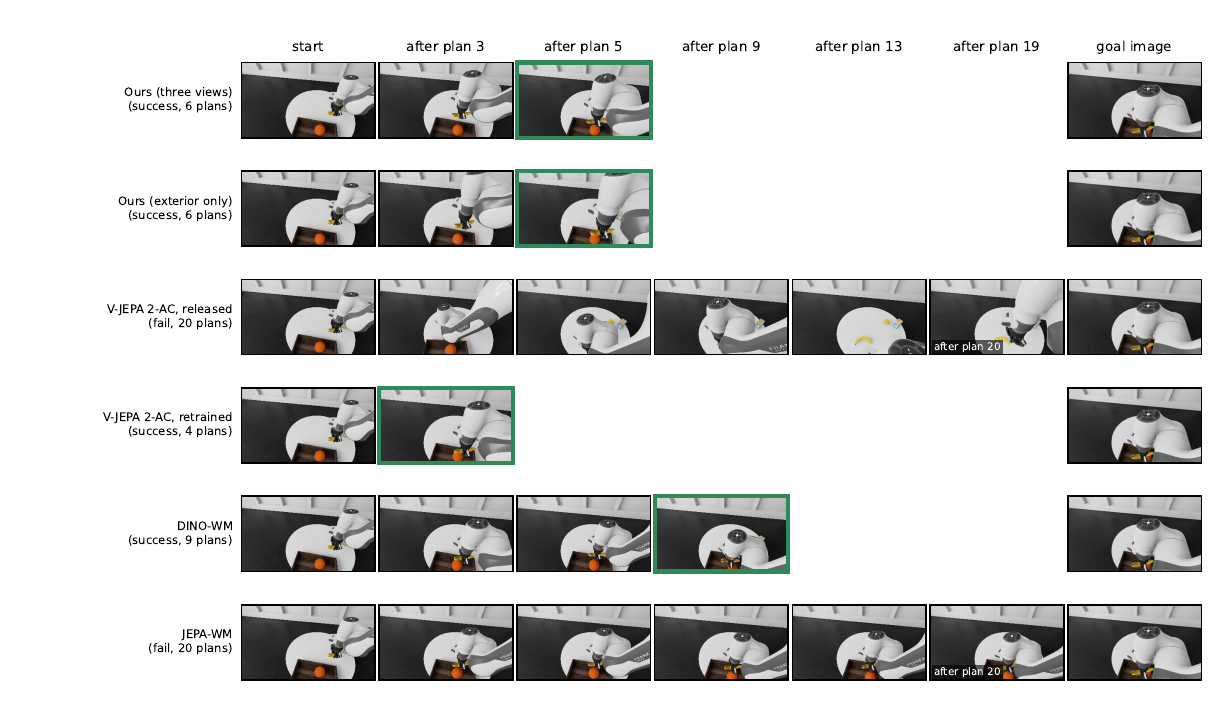}
  \caption{\textbf{In the banana carry test, both of our models carry the banana over the box after 6 plans, and two of the four baselines also do.} The carry test of the banana task, episode 0, shown as in \cref{fig:realm_rollouts}. V-JEPA~2-AC (retrained) reaches the goal after 4 plans and DINO-WM after 9; the released V-JEPA~2-AC and JEPA-WM do not within their 20 plans.}
  \label{fig:realm_rollouts_banana}
\end{figure*}

\section{Failure analysis of the closed-loop tests}
\label{sec:supp:failures}

This section uses every planner's per-plan log to explain the failures in the closed-loop tests of \cref{sec:exp:closed}. As in \cref{tab:closed}, each baseline sees the exterior camera it was trained on, unless stated otherwise. On REALM reach, only 26 to 34\,\% of the baselines' executed steps longer than 5\,mm point within $60^\circ$ of the goal, and 37 to 57\,\% point away from it (more than $90^\circ$); for our models, 60 to 73\,\% point toward it. The baselines' closest approach to the goal is 18 to 25\,cm (median), against 4\,cm for ours.

\begin{figure}[t]
  \centering
  \includegraphics[width=\linewidth]{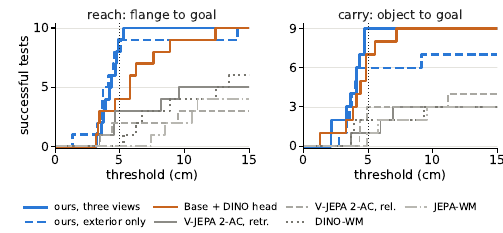}
  \caption{\textbf{In REALM, the lead of \ours over the baselines holds at every threshold, and in the reach tests \ours comes closer to the goal than Base + DINO head.} Successful tests against the success threshold, from each test's closest approach: of the
  flange to the goal flange in the reach tests (10), and of the lifted object to its goal in the carry tests (9; a test
  whose object is never lifted never succeeds). Dotted: the protocol's 5\,cm. Episodes 0 to 4 of both scenes. \ours (three views) and Base + DINO head see all three
  cameras, \ours (exterior only) the first exterior camera, and each baseline the exterior camera it was trained on, as in \cref{tab:closed}.}
  \label{fig:supp:realm_threshold}
\end{figure}

\paragraph{Distances instead of counts.} The closed-loop counts use a 5\,cm threshold. \Cref{fig:supp:realm_threshold} therefore gives the number of successful tests for every threshold, from each test's closest approach. In the reach tests, \ours (three views) comes closer to the goal than each baseline in all 10 tests, by 17.0 to 24.8\,cm on average (Wilcoxon signed-rank test, $p=0.002$ against each baseline), and so does \ours (exterior only), by 16.5 to 24.3\,cm ($p=0.002$). No baseline would reach in more than 2 of 10 tests with a 10\,cm threshold. The threshold matters more for Base + DINO head (below). In the carry tests of these episodes, \ours and Base + DINO head are level (paired difference of the closest approach $-0.7$\,cm, 95\,\% interval $-2.1$ to 0.6), while the baselines lift the object in 7 or 8 of the 9 tests, against 9 for \ours, and their median closest approach is 6.3 to 19.4\,cm.

\begin{figure}[t]
  \centering
  \includegraphics[width=\linewidth]{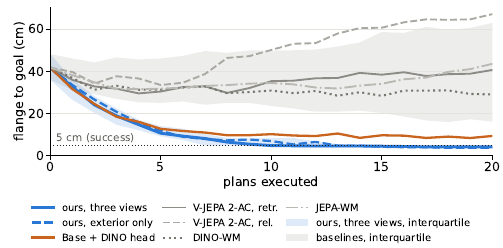}
  \caption{\textbf{In the REALM reach tests, \ours comes within 5\,cm of the goal in about ten plans, while the baselines stay far from it.} Distance of the flange to the goal flange after each plan, median over the 20 reach tests of \cref{tab:supp:closed20} (episodes 0 to 9 of both scenes); bands: interquartile range of \ours (three views) and of the 80 tests of the four baselines together. Plan 0 is the start. A test ends when the flange comes within 5\,cm of the goal, and its last distance is carried to plan 20. Each baseline sees the exterior camera it was trained on, \ours (exterior only) the first exterior camera, and \ours (three views) and Base + DINO head all three cameras.}
  \label{fig:supp:realm_dist}
\end{figure}

\paragraph{Distance after every plan.} \Cref{fig:supp:realm_dist} follows the flange through the 20 REALM reach tests of \cref{tab:supp:closed20}, in which each baseline sees the exterior camera it was trained on. Every planner starts a median 41.8\,cm from the goal. The median distance of \ours (three views) falls below 5\,cm after 10 plans, and that of \ours (exterior only) after 13. The median distance of the baselines never falls below 28\,cm; after 20 plans it is 29.1 to 67.1\,cm, larger than after 5 plans for three of the four baselines, so the limit of 20 plans does not explain their failures in REALM. Base + DINO head approaches the goal as fast as \ours for five plans, but its median distance stays above 8\,cm.

\paragraph{Base + DINO head on one-step latents.} In REALM, the DINO head trained on Base's frozen features and rolled out on latents (\cref{tab:abl_readout}) misses the reach goal narrowly. Over the 20 reach tests of episodes 0 to 9, it reaches in 5 and \ours in 19 (exact sign test, $p=0.0001$), and on episodes 5 to 9 alone in 1 against 10. In its failed tests the head's flange comes no closer than 5.1 to 12.4\,cm to the goal (median 7.0\,cm); paired over the 20 tests, it ends 2.3\,cm farther from the goal than \ours (95\,\% interval 1.3 to 3.4\,cm), and with a threshold of 10\,cm instead of 5\,cm it would reach in 19 of 20. In the carry tests both mostly succeed (\ours in 18 and the head in 15 of 18). The difference is therefore one of precision near the goal. Offline, the two are level even on the third of DROID windows with the least motion (0.97 against 1.04\,cm), so the difference appears only when the planner replans from the states it reaches.

\paragraph{\ours on one-step latents.} Does the gain over the head on Base come from the training of \ours or from its DINO-space rollouts? We roll \ours out as the head on Base is rolled out (\cref{tab:abl_readout}): after chunk~0 the one-step latents of the previous chunk are the pixel context, and from chunk~0 on the DINO history is zero and the copy gate is therefore inactive. Offline, \ours plans as well this way as with DINO-space rollouts: 1.3 against 1.5\,cm at 0.8\,s and 11.4 against 12.3\,cm on the subtasks. In REALM (episodes 0 to 4), it reaches in 8 of 10 tests and carries in 9 of 9, against 9 and 9 with DINO-space rollouts and 4 and 7 for the head on Base. Most of the closed-loop gain over the head thus comes from the trained network, not from the rollout mode. The predictor-only model, trained without the generative loss, also reaches in 9 of 10 tests and carries in 9 of 9 (\cref{tab:abl_readout}), so the gain does not require the generative loss either.

\paragraph{Grasping in RoboLab.} Grasping on the table fails in RoboLab for every planner: the baselines close the gripper
on air, and our three-view models bring the flange to a median of about 2\,cm from the demonstration's grasp pose but close the
gripper in only 1 of 20 episodes. In these episodes the flange is 20 to 26\,cm from the object's center, against
17\,cm in the one successful grasp (by the exterior-only model without the copy gate); the flange sits about 17\,cm behind the fingertips,
so the arm stops a few centimeters short of the object.

\paragraph{Losing the object while carrying.} A carry test fails when the object leaves the gripper. Every plan's gripper
command and reading (about 0.6 while an object is held, 1.0 when the closed gripper is empty) separate two ways: the
planner opens the gripper, or the object slips out of the closed gripper. In REALM, our three-view models never lose
the object, while the exterior-only model opens the gripper in 2 of 9 episodes and the baselines in 2 to 5 of 9; no
object slips. In RoboLab, \ours (three views) with the copy gate loses the banana in 2 of 20 episodes, both by a
slip within the first two plans, next to the bowl, after which it opens and closes the gripper to grasp it again without
lifting it. Without the gate, it holds the banana in all 10 episodes it was run on, and its first executed step on the two episodes is
as long (9.4 and 7.3\,cm, against 8.5 and 7.0\,cm). In RoboLab, \ours (exterior only) loses the object by a slip in 1 of 20 episodes, and the baselines by a slip in 0 to 4
of 20 and by opening the gripper in 0 to 10 of 20 (10 for the retrained V-JEPA~2-AC); the other planners, run on 10 episodes, lose it by a slip in at most 2 and never open the gripper.

\section{Real robot}
\label{sec:supp:real}

This section describes the real-robot runs that \cref{sec:exp:closed} summarizes.

\paragraph{Platform.} The experiments use a Franka Panda arm in the DROID configuration, with a Robotiq 2F-85 gripper, two fixed exterior stereo cameras (ZED~2i) and a wrist camera (ZED~Mini), of which the left lens of each is used at 1280$\times$720. The arm's base stands on the table, whose surface lies 4\,cm below the base frame. A client on a workstation next to the robot drives the arm and captures the camera images; it runs no model. Each planner runs as a separate server on one NVIDIA H200 GPU of a remote cluster. The client and the servers exchange one request and one reply per plan, and the server keeps no state between plans, so every replan is a new request with newer frames.

\begin{figure*}[t]
  \centering
  \IfFileExists{figures/real_subgoals.pdf}{\includegraphics[width=\textwidth]{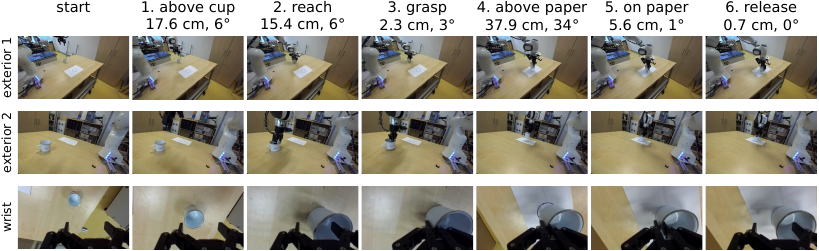}}{\placeholderfig{\textwidth}{5cm}{Fig.: the start and the six subgoals of the cup task, three cameras (the experimenter's image; to be added as figures/real\_subgoals.pdf).}}
  \caption{\textbf{The cup task in six subgoals.} The demonstration's start and the end of each subgoal, seen
  from the two exterior cameras and the wrist camera: move above the cup, reach it, grasp it, move it above the paper,
  lower it onto the paper and release it. Each subgoal's images are the goal given to the planner. Under each name: the
  flange's move from the previous subgoal in the demonstration (distance, rotation).}
  \label{fig:supp:real_subgoals}
\end{figure*}

\paragraph{Tasks.} Each task is given by one teleoperated demonstration, divided into image subgoals (\cref{tab:supp:real_setup}). Two tasks start with an empty gripper: pick up a cup and place it on a sheet of paper (six subgoals, \cref{fig:supp:real_subgoals}), and push a box toward an apple. Three start with an object already held: place a marker into a cup, place a marker on a sheet of paper, and fold a towel by carrying one of its corners onto the opposite corner and releasing it. For these, the object is put between the fingers by hand before the run, and the gripper closes on it (it reads 0.78 to 0.79 on the marker and 0.90 to 0.95 on the towel, on a scale from 0, open, to 1, closed). The subgoals are frames at which a subtask of the demonstration ends, such as the gripper above the cup or the cup on the paper. Their images from the three cameras are the goal given to the planner, and the flange pose recorded with them is the reference for scoring. For each subgoal, we set by hand how far ahead the planner looks: a horizon of $H$ chunks of 0.8\,s, longer for subgoals that need a longer move. The first plan of a subgoal covers all $H$ chunks, and each replan one chunk fewer (see below).

\begin{table}[t]
  \centering
  \footnotesize
  \setlength{\tabcolsep}{3pt}
  \begin{tabular}{@{}lp{0.62\linewidth}c@{}}
    \toprule
    task & subgoals (horizon $H$ in chunks of 0.8\,s) & runs \\
    \midrule
    cup on paper & move above (3), reach (3), grasp (1), above the paper (6), on the paper (2), release (2) & 5 \\
    push box & reach the box (6), push it to the apple (6) & 3 \\
    marker into cup & move above the cup (4), reach the cup (2), release (2) & 3 \\
    marker on paper & move above the paper (4), reach the paper (3), release (2) & 2 \\
    fold towel & move to the opposite corner (6), place the corner (3), release (2) & 2 \\
    \bottomrule
  \end{tabular}
  \caption{\textbf{The five real-robot tasks.} Subgoals in order, with the horizon of each, and the runs per
  planner.}
  \label{tab:supp:real_setup}
\end{table}

\paragraph{A run.} Before a run, the arm is moved to the joint configuration of the demonstration's start snapshot, and the scene is arranged to match the snapshot's images. The subgoals are then given one after another. For each plan, the client sends the planner the subgoal's goal images, 7 frames of each camera, namely the current frame and the frames at the ends of the 6 most recently executed chunks, which are 0.8\,s apart in the time of the plan (at the start of a run, the current frame repeated), the measured flange pose and gripper state at those frames, the joint configuration and the task's instruction. The context is carried across subgoals, so the frames of the previous subgoal remain in the history. The planner returns a flange path with orientation and a gripper command at 5\,Hz for the $H$ chunks of the request. The client interpolates the path to DROID's 15\,Hz control rate (positions with a cubic spline at rest at both ends, rotations by spherical interpolation) and streams it through DROID's Cartesian position interface, which solves the inverse kinematics on the robot's controller. The arm executes the first chunk of each plan, holds the last pose of that chunk for 0.5\,s so that it settles, and the client then captures the frames for the next plan, whose horizon is one chunk shorter. Unless $H=1$, a plan never covers fewer than two chunks, so the plans of a subgoal have horizons $H, H-1, \dots, 2$ and the last one is executed in full: a subgoal receives $H-1$ plans, or one if $H=1$. After the last plan, the client keeps commanding its final pose for 1\,s and then records the end pose. The gripper closes fully when the planned value exceeds 0.5 and opens otherwise, except while a held object is lowered onto its target, when it stays closed.

\paragraph{Safety check.} Before executing a plan, the client checks the 15\,Hz path of the chunks about to run: one chunk after a replan, and two on a subgoal's last plan. It refuses the plan if the fingertips would come within 1\,cm of the table or below it, if the flange would leave the workspace ($x$ from 0.20 to 0.85\,m, $y$ within $\pm0.55$\,m, $z$ from 0 to 0.80\,m in the base frame), if a step between two 15\,Hz targets would move the flange by more than 2\,cm or turn it by more than $0.1$\,rad, or if the plan does not start within 1\,cm of the measured pose. The check uses the fingertips rather than the flange: the fingertip point lies 16.05\,cm from the flange along the gripper's pointing direction when the gripper is open, and 17.4\,cm when it is closed. Since this point turns with the gripper, a tilted gripper is checked where its fingertips actually are. A refused plan is not executed, the arm keeps its pose, and the subgoal counts as a failed attempt. Of the 31 refusals, 29 were plans whose fingertips came within 1\,cm of the table, and two, both by the released V-JEPA~2-AC on the cup task, left the workspace. No plan reached the step limits: the largest executed step was 1.5\,cm and $3.2^\circ$.

\paragraph{\ours as a planner.} \ours (exterior only) receives the frames of the second exterior camera. \ours (three views) receives the frames of both exterior cameras and the wrist camera, stacked into one image as during training. Each frame is resized to 320$\times$192 and encoded by the model's autoencoder. Each context frame also comes with the flange position, its orientation (roll, pitch, yaw) and the gripper state. Each of these values is scaled to $[-1,1]$ by its 1st and 99th percentiles in the DROID training data.

The planner searches with the cross-entropy method. A candidate gives, for each chunk of the horizon, a move of the flange and a gripper target. It does not change the orientation of the gripper: each candidate is turned into a joint path by inverse kinematics on the position only, and the orientation follows from the kinematics. A candidate whose fingertips would come within 1\,cm of the table, the client's margin, is discarded before it is scored. The cost of a candidate is the mean cosine distance between the DINO forecast at the end of its last chunk and the DINO features of the goal image (\cref{eq:cost}). After the first chunk, the forecast is rolled out in DINO space (\cref{eq:latent_rollout}). Each of 4 iterations draws 64 candidates, keeps the 8 with the lowest cost and refits the sampling distribution to them, so a plan scores 256 candidates. The first draw is centred on holding still, with a standard deviation per chunk of 8\,cm in $x$ and $y$, 5\,cm in $z$ and 0.4 on the gripper.

\paragraph{Baselines as planners.} The baselines run with the authors' code and DROID checkpoints, each as its own server with the same request and reply format. Each receives the current frame of the second exterior camera and the goal image of the same camera. On this robot this camera is on the robot's left, the side on which the baselines were trained (\cref{sec:supp:plan}), so this comparison has no viewpoint confound, as in RoboLab. The baselines plan as in simulation: three action steps of 0.53\,s, that is, two chunks, over full end-effector actions (translation, rotation and gripper), with their own cross-entropy method (300 candidates and 15 iterations, 4{,}500 candidate rollouts per plan, about 17 times more than \ours) and their own cost. The returned action steps are converted to a 5\,Hz flange path over the requested $H$ chunks, holding the last pose beyond the plan's two chunks. Since the client executes one chunk of each plan, or two on a subgoal's last plan, the executed motion always lies within the baselines' plan.

\paragraph{Scoring.} One person judges each subgoal by eye, from the robot and the camera views, as a success, a partial success or a failure. A partial success does not count as a success. A run stops at the first subgoal that is judged a failure, so the planners are scored on different sets of subgoals. A run is \emph{completed} when its last subgoal (the release, the push or the place) is judged a success. At the end of each subgoal that ran, we compare the recorded flange pose with the subgoal's reference pose: the distance between the flange positions, whether it is within 5\,cm, the rotation angle between the two orientations, and the distance between the fingertip points, which also reflects tilt. As a reference, we report the distance at which the flange would have ended had the arm stayed where the subgoal started. The time per plan is measured on the client, from sending a request to receiving its reply, and includes the network transfer.

\paragraph{Results.} \Cref{tab:supp:real_pooled} pools the five tasks, and \cref{tab:supp:real_tasks} gives each task. \ours completes more runs than the baselines: 5 of its 30 runs reach their final subgoal, four of them with three views, against 1 of the baselines' 60 (exact test stratified by task, $p=0.008$). Along the way, the flange of \ours ends within 5\,cm of the subgoal pose more often than that of any baseline, with both camera settings. Its mean distance to the subgoal pose is close to that of JEPA-WM and DINO-WM, so \ours differs mainly in how often it gets near the goal rather than in how near it gets on average. By the person's judgment, \ours with three views succeeds on the largest share of subgoals, and with one camera it is level with the best baselines. The safety check rarely stopped \ours, whose search keeps the fingertips above the table, while it stopped about one in five subgoals of the baselines, almost all because the fingertips would have reached the table. On the cup task, only \ours closed the gripper on the cup: the baselines' planned gripper value never reached the client's closing threshold. Because a run stops at its first failed subgoal, each planner attempts a different set of subgoals, so we test only the completed runs.

Several results go against \ours. The towel fold is its weakest task: there it has the fewest subgoals judged successful and ends farthest from the subgoal poses, although no plan of \ours was refused there, while five baseline releases were refused before the arm moved and therefore have no end distance. On the marker-into-cup task, JEPA-WM ends closest to the subgoals, although no planner completes that task. \ours also ends more tilted than the baselines, most of all on the towel, push and marker-on-paper tasks, because its search does not change the orientation of the gripper.

\paragraph{Reading the counts.} Three of the six subgoals of the cup task move the flange by little in the demonstration (grasp 2.3\,cm, release 0.7\,cm, lower onto the paper 5.6\,cm; \cref{fig:supp:real_subgoals}), so an arm that stays still would pass or nearly pass the 5\,cm criterion there; only \ours attempted the last two. The counts treat the subgoals of a run as independent, which they are not. The study shows that the planner runs on hardware and ends near the subgoal poses more often than the baselines with a search of 17 times fewer rollouts, in line with the simulation results.

\begin{table*}[t]
  \centering
  \footnotesize
  \setlength{\tabcolsep}{3.0pt}
  \begin{tabular}{@{}lccccccccc@{}}
    \toprule
    & & \multicolumn{3}{c}{attempted subgoals} & \multicolumn{3}{c}{end error} & & runs \\
    \cmidrule(lr){3-5}\cmidrule(lr){6-8}
    planner & runs & within 5\,cm & judged & refused & cm & deg & not moving (cm) & s per plan & completed \\
    \midrule
    DINO-WM & 15 & 12/32 & 19/36 & 5/36 & 5.9 & 15 & 17.2 & \textbf{8.4} & 0/15 \\
    JEPA-WM & 15 & 20/38 & 20/41 & 7/41 & 5.7 & \textbf{12} & 16.2 & 49.1 & 1/15 \\
    V-JEPA 2-AC, retrained & 15 & 7/31 & 11/32 & 3/32 & 11.6 & 19 & 19.2 & 95.8 & 0/15 \\
    V-JEPA 2-AC, released & 15 & 2/21 & 9/26 & 12/26 & 16.7 & 15 & 21.2 & 96.5 & 0/15 \\
    \midrule
    \ours (exterior only) & 15 & 22/35 & 18/36 & 2/36 & 6.4 & 22 & 18.1 & 17.4 & 1/15 \\
    \ours (three views) & 15 & \textbf{24/36} & \textbf{22/37} & \textbf{2/37} & \textbf{5.6} & 16 & 18.1 & 39.8 &
    \textbf{4/15} \\
    \midrule
    all baselines & 60 & 41/122 & 59/135 & 27/135 & -- & -- & -- & -- & 1/60 \\
    \ours, both & 30 & 46/71 & 40/73 & 4/73 & -- & -- & -- & -- & 5/30 \\
    \bottomrule
  \end{tabular}
  \caption{\textbf{On a real robot, the flange of \ours ends within 5\,cm of the subgoal pose more often than that of
  the baselines, with a search of 256 rollouts against 4{,}500.} Five tasks pooled, 90 runs. Within 5\,cm: attempted
  subgoals that end with the flange within 5\,cm of the subgoal pose. Judged: subgoals judged successful. Refused:
  subgoals in which the client refused a plan for safety. End error: the flange's mean distance (cm) and rotation (deg)
  from the subgoal pose at the end of an attempted subgoal; not moving: the mean distance had the arm stayed where each
  subgoal started. The sets of attempted subgoals differ between planners, and the end error is measured only for
  subgoals that ran to the end. s per plan: the mean time per replan. Completed: runs whose last subgoal was judged a
  success (stratified exact test, \ours against the baselines, $p=0.008$). Bold: the best value in each column but
  runs and not moving.}
  \label{tab:supp:real_pooled}
\end{table*}

\begin{table*}[t]
  \centering
  \footnotesize
  \setlength{\tabcolsep}{3.0pt}
  \begin{tabular}{@{}lccccccccc@{}}
    \toprule
    & & & \multicolumn{3}{c}{attempted subgoals} & \multicolumn{3}{c}{end error} & \\
    \cmidrule(lr){4-6}\cmidrule(lr){7-9}
    planner & runs & completed & judged & refused & within 5\,cm & cm & deg & not moving (cm) & s per plan \\
    \midrule
    \multicolumn{10}{@{}l}{\textit{pick up a cup and place it on a sheet of paper (6 subgoals)}} \\
    DINO-WM & 5 & 0/5 & 8/14 & 0/14 & 5/14 & 6.1 & 16 & 13.5 & 8.2 \\
    JEPA-WM & 5 & 0/5 & 6/14 & 0/14 & 8/14 & 4.5 & 17 & 12.8 & 48.6 \\
    V-JEPA 2-AC, retrained & 5 & 0/5 & 3/10 & 0/10 & 0/10 & 16.0 & 19 & 18.8 & 95.9 \\
    V-JEPA 2-AC, released & 5 & 0/5 & 0/6 & 2/6 & 0/6 & 31.1 & 12 & 17.8 & 96.5 \\
    \ours (exterior only) & 5 & 0/5 & 6/13 & 0/13 & 11/13 & 4.7 & 13 & 15.2 & 15.6 \\
    \ours (three views) & 5 & 1/5 & 11/16 & 0/16 & 15/16 & 2.9 & 7 & 14.6 & 35.5 \\
    \midrule
    \multicolumn{10}{@{}l}{\textit{push a box toward an apple (2 subgoals)}} \\
    DINO-WM & 3 & 0/3 & 2/5 & 3/5 & 1/3 & 8.7 & 6 & 28.1 & 8.8 \\
    JEPA-WM & 3 & 0/3 & 3/6 & 3/6 & 1/4 & 8.5 & 12 & 27.6 & 49.8 \\
    V-JEPA 2-AC, retrained & 3 & 0/3 & 0/4 & 1/4 & 0/4 & 27.5 & 28 & 31.0 & 95.5 \\
    V-JEPA 2-AC, released & 3 & 0/3 & 2/5 & 4/5 & 0/3 & 14.1 & 13 & 27.8 & 96.5 \\
    \ours (exterior only) & 3 & 0/3 & 2/5 & 0/5 & 4/5 & 4.0 & 24 & 27.0 & 20.6 \\
    \ours (three views) & 3 & 1/3 & 3/5 & 0/5 & 3/5 & 5.4 & 22 & 27.5 & 46.8 \\
    \midrule
    \multicolumn{10}{@{}l}{\textit{place a marker into a cup (3 subgoals)}} \\
    DINO-WM & 3 & 0/3 & 2/5 & 0/5 & 2/5 & 4.4 & 7 & 15.8 & 8.3 \\
    JEPA-WM & 3 & 0/3 & 3/9 & 0/9 & 7/9 & 3.1 & 7 & 10.1 & 49.7 \\
    V-JEPA 2-AC, retrained & 3 & 0/3 & 2/6 & 0/6 & 3/6 & 4.8 & 18 & 13.8 & 96.3 \\
    V-JEPA 2-AC, released & 3 & 0/3 & 0/3 & 0/3 & 0/3 & 15.5 & 16 & 21.3 & 96.6 \\
    \ours (exterior only) & 3 & 0/3 & 4/8 & 0/8 & 3/8 & 5.5 & 17 & 13.2 & 14.6 \\
    \ours (three views) & 3 & 0/3 & 1/4 & 1/4 & 1/3 & 8.8 & 18 & 18.4 & 38.7 \\
    \midrule
    \multicolumn{10}{@{}l}{\textit{place a marker on a sheet of paper (3 subgoals)}} \\
    DINO-WM & 2 & 0/2 & 4/6 & 0/6 & 1/6 & 6.4 & 17 & 15.8 & 8.2 \\
    JEPA-WM & 2 & 1/2 & 4/6 & 2/6 & 2/6 & 8.3 & 8 & 17.8 & 48.5 \\
    V-JEPA 2-AC, retrained & 2 & 0/2 & 3/6 & 1/6 & 3/6 & 5.1 & 13 & 15.5 & 96.3 \\
    V-JEPA 2-AC, released & 2 & 0/2 & 4/6 & 4/6 & 1/4 & 7.1 & 12 & 18.5 & 96.3 \\
    \ours (exterior only) & 2 & 1/2 & 5/6 & 2/6 & 4/5 & 2.9 & 20 & 16.4 & 15.2 \\
    \ours (three views) & 2 & 2/2 & 6/6 & 1/6 & 4/6 & 4.9 & 22 & 15.3 & 35.0 \\
    \midrule
    \multicolumn{10}{@{}l}{\textit{fold a towel (3 subgoals)}} \\
    DINO-WM & 2 & 0/2 & 3/6 & 2/6 & 3/4 & 4.0 & 22 & 25.6 & 8.3 \\
    JEPA-WM & 2 & 0/2 & 4/6 & 2/6 & 2/5 & 8.7 & 12 & 25.6 & 49.0 \\
    V-JEPA 2-AC, retrained & 2 & 0/2 & 3/6 & 1/6 & 1/5 & 6.1 & 19 & 21.3 & 95.1 \\
    V-JEPA 2-AC, released & 2 & 0/2 & 3/6 & 2/6 & 1/5 & 9.4 & 23 & 23.2 & 96.5 \\
    \ours (exterior only) & 2 & 0/2 & 1/4 & 0/4 & 0/4 & 21.0 & 60 & 28.5 & 19.9 \\
    \ours (three views) & 2 & 0/2 & 1/6 & 0/6 & 1/6 & 12.0 & 28 & 22.5 & 39.1 \\
    \bottomrule
  \end{tabular}
  \caption{\textbf{\ours ends closest to the subgoal poses on three of the five real-robot tasks, and farthest on the
  towel.} Completed: runs whose last subgoal was judged a success. Judged, refused, within 5\,cm: attempted subgoals
  judged successful, refused for safety, and ending with the flange within 5\,cm of the subgoal pose. End error: the
  flange's mean distance (cm) and rotation (deg) from the subgoal pose at the end of an attempted subgoal; not moving:
  the mean distance had the arm stayed where each subgoal started. s per plan: the mean time per replan. The subgoals
  of the cup task are in \cref{fig:supp:real_subgoals}.}
  \label{tab:supp:real_tasks}
\end{table*}

\section{Confidence}
\label{sec:supp:conf}

This section explains the confidence in \cref{eq:df} and reports what is known about it. The head predicts a
confidence per cell, as in confidence-weighted regression~\cite{kendall,dust3r,vggt}, and the DINO term of
\cref{eq:df} is
\begin{equation}
  \mathcal L_{\text{DINO}} = \E_u\big[\kappa_u\,\big(1-\cos(\hz_u,\z_u)\big)-\log\kappa_u\big],
  \label{eq:conf}
\end{equation}
where $\kappa_u=1+e^{\ell_u}$ is the confidence of cell $u$ and $\ell_u$ a logit predicted by the head. Its optimum is
$\kappa^\star=1/(1-\cos)$, so $1/\kappa$ estimates the cell's error. Intuitively, a poorly predicted cell gets a small
$\kappa$ and a smaller share of the loss. The value $q=1-1/\kappa$ is fed back with the features (zero means no
information, and real features have $q{=}1$). The confidence is part of every \ours model as trained. A model trained without it, with the DINO loss unweighted and no $q$ fed back (and, like the model it is compared with, without the pyramid head and the copy gate), forecasts the real future less well on every camera and at both chunks of \cref{tab:supp:components}: by 0.035 and 0.031 on the exterior cameras at chunks 0 and 5, and by 0.022 and 0.007 on the wrist camera.
At the end of training, the mean $\kappa$ over training batches is 6.7, at a mean cosine of
0.818. No result in this paper uses the confidence as a planning weight.

\section{Other embodiments}
\label{sec:supp:other}

This section gives the results on two other robots to which \cref{sec:exp:plan} refers, with \cref{tab:other} as their overview.

\begin{table}[t]
  \centering
  \footnotesize
  \setlength{\tabcolsep}{3.0pt}
  \begin{tabular}{@{}lcccc@{}}
    \toprule
    & \multicolumn{2}{c}{Bridge} & \multicolumn{2}{c}{RT-1} \\
    \cmidrule(lr){2-3}\cmidrule(lr){4-5}
    & Base & {\ours}$^{\circ}$ & Base & {\ours}$^{\circ}$ \\
    \midrule
    PSNR, ten chunks (dB)$\uparrow$ & 26.49 & \textbf{26.65} & \textbf{26.43} & 26.40 \\
    forecast $\rho$, chunk 5$\uparrow$ & -- & 0.908 & -- & 0.855 \\
    \midrule
    $E$ (cm), 1 chunk$\downarrow$ & 6.0 & \textbf{4.0} & 10.7 & \textbf{4.2} \\
    gripper, 1 chunk$\uparrow$ & \textbf{9/22} & 7/22 & 6/23 & \textbf{14/23} \\
    $E$ (cm), 3 chunks$\downarrow$ & 21.6 & \textbf{16.4} & 44.4 & \textbf{14.2} \\
    $E$ (cm), 5 chunks$\downarrow$ & 36.3 & 33.3 & 61.0 & \textbf{26.4} \\
    \bottomrule
  \end{tabular}
  \caption{\textbf{On RT-1, \ours plans far better than Base's one-step latents and than the no-motion baseline; on
  Bridge it leads Base up to three chunks ahead.} Ten-chunk rollouts and planning, 128 windows; $\rho$: copy baseline
  0.820 and 0.768. No-motion baseline at one, three and five chunks: 9.9, 17.4 and 21.6\,cm (Bridge), 15.1, 31.0 and
  41.4\,cm (RT-1), so on Bridge \ours is level with it at three chunks and worse at five. Base + DINO head errs by
  14.3 and 27.1\,cm (Bridge) and 14.2 and 22.3\,cm (RT-1) at three and five chunks (\cref{tab:supp:onecam_multi}). Base: cosine cost (squared error:
  \cref{tab:supp:onecam_plan,tab:supp:onecam_multi}). $^{\circ}$Without the copy gate.}
  \label{tab:other}
\end{table}

\paragraph{Summary.} Bridge~\cite{bridge} (WidowX robot, 5\,Hz) and RT-1~\cite{rt1} (Google robot, 3\,Hz) test the recipe with one camera on other robots. On both (\cref{tab:other}), the forecast stays ahead of the copy baseline over ten chunks, the video is slightly better than Base's on Bridge (PSNR $+0.15$\,dB) and level on RT-1, and \ours plans better than Base one chunk ahead (\cref{tab:supp:onecam_plan}). Over several chunks (\cref{tab:supp:onecam_multi}), \ours errs on RT-1 by 14.2\,cm three chunks ahead and 26.4\,cm five chunks ahead, against 31.0 and 41.4\,cm for the no-motion baseline and 34.5\,cm or more for Base's one-step latents. On Bridge it is level with the no-motion baseline at three chunks (16.4 against 17.4\,cm) and worse at five (33.3 against 21.6\,cm). On these robots too, a head on the frozen video model plans about as well as \ours: three chunks ahead, Base + DINO head errs by 14.3\,cm on Bridge and 14.2\,cm on RT-1, against 16.4 and 14.2\,cm for \ours, and five chunks ahead it is better, with 27.1 and 22.3\,cm against 33.3 and 26.4\,cm (\cref{tab:supp:onecam_multi}). On DROID too, the two are about as accurate offline, and they differ in closed loop (\cref{tab:abl_readout}). We test these robots offline only: their closed-loop simulator, SimplerEnv~\cite{simplerenv}, renders frames unlike the real frames on which both models were trained.

\paragraph{Bridge and RT-1.} These datasets have one $256\times320$ camera, which gives $32\times40$ latents; DINO is
computed at $448\times560$, so that each 14\,px patch covers one cell. The base world models were trained from SVD on
each dataset (Bridge: 25,460 training trajectories; RT-1: 82,069) at global batch 16 and learning rate $10^{-5}$,
without EMA. From their 100k-step checkpoints we train \ours with the DROID recipe and flags, without the copy gate, and, as
the control, the base model continued in the same way, both to 150k steps with the same data, global batch, learning
rate and seed, EMA 0.9995 and bf16, on 2 nodes of the second cluster. We compare the two at 150k steps, with EMA weights on both sides.
Base + DINO head is built as on DROID: the DINO head of \ours is trained on the frozen Base 150k EMA weights, with the
generative loss off, for 20k steps at learning rate $10^{-4}$, global batch 16 and EMA 0.9995. Its rollouts are thus
those of Base, and only the readout differs. At the end of training, its DINO cosine on training batches is 0.843
(Bridge) and 0.820 (RT-1), still rising slowly, against 0.900 and 0.873 for the heads of \ours.
As for DROID, every model is evaluated on one cluster, so the sampler noise is paired across models.

\paragraph{Bridge and RT-1 protocol.} The windows are seeded draws from the validation split, one per episode, with every horizon inside the recorded episode: 256 windows for one chunk with eight samples each, 128 windows for ten-chunk rollouts, and, for planning, 128 windows each with the goal one, three and five chunks ahead, each with at least 2\,cm of recorded end-effector motion. A chunk has 4 frames (0.8\,s on Bridge, 1.33\,s on RT-1), and the context is the current frame and 6 history frames 4 to 24 frames back. The sampler is that of \cref{sec:supp:impl}, \ours with damped band feedback; frames are scored against the autoencoded real frames. Planning follows the DROID protocol (CEM with 300 samples, 15 iterations and 10 elites, three action steps per chunk). \ours rolls out in DINO space; Base rolls out with its one-step latents as pixel context and compares its last latent with the goal frame's latent by the cosine or by the squared error. Base + DINO head rolls out as Base and compares the head's DINO forecast with the goal image's DINO features, as \ours does. For one chunk, besides $E$ we report the end-point error (median Euclidean distance between the planned and recorded net motion), the recorded gripper changes of at least 0.3 that the plan reproduces, and false triggers (a planned change of at least 0.3 where the recording changes by less than 0.1).

\paragraph{Bridge and RT-1 results.} \Cref{tab:supp:onecam_gen,tab:supp:onecam_probe,tab:supp:onecam_plan,tab:supp:onecam_multi} give the full results that \cref{tab:other} summarizes. On Bridge, \ours is better than Base in PSNR, SSIM, LPIPS and DISTS over ten-chunk rollouts, with 95\,\% intervals that exclude zero, and level in FID. Its forecast leads the copy baseline at every chunk and the DINO features of the generated frames from chunk~2 on, while the one-step estimate stays below the generated frames throughout. With goals one chunk ahead, \ours plans better than Base on 77 of 128 windows (cosine) and 82 (squared error), and better than the no-motion baseline on 106. With goals three chunks ahead (\cref{tab:supp:onecam_multi}), \ours errs by 16.4\,cm, 5.2\,cm less than Base with either cost, with intervals that exclude zero. It is level with the no-motion baseline in the mean (17.4\,cm) and has a lower median (9.1 against 16.4\,cm). Five chunks ahead, \ours errs by 33.3\,cm, against 36.3 and 37.8\,cm for Base and 21.6\,cm for the no-motion baseline, which is 11.7\,cm better than \ours. Base + DINO head errs by 14.3 and 27.1\,cm at three and five chunks, level with \ours at three and 6.2\,cm better at five.

On RT-1, the video of \ours is level with Base's. Over all ten chunks and over chunks 5 to 9, no difference has an interval that excludes zero; one chunk ahead, \ours is slightly better in PSNR ($+0.08$\,dB) and SSIM and slightly worse in DISTS, and over chunks 1 to 4 (not shown) it is slightly worse in SSIM, LPIPS, DISTS and FID. Its forecast leads the copy baseline at every chunk and the DINO features of the generated frames from chunk~1 on. With goals one chunk ahead, \ours plans better than Base on 84 of 128 windows (cosine) and 91 (squared error), and better than the no-motion baseline on 116; it reproduces 14 of the 23 recorded gripper changes, against 6 and 8 for Base. With goals three chunks ahead, \ours errs by 14.2\,cm against 31.0\,cm for the no-motion baseline (paired difference 16.9\,cm, standard error 1.9), while both Base planners do worse than the no-motion baseline (44.4 and 34.5\,cm). Five chunks ahead, \ours errs by 26.4\,cm against 41.4\,cm for the no-motion baseline (paired difference 15.0\,cm, standard error 3.0) and 61.0 and 44.3\,cm for Base. Base + DINO head errs by 14.2 and 22.3\,cm at three and five chunks, level with \ours at three and 4.1\,cm better at five.

\begin{table*}[t]
\centering\footnotesize
\caption{\textbf{Bridge and RT-1 video generation.} \ours (without the copy gate) and Base at 150k steps, EMA weights.
One chunk: 256 windows, eight samples each, frames 1 to 4. Ten-chunk rollouts: 128 windows. Difference: \ours $-$
Base, with its 95\,\% window-bootstrap interval; $^\dagger$the interval excludes zero. FID pools the frames of all
windows.}
\label{tab:supp:onecam_gen}
\setlength{\tabcolsep}{4pt}
\begin{tabular}{@{}llccccccc@{}}
\toprule
& & \multicolumn{3}{c}{Bridge} & & \multicolumn{3}{c}{RT-1} \\
\cmidrule(lr){3-5}\cmidrule(lr){7-9}
& metric & Base & \ours & difference & & Base & \ours & difference \\
\midrule
one chunk & PSNR (dB)$\uparrow$ & 28.29 & 28.45 & $+0.16$ [$+0.08$, $+0.25$]$^\dagger$ & & 29.64 & 29.71 & $+0.08$ [$+0.02$, $+0.13$]$^\dagger$ \\
& SSIM$\uparrow$ & 0.9055 & 0.9068 & $+0.0013$ [$+0.0004$, $+0.0024$]$^\dagger$ & & 0.9067 & 0.9073 & $+0.0006$ [$+0.0000$, $+0.0011$]$^\dagger$ \\
& LPIPS$\downarrow$ & 0.0333 & 0.0327 & $-0.0006$ [$-0.0014$, $+0.0001$] & & 0.0354 & 0.0352 & $-0.0002$ [$-0.0005$, $+0.0002$] \\
& DISTS$\downarrow$ & 0.0427 & 0.0425 & $-0.0002$ [$-0.0005$, $+0.0001$] & & 0.0534 & 0.0536 & $+0.0002$ [$+0.0000$, $+0.0004$]$^\dagger$ \\
\midrule
chunks 5 to 9 & PSNR (dB)$\uparrow$ & 25.51 & 25.68 & $+0.17$ [$+0.02$, $+0.30$]$^\dagger$ & & 25.15 & 25.17 & $+0.02$ [$-0.16$, $+0.18$] \\
& SSIM$\uparrow$ & 0.8749 & 0.8779 & $+0.0030$ [$+0.0012$, $+0.0045$]$^\dagger$ & & 0.8380 & 0.8387 & $+0.0007$ [$-0.0028$, $+0.0031$] \\
& LPIPS$\downarrow$ & 0.0519 & 0.0503 & $-0.0016$ [$-0.0027$, $-0.0004$]$^\dagger$ & & 0.0756 & 0.0744 & $-0.0012$ [$-0.0041$, $+0.0020$] \\
& DISTS$\downarrow$ & 0.0602 & 0.0593 & $-0.0009$ [$-0.0016$, $-0.0001$]$^\dagger$ & & 0.0758 & 0.0756 & $-0.0003$ [$-0.0013$, $+0.0008$] \\
& FID$\downarrow$ & 11.36 & 11.10 & $-0.25$ [$-0.64$, $+0.12$] & & 17.15 & 17.31 & $+0.16$ [$-0.53$, $+0.95$] \\
\midrule
all ten chunks & PSNR (dB)$\uparrow$ & 26.49 & 26.65 & $+0.15$ [$+0.05$, $+0.24$]$^\dagger$ & & 26.43 & 26.40 & $-0.03$ [$-0.20$, $+0.11$] \\
& SSIM$\uparrow$ & 0.8853 & 0.8878 & $+0.0025$ [$+0.0013$, $+0.0036$]$^\dagger$ & & 0.8575 & 0.8570 & $-0.0006$ [$-0.0029$, $+0.0011$] \\
& LPIPS$\downarrow$ & 0.0439 & 0.0425 & $-0.0014$ [$-0.0020$, $-0.0005$]$^\dagger$ & & 0.0630 & 0.0636 & $+0.0006$ [$-0.0013$, $+0.0030$] \\
& DISTS$\downarrow$ & 0.0539 & 0.0531 & $-0.0008$ [$-0.0012$, $-0.0003$]$^\dagger$ & & 0.0684 & 0.0686 & $+0.0002$ [$-0.0004$, $+0.0009$] \\
& FID$\downarrow$ & 6.02 & 5.92 & $-0.10$ [$-0.31$, $+0.06$] & & 9.80 & 10.05 & $+0.25$ [$-0.07$, $+0.76$] \\
\bottomrule
\end{tabular}
\end{table*}

\begin{table}[t]
\centering\footnotesize
\caption{\textbf{Bridge and RT-1 forecast.} Forecast cosine $\rho$ in \ours's ten-chunk rollouts (128 windows): the DINO
forecast, the DINO features of the denoiser's one-step estimate and of the generated frames, and the copy baseline (the
current frame given to the model).}
\label{tab:supp:onecam_probe}
\setlength{\tabcolsep}{3pt}
\begin{tabular}{@{}llcccc@{}}
\toprule
& chunk & forecast & one-step & generated & copy \\
\midrule
Bridge & 0 & 0.919 & 0.899 & \textbf{0.930} & 0.853 \\
& 1 & 0.917 & 0.887 & \textbf{0.919} & 0.840 \\
& 2 & \textbf{0.916} & 0.884 & 0.913 & 0.851 \\
& 5 & \textbf{0.908} & 0.872 & 0.902 & 0.820 \\
& 9 & \textbf{0.906} & 0.871 & 0.896 & 0.829 \\
\midrule
RT-1 & 0 & 0.876 & 0.837 & \textbf{0.886} & 0.813 \\
& 1 & \textbf{0.870} & 0.816 & 0.864 & 0.791 \\
& 5 & \textbf{0.855} & 0.788 & 0.836 & 0.768 \\
& 9 & \textbf{0.853} & 0.782 & 0.824 & 0.765 \\
\bottomrule
\end{tabular}
\end{table}

\begin{table}[t]
\centering\footnotesize
\caption{\textbf{Bridge and RT-1 offline goal reaching, one chunk ahead.} Mean and median $E$ (cm), median end-point
error (cm), recorded gripper changes reproduced, false triggers, and the paired difference in $E$ to \ours (standard
error). Base plans with its latents and the cosine (cos) or squared-error (sq) cost. Three and five chunks ahead:
\cref{tab:supp:onecam_multi}.}
\label{tab:supp:onecam_plan}
\setlength{\tabcolsep}{2.2pt}
\begin{tabular}{@{}lcccccc@{}}
\toprule
planner & mean & median & end & gripper & false & vs.\ \ours \\
\midrule
\multicolumn{7}{@{}l}{\textit{Bridge, one chunk (128 windows)}} \\
no motion & 9.85 & 9.01 & 6.31 & 0/22 & 0/99 & $+5.81$ (0.62) \\
Base, cos & 6.00 & 2.92 & 1.89 & 9/22 & 6/99 & $+1.96$ (0.59) \\
Base, sq & 7.24 & 3.13 & 2.01 & \textbf{12/22} & 6/99 & $+3.21$ (0.74) \\
\ours & \textbf{4.04} & \textbf{2.07} & \textbf{1.50} & 7/22 & 3/99 & -- \\
\midrule
\multicolumn{7}{@{}l}{\textit{RT-1, one chunk (128 windows)}} \\
no motion & 15.06 & 12.82 & 8.99 & 0/23 & 0/91 & $+10.82$ (0.96) \\
Base, cos & 10.71 & 4.29 & 2.92 & 6/23 & 8/91 & $+6.47$ (1.15) \\
Base, sq & 9.91 & 3.92 & 2.45 & 8/23 & 6/91 & $+5.67$ (1.05) \\
\ours & \textbf{4.24} & \textbf{2.23} & \textbf{1.47} & \textbf{14/23} & 7/91 & -- \\
\bottomrule
\end{tabular}
\end{table}

\begin{table}[t]
\centering\footnotesize
\caption{\textbf{Bridge and RT-1 offline goal reaching, three and five chunks ahead.} Action error $E$ (cm; mean
$\pm$ standard error, and median) on 128 windows per robot and horizon, one per episode, and the paired difference of
\ours to each planner with its 95\,\% bootstrap interval (negative: \ours is better). Base plans with its one-step
latents and the cosine (cos) or squared-error (sq) cost. Base + DINO head: a DINO head trained on the frozen Base,
planning on Base's one-step latent rollouts with the head's DINO forecast.}
\label{tab:supp:onecam_multi}
\setlength{\tabcolsep}{2.2pt}
\begin{tabular}{@{}lccc@{}}
\toprule
planner & mean & median & \ours $-$ planner \\
\midrule
\multicolumn{4}{@{}l}{\textit{Bridge, three chunks}} \\
no motion & 17.39\,{\scriptsize$\pm$0.74} & 16.39 & $-1.00$ {\scriptsize[$-4.25$, $+2.27$]} \\
Base, cos & 21.64\,{\scriptsize$\pm$1.58} & 19.37 & $-5.25$ {\scriptsize[$-8.95$, $-1.60$]} \\
Base, sq & 21.59\,{\scriptsize$\pm$1.58} & 16.86 & $-5.19$ {\scriptsize[$-9.01$, $-1.36$]} \\
Base + DINO head & 14.33\,{\scriptsize$\pm$1.41} & 5.71 & $+2.07$ {\scriptsize[$-0.69$, $+4.73$]} \\
\ours & 16.40\,{\scriptsize$\pm$1.49} & 9.11 & -- \\
\midrule
\multicolumn{4}{@{}l}{\textit{Bridge, five chunks}} \\
no motion & 21.62\,{\scriptsize$\pm$0.73} & 21.63 & $+11.68$ {\scriptsize[$+7.33$, $+16.09$]} \\
Base, cos & 36.29\,{\scriptsize$\pm$2.19} & 38.72 & $-2.99$ {\scriptsize[$-8.10$, $+1.92$]} \\
Base, sq & 37.79\,{\scriptsize$\pm$2.18} & 35.77 & $-4.49$ {\scriptsize[$-8.95$, $-0.09$]} \\
Base + DINO head & 27.14\,{\scriptsize$\pm$2.11} & 21.67 & $+6.17$ {\scriptsize[$+1.23$, $+10.88$]} \\
\ours & 33.30\,{\scriptsize$\pm$2.08} & 31.18 & -- \\
\midrule
\multicolumn{4}{@{}l}{\textit{RT-1, three chunks}} \\
no motion & 31.04\,{\scriptsize$\pm$1.58} & 29.30 & $-16.89$ {\scriptsize[$-20.66$, $-13.09$]} \\
Base, cos & 44.37\,{\scriptsize$\pm$2.65} & 41.87 & $-30.22$ {\scriptsize[$-35.46$, $-25.03$]} \\
Base, sq & 34.52\,{\scriptsize$\pm$2.40} & 31.17 & $-20.37$ {\scriptsize[$-25.05$, $-15.60$]} \\
Base + DINO head & 14.15\,{\scriptsize$\pm$1.56} & 7.08 & $+0.00$ {\scriptsize[$-1.66$, $+1.84$]} \\
\ours & 14.15\,{\scriptsize$\pm$1.68} & 6.07 & -- \\
\midrule
\multicolumn{4}{@{}l}{\textit{RT-1, five chunks}} \\
no motion & 41.39\,{\scriptsize$\pm$2.17} & 37.74 & $-14.99$ {\scriptsize[$-20.88$, $-9.19$]} \\
Base, cos & 61.00\,{\scriptsize$\pm$3.12} & 58.72 & $-34.60$ {\scriptsize[$-42.01$, $-27.27$]} \\
Base, sq & 44.25\,{\scriptsize$\pm$2.32} & 45.54 & $-17.84$ {\scriptsize[$-23.78$, $-11.77$]} \\
Base + DINO head & 22.29\,{\scriptsize$\pm$2.17} & 14.40 & $+4.11$ {\scriptsize[$+0.57$, $+7.84$]} \\
\ours & 26.40\,{\scriptsize$\pm$2.41} & 17.63 & -- \\
\bottomrule
\end{tabular}
\end{table}

\end{document}